%% file: main.tex
\documentclass{article}            %
\usepackage{iclr2027_conference,times}
\usepackage{amsmath,amssymb,bm,enumitem}
\usepackage{algorithm}
\usepackage[noend]{algpseudocode}
\usepackage{graphicx}
\usepackage{subcaption}
\usepackage{booktabs}
\usepackage{hyperref}
\usepackage{url}
\usepackage{float}
\usepackage{comment}
\usepackage{listings}
\newcommand{\aanote}[1]{{\color{blue}$\ll$\textsf{#1 --Alex}$\gg$\marginpar{\tiny\bf AA}}}
\newcommand{\ysnote}[1]{{\color{magenta}$\ll$\textsf{#1 --Yuval}$\gg$\marginpar{\tiny\bf YS}}}
\newcommand{\enote}[1]{{\color{violet}$\ll$\textsf{#1 --Edo}$\gg$\marginpar{\tiny\bf EL}}}
\newcommand{\todo}[1]{[#1]}

\renewcommand{\aanote}[1]{}
\renewcommand{\ysnote}[1]{}
\renewcommand{\enote}[1]{}
\renewcommand{\todo}[1]{}

\newcommand{\R}{{\mathbb R}}

\newcommand{\myparagraph}[1]{\noindent{\bf #1}}
\newcommand{\method}{RAPID}
\newcommand{\methodpp}{RAPID++}
\newcommand{\methodexp}{Rank And Precision allocation with Independent per-layer Distillation}

\title{\method{}: Extreme KV Cache Compression At Near-Full Quality from the Context Alone}

\iclrfinalcopy
\author{%
Yuval Shemla$^{1}$, Eldar Kleiner$^{2}$, Edo Liberty$^{3}$ \& Alexandr Andoni$^{1}$\thanks{AA is supported in part by Columbia Center of AI Technology (in collaboration with
Amazon).} \\
$^{1}$Columbia University \quad $^{2}$SailPoint \quad $^{3}$Pinecone \& Google
}

\newenvironment{itemize*}%
  {\begin{itemize}%
    \setlength{\itemsep}{0pt}%
    \setlength{\parskip}{0pt}}%
  {\end{itemize}}

\begin{document}
\maketitle

\input{abstract}

\section{Introduction}

  \begin{figure}[t]
  \centering
  \includegraphics[width=0.85\linewidth]{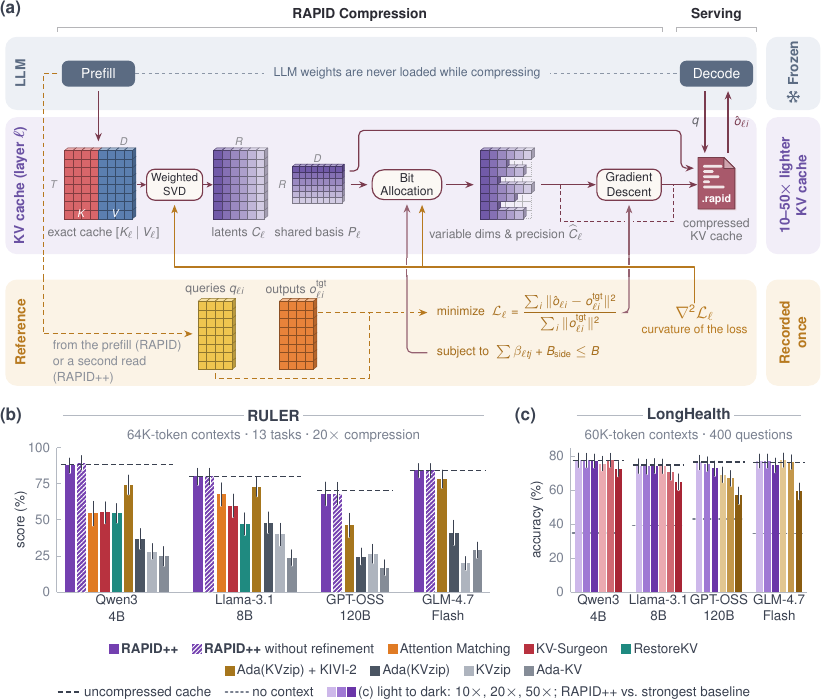}
   \caption{\textbf{(a)} \method{} overview: the attention-output objective and its curvature drive the basis, the bit allocation, and the optional gradient steps. \textbf{(b)} RULER, 13 tasks at a 64K context window and $20\times$ compression: \methodpp{}, \methodpp{} without refinement, and the baselines.
  \textbf{(c)} LongHealth at $10\times$, $20\times$, and $50\times$ (light to dark):
  \methodpp{} and a leading baseline of each model (KV-Surgeon on Qwen3-4B and
  Llama-3.1-8B, Ada(KVzip) + KIVI-2 on GPT-OSS-120B and GLM-4.7-Flash).}
  \label{fig:first-page}
  \end{figure}

\label{sec:introduction}

KV cache compression emerged as a central challenge in transformers inference for long contexts.
As the KV cache grows proportionately to the context length, it puts pressure on both GPU memory consumption/bandwidth and decode time, which is memory-bound.
The main objective of KV cache compression is to alleviate these pressures by reducing the size of the KV cache.

We identify  three key properties of compression algorithms that are necessary for wider adoption in practice. These are pragmatic ``real world'' considerations regarding model serving economics and user preferences rather than fundamental hard limits. \emph{Quality}: Compression should preserve the generation quality when compared to using the uncompressed KV cache.
\emph{Efficiency}: Producing the compressed format should be sufficiently fast and cost efficient. A natural reference cost is
the prefill time (generating the uncompressed KV cache), %
and we require that compression takes seconds to minutes on one GPU, and hence cannot use heavy end-to-end gradient flows or generated training data.
\emph{Compression rate}: it should achieve competitive compression rates which are, at the time of writing this paper, $20\times$-$50\times$ depending on the model.

Existing techniques offer good trade-offs among the three objectives but,
we argue none achieves all three at once. At one end of the spectrum,
training-free methods compress the cache by evicting tokens
\citep{zhang2023h2o,li2024snapkv,cai2024pyramidkv,feng2024adakv,kim2025kvzip},
reducing dimension
\citep{saxena2024eigen,zhang2024lorc,chang2025palu,chang2025xkv}, or
quantizing coordinates
\citep{liu2024kivi,hooper2024kvquant,zandieh2025turboquant}, recently also
in combination \citep{miao2026mixeddimkv,zhang2026rdkv}. They are efficient, but preserve quality across tasks only at moderate rates (roughly
$\le 10\times$). We note that there are theoretical lower bounds on required size \citep{chen2026tightboundsstreamingattention,liberty2026nearlyoptimal,cohen2026queryoblivious}. At the
other end, Cartridges~\citep{eyuboglu2025cartridges} trains a compact cache
end to end on model-generated conversations about the context
(\emph{self-study}). It reaches high quality at high ratios, but each cache
costs orders of magnitude more than a prefill. In between, Attention Matching~\citep{zweiger2026attentionmatching},
KVSculpt~\citep{jiang2026kvsculpt}, and KV-Surgeon~\citep{wagner2026kvsurgeon} fit each attention head locally to
queries drawn from the context. They are faster and are the closest methods
to ours -- they hold up at $20\times$ on single fact questions (LongHealth) but fall short of the
uncompressed cache at $50\times$, and on questions that need more than one
fact (Section~\ref{sec:beyond}), and on RULER (Section~\ref{sec:benchmarks}). As we show in our evaluations, methods trained on generated
conversations recover accuracy at the price of over-specialization
(see Sec.~\ref{sec:experiments}, Appendix~\ref{app:unanswerable}). A separate line trains a compressor once per model and applies it to every context in a forward pass \citep{oneill2026still,jiang2026restorekv,li2026lclm}. It removes the per-context optimization, but one compressor has to serve contexts it was never fitted to, and in our evaluations this generality costs accuracy at the same size (Section~\ref{sec:benchmarks}).

There is a large design space for KV cache compression and we highlight four aspects that govern design of nearly all such algorithms.
\begin{itemize*}
\item
\emph{Representation of the compressed cache:} the form in which the compressed key/values vectors are stored. The KV cache is typically stored as a set of compressed vectors as mentioned above (proper or synthetic coreset, reduced dimension or precision).
Additional options include: co-compressing different heads in the same layer or even all the layers (cf. compressing each head separately). See other methods in Related Work (Sec.~\ref{sec:related-work}).

\item \emph{Allocation of the storage budget across the model:} whether each head's key/value cache takes equal space or the budgets are unequal (e.g., as a function of the influence on the overall error). The latter methods yield better results by compressing more the heads that tolerate it.

\item \emph{Optimization objective:} what loss objective drives the compression. Train-free methods typically seek to optimize for a head/layer-local objective (e.g. attention), where as end-to-end method optimize the overall model performance (e.g., cross-entropy). The former is preferred since the latter is very expensive, requiring storing the entire model in-memory and running gradient flow through all the layers.

\item\emph{Training data:} what data is used in the above optimization. Most algorithms, even many training-free ones, minimize the error captured by the optimization objective, for a given set of ``training'' queries $Q$. (There are a few exceptions that use $Q=\emptyset$, relying only on the original key/value pairs). The size of $Q$ can vary significantly: from context queries (the query vectors from the context itself), to a generated set of queries from the context (such as the self-study). The latter option is expensive both to generate, as well as to train with. More subtly, a specialized training data may overspecialize the cache, and hurt quality on out-of-distribution queries. Hence prefill queries are much more desirable.
\end{itemize*}

In our algorithm design, we approach the KV cache compression problem holistically, aiming to optimize for all four aspects at the same time to obtain an efficient and accurate cache compression.

\subsection{Our approach} We set up a rate-distortion problem over the entire cache as follows. We represent our compressed KV cache of $T$ tokens as: the cache from all the heads of layer $\ell$ are co-compressed into $T$ shared latent vectors $\{C_{\ell,t}\}_{t\in [T]}$.
Each latent vector $C_{\ell,t}$ gets a dimension budget, and each coordinate gets a bit budget. We capture this by parameter $\beta_{\ell t j}\geq 0$ that denotes the number of bits assigned to coordinate
$j$ of token $t$ at layer $\ell$; also, let $\theta$ collect the other shared (independent-of-$T$) parameters (e.g., latent space projection). Our training data consists of the context queries (obtained from prefill itself), denoted by
$Q_\ell$ for layer $\ell$. Let $o^{\mathrm{tgt}}_{\ell,i}$ and
$\hat o_{\ell,i}(\beta,\theta)$ denote the exact and compressed attention
outputs computed for query at position $i\in[T]$, evaluated with the same exact (teacher-forced)
layer inputs. The compressed representation is computed as an optimization problem minimizing the following error measure over admissible cache representations:
\begin{equation}
\begin{aligned}
  \min_{\beta,\theta}\quad
  &\frac{1}{L}\sum_{\ell=1}^{L}
    \frac{\sum_{i}
      \bigl\|\hat o_{\ell,i}(\beta,\theta)
                    -o^{\mathrm{tgt}}_{\ell,i}\bigr\|_2^2}
         {\sum_{i}
      \bigl\|o^{\mathrm{tgt}}_{\ell,i}\bigr\|_2^2}
  \\
  \text{s.t.}\quad
  &\sum_{\ell,t,j}\beta_{\ell t j}
      + B_{\mathrm{side}}(\beta,\theta)\leq B,
\end{aligned}
\label{eq:objective}
\end{equation}
where $B_{\mathrm{side}}$ includes the stored projections, quantization codebooks, and
layout metadata. We note that we normalize the error of attention output in order to prevent the activation scale
alone from determining the allocation. %

We introduce \method{} (\methodexp), a three-step algorithm to find a good solution to this objective.
First, for each layer, \method{} factorizes its key/value vectors into a
shared latent representation by an SVD taken in the metric  induced  by a second-order approximation of Eqn.~\eqref{eq:objective}, to define a basis in which leading latent coordinates are the ones the attention output depends on most. Second, it allocates the global budget using a separable distortion surrogate in which the error of each latent entry, from truncation or from quantization, is weighted by the objective curvature at that entry. A Lagrangian allocator determines
which latent coordinates are retained and at what precision, considering the
cost of side information. Third we refine the solution using a small number of
(quantization-aware) gradient steps against
Eqn.~\eqref{eq:objective}, with the allocation and storage layout held fixed.
Note that each layer can be optimized independently (and in parallel), without ever needing anything beyond the context itself. \method{} thus uses no end-to-end gradient flow and no generated training data, and once the reference queries are recorded it does not need the model's weights beyond each layer's attention projections.
The training dataset is composed of the queries from the context itself, extracted during the prefill.

We also consider an extension, the \methodpp{} algorithm, that takes its queries from a second read of the context, in which every query attends to the full cache, as introduced by KVzip \citep{kim2025kvzip}.

\subsection{Our experimental results}
\label{sec:intro-results}

We evaluate five models with diverse attention architecture: grouped-query attention (Qwen3-4B, Llama-3.1-8B), multi-head latent attention (GLM-4.7-Flash, whose cache is already a compressed
latent), and hybrid local--global attention (Gemma-4-31B and the
117B-parameter mixture-of-experts GPT-OSS-120B), on LongHealth, RULER, and MTOB. Results appear in Section~\ref{sec:experiments}, and those on MTOB (Gemma-4-31B) in Appendix~\ref{sec:additional}.

Below we highlight the empirical findings in testing our algorithms \method{} and \methodpp{}.

\myparagraph{Quality at high compression.} At $10\times$ and $20\times$, \methodpp{}
stays within 1.1 points of the uncompressed cache on LongHealth on every model, and within 2.3 points on RULER at $20\times$ (Table~\ref{tab:main}). At $50\times$ some quality
is lost ($\le 3.8$ points on LongHealth), though \methodpp{} still decidedly outperforms all other methods tested.

\myparagraph{Generalization across tasks.} \methodpp{} is fitted
only to queries from the context itself, not to an assumed training dataset. To test how far generalization carries, we extend LongHealth with new questions that require precise details among close distractors, comparisons across records, and links between events in the context (Section~\ref{sec:beyond}), and we add RULER at 64K tokens, whose 13 tasks range from needle retrieval to aggregation. These benchmarks separate the methods far more than the original LongHealth questions. At $20\times$, \methodpp{} keeps at least 95 percent of the uncompressed
cache's accuracy on the extended questions, and the strongest baseline of each model keeps 57 to 91 percent. The reason is visible in the
quantity \method{} minimizes: on the question tokens at $20\times$,
\methodpp{} has $5\times$ to $11\times$ lower attention-output error than
the best baseline, and a KL divergence from the uncompressed model $4\times$ to $12\times$ below the best baseline's.

\myparagraph{Compression cost and serving.} Compressing a 64K-token context at $20\times$ takes \methodpp{} 2.5 to 6 minutes on one H200, for models from 4B to 117B parameters, of which the gradient steps take 0.7 to 2.3 minutes (Appendix~\ref{app:timing}). For reference, training a cartridge is reported to take about 30 minutes on a node of eight H100s \citep{eyuboglu2025cartridges}. At $20\times$ compression, our decode kernel can serve 64+ compressed contexts on GLM-4.7-Flash or GPT-OSS-120B on one H100, which otherwise only fits 7 and 6 uncompressed contexts respectively. At that batch it generates 6.2 and 5.4 times more tokens per second than the largest batch of uncompressed contexts (Section~\ref{sec:serving}).

\myparagraph{Stronger initialization for end-to-end training.} Our evaluations also suggest that our algorithms are good initializations for end-to-end training at extreme
compression. In particular, when self-study data are available, starting from a
\methodpp{} cache and running the Cartridge-like end-to-end optimization for a few
percent of an epoch brings it well above the uncompressed cache, and level with the
uncompressed cache under the same training. On a 110K-token context at $53\times$, 16 steps (1.2\% of an epoch)
lift \methodpp{} from 54.8 to 60.0 percent accuracy, above the uncompressed cache
(51.8) and level with the uncompressed cache after the same 16 steps (60.0), while a Cartridge of the same size, trained from its own
initialization, is at 36.2 percent after 64 steps and reaches 46 percent after 2,048 steps, about 1.5 epochs
(see Appendix~\ref{sec:e2e}).

\section{Related Work}
\label{sec:related-work}

We compare our algorithm to the most related prior work.
See Appendix~\ref{apx:related} for further related work.

\myparagraph{Trained and fitted caches.}
Cartridges~\citep{eyuboglu2025cartridges} trains a compact KV cache end to
end, with the model frozen, on \emph{self-study} data (model-generated
conversations about the context). Its quality improves over thousands
of gradient steps, each requiring backpropagation through the model. Attention Matching~\citep{zweiger2026attentionmatching}, KVSculpt~\citep{jiang2026kvsculpt}, and KV-Surgeon~\citep{wagner2026kvsurgeon} instead fit each head locally, in closed form or by gradient descent, to queries drawn from the context; Attention Matching gives heads different budgets, fixed per model and learned from a calibration set. Still~\citep{oneill2026still}, RestoreKV~\citep{jiang2026restorekv}, and LCLM~\citep{li2026lclm} train a compressor once per model and apply it to each context in a forward pass, and GradMem~\citep{kuratov2026gradmem} meta-trains the model so that a few gradient steps write a context into its memory (Appendix~\ref{apx:related}).

\myparagraph{Eviction, low rank, quantization, and joint allocation.}
Eviction keeps a subset of KV pairs chosen by various scores: by attention
\citep{zhang2023h2o,li2024snapkv,cai2024pyramidkv,feng2024adakv}, by key
geometry~\citep{park2025keydiff}, or by the attention received while the
model reconstructs the context~\citep{kim2025kvzip}.  Quantization
\citep{liu2024kivi,hooper2024kvquant,zandieh2025turboquant,zuo2026ratequant}
keeps every token and coordinate, so its ratio is bounded by the cheapest
bit width, typically $4\times$--$8\times$.
Low-rank methods project the cache onto a basis fixed per model
\citep{saxena2024eigen,zhang2024lorc,chang2025palu,bhatnagar2026starkv}
or computed per context~\citep{chang2025xkv,sun2025shadowkv,zhu2026ojakv}, with the rank set per layer or head. In \eqref{eq:objective} the three are ways of spending the same bits, and several recent methods allocate more than one of them under a common budget. Three of them, like \method{}, let the rank vary per token:
MixedDimKV~\citep{miao2026mixeddimkv} by a Lagrangian dual over four candidate
dimensions, VarRate~\citep{esmat2026varrate} by water-filling a prefix rank,
and DynaKV~\citep{lu2026dynakv} by a learned gate; all three allocate rank only.
RDKV~\citep{zhang2026rdkv} treats
eviction and quantization as endpoints of one bit-allocation problem
solved by reverse water-filling; MoE-nD~\citep{sun2026moend} picks a
per-layer eviction and quantization configuration greedily;
KV-COBRA~\citep{ha2026kvcobra} and JoLT~\citep{krishnan2026jolt} co-optimize ranks and bit widths per head or per layer group (Appendix~\ref{apx:related}).

\myparagraph{How \method{} differs.}
While each primitive of \method{} has a precedent above (e.g., in Palu, MixedDimKV, and Attention Matching), its basis, its allocation, and its stored values all follow from one objective, the attention-output error on the context queries (Eqn.~\eqref{eq:objective}). The curvature of this objective defines the metric of the SVD that yields the basis, and in that basis its diagonal is the sensitivity of each latent entry. This sensitivity weights the entry's error in the cost of the allocation, so the cost has no free parameter. The allocation sets the rank of each token (zero is eviction) and the precision of each coordinate, jointly over all layers under one budget. With the allocation fixed, gradient steps on the same objective refine the stored values.

In the methods above, the basis and the allocation come from other signals. Palu fixes its basis per model, MixedDimKV scores tokens by the attention of the last prompt tokens, and Attention Matching learns its head budgets on a calibration set. These signals can disagree with the objective: across the layers of GPT-OSS-120B, the reconstruction error of a layer's keys and values does not rise with its attention-output error (Appendix~\ref{app:attn-kv}). Adding our refinement or our quantization to Attention Matching does not bring it to the accuracy of \methodpp{} (Appendix~\ref{app:baselines}).

\section{Our compression algorithms: \method{} and \methodpp{}}
\label{sec:rapid}

We compress the prefilled cache of an $L$-layer decoder on a context of
$T$ tokens. Layer $\ell$ caches a key and a value row per token over its
$H_{KV}$ KV heads of dimension $d$, $K_\ell,V_\ell\in\R^{T\times H_{KV}d}$
(keys after RoPE). Let $D=2H_{KV}d$ be the width one token occupies in one
layer, and $X_\ell=[K_\ell\,|\,V_\ell]\in\R^{T\times D}$ the cached rows of the layer. The reference queries of \method{} are those the model forms
while prefilling the context; \methodpp{} takes \emph{repeat-context}
queries instead, from feeding the context once more after the exact cache, so
that every query reads all $T$ tokens
\citep{kim2025kvzip,zweiger2026attentionmatching}. The two variants
differ only in this set. We approach solving objective Eqn.~\eqref{eq:objective} in
three steps (Fig.~\ref{fig:first-page}). The full description of the
algorithm is in Appendix~\ref{apx:algorithmAppendix}, and an ablation of
the contribution of each algorithmic aspect is in Appendix~\ref{app:ablation}.

\myparagraph{A second-order model of the objective.} Let $\mathcal L_\ell(\widehat X_\ell)$ be the term of layer $\ell$ in Eqn.~\eqref{eq:objective}, as a function of the rows $\widehat X_\ell$ that the compressed cache serves. At the uncompressed cache, $\widehat X_\ell=X_\ell$, the loss and its gradient vanish, so for a change $\Delta$ of the rows, with $\delta=\mathrm{vec}(\Delta)$, \begin{equation} \mathcal L_\ell(X_\ell+\Delta)=\delta^{\top}G_\ell\,\delta+O(\|\delta\|^3), \qquad G_\ell=\tfrac{1}{N_\ell}\,J_\ell^{\top}J_\ell , \label{eq:rapid-second-order} \end{equation} where $J_\ell$ is the Jacobian of the reference attention outputs with respect to the cached rows and $N_\ell=\sum_i\|o^{\mathrm{tgt}}_{\ell,i}\|_2^2$. $G_\ell$ is half the Hessian of $\mathcal L_\ell$. As $G_\ell$ has $(TD)^2$ entries, we never materialize it explicitly and instead estimate by what can be seen as random dimension reduction. Backpropagating a random sign vector from the attention outputs to the cached rows gives a sample whose outer product is an unbiased estimate of $G_\ell$ \citep{chapelle2011preconditioner,martens2012curvature}. We draw one sign vector per block of reference queries, so the estimate averages over the blocks and positions of the read. We keep two statistics for $G_\ell$. The first is the $D\times D$ matrix $M_\ell=\sum_t G_{\ell,tt}$, where $G_{\ell,tt}$ is the block of token $t$: the curvature of a cached row, pooled over the tokens. It defines the latent basis (Step~1 below). The second is the diagonal of $G_\ell$ in that basis, which yields the \emph{sensitivity} $F_{\ell tj}$ per latent entry. This sensitivity defines the cost model from Step~2 below. One backward pass suffices in our evaluations: see Appendix~\ref{app:probes} for ablations on the number of random sign vectors, resulting variance across random seeds, and the effect on accuracy.

\subsection{Step 1: a per-token, variable-rank latent}
\label{sec:rapid-representation}

In a layer $\ell$, the key and value vectors of all heads are
factorized jointly by one SVD, taken in the metric $M_\ell$. A token $t$ stores a prefix of its
latent row (dimension $r_{\ell,t}$). Each kept coordinate $j$ is quantized by a per-coordinate
codebook $\mathcal Q_{\ell j}$ of $2^{b_{\ell j}}$ levels:
\begin{equation}
X_\ell
 =\underbrace{U_\ell\Sigma_\ell^{1/2}}_{C_\ell\in\R^{T\times R}}
  \underbrace{\Sigma_\ell^{1/2}W_\ell^{\top}\Omega_\ell^{-1}}_{P_\ell\in\R^{R\times D}},
 \qquad
 \widehat C_\ell[t,j]=
 \begin{cases}
 \mathcal Q_{\ell j}(C_\ell[t,j]),& j\le r_{\ell t},\\
 0,& j>r_{\ell t},
 \end{cases}
\label{eq:rapid-factorization}
\end{equation}
where $\Omega_\ell=M_\ell^{1/2}$, the rows of $C_\ell\in\R^{T\times R}$ are the latents of the tokens, and $P_\ell\in\R^{R\times D}$ is shared by the layer, so that $X_\ell=C_\ell P_\ell$. Truncating this factorization at any rank minimizes $\|(X_\ell-C_\ell P_\ell)\,\Omega_\ell\|_F^2$. The allocation therefore decides a rank $r_{\ell t}$ per token and a
bit-width $b_{\ell j}$ per coordinate, so that
$\beta_{\ell tj}=b_{\ell j}\mathbf 1\{j\le r_{\ell t}\}$ in
\eqref{eq:objective}. Note that $r_{\ell t}=0$ corresponds to eviction. Prefixes keep the description of the layout small: one length per token ($r_{\ell t}$) and one width code per coordinate ($b_{\ell j}$),
which $B_{\mathrm{side}}$ counts together with $P_\ell$ and the
codebooks ($\mathcal Q_{\ell j}$). At decode, attention runs in the latent space, as in MLA
\citep{deepseekai2024deepseekv2}: the query is multiplied into the key
half of $P_\ell$ and the attention-weighted latent into its value half,
so $K_\ell,V_\ell$ are never rebuilt and the data transferred to GPU memory shrinks with the compression ratio.

\subsection{Step 2: budget allocation across layers, tokens, and coordinates}
\label{sec:rapid-stage1}

We choose $r$ and $b$ by minimizing a separable surrogate of
\eqref{eq:objective}, in which storing coordinate $(\ell,t,j)$ at $b$
bits costs
\begin{equation}
 c_{\ell tj}(b)= F_{\ell tj}\cdot
 \begin{cases}
 C_\ell[t,j]^2,& b=0,\\
 e_{\ell j}(b),& b>0.
 \end{cases}
 \qquad F_{\ell tj}=\bigl[P_\ell\,G_{\ell,tt}\,P_\ell^{\top}\bigr]_{jj}.
\label{eq:rapid-cost}
\end{equation}
Here $F_{\ell tj}$ is the sensitivity of the latent entry: by \eqref{eq:rapid-second-order}, the increase of $\mathcal L_\ell$ per unit of squared error. %
$e_{\ell j}(b)$ is the mean squared error of a $b$-bit Lloyd--Max codebook on
coordinate $j$, fitted and averaged with the sensitivities as weights. Hence the cost $c$ is the diagonal part of the second-order model, and there are no free parameters. Because each layer's error in \eqref{eq:objective} is normalized,  it is in the same units in every layer, so it balances the errors across layers, allocating more of the budget to the layers whose attention output is harder to compress. See more allocation details in Appendix~\ref{app:allocation}.

A single price $\lambda$ per stored bit, shared by all layers, turns the
budget into a Lagrangian that splits into one problem per layer. Within
a layer we alternate two exact updates, each token choosing its best
prefix (or eviction, or its exact row) given the widths and each coordinate its best width given the
prefixes, and bisect $\lambda$ until the cache fits in $B$. At the
result every stored bit, in any layer, saves at least $\lambda$ of
surrogate error and every dropped bit at most $\lambda$, the
equal-slope condition of Lagrangian bit allocation
\citep{everett1963generalized,shoham1988efficient}.
$P_\ell$ is then
refit to the quantized latents by least squares, and its value half once more to the reference attention outputs, which are linear in it.

\subsection{Step 3: independent per-layer refinement}
\label{sec:rapid-stage2}

With the layout and codebooks fixed, Objective~\eqref{eq:objective} is
differentiable in the stored values. For each layer we optimize a
continuous latent $Z_\ell$, initialized at the Step~2 latent, and the
projection $P_\ell$:
\begin{equation}
 \min_{Z_\ell,P_\ell}\;\mathcal L_\ell\bigl(\Pi_\ell\odot\mathcal Q_\ell(Z_\ell),\,P_\ell\bigr),
\label{eq:rapid-refinement}
\end{equation}
where $\mathcal L_\ell$ is the layer's term in \eqref{eq:objective},
$\Pi_\ell$ the prefix mask, and the rounding $\mathcal Q_\ell$ is
treated as the identity in the backward pass, so the loss is always
measured on the cache that will be served. Queries and targets come
from the uncompressed model (teacher forcing), so an error in layer
$\ell$ does not reach layer $\ell+1$: the layers are independent and can be refined in parallel. (The steps use only each layer's attention projections, so working memory scales with the cache rather than the model.) We take 8 Adam steps per layer \citep{kingma2015adam}. In total, compression includes the repeat read of the context (for \methodpp{}), one backward pass through each layer's attention over the reference queries and one SVD per layer, the allocation
solve, and, for each gradient step, one forward+backward pass through each layer's attention over the compressed cache. For a 64K-token context at $20\times$ on one H200, \methodpp{} with its 8 steps takes 153 seconds on GPT-OSS-120B and 313 seconds on GLM-4.7-Flash. See measurements of time and memory for every model and context length in Appendix~\ref{app:timing}.

\section{Experiments}
\label{sec:experiments}

We evaluate \method{} and \methodpp{} on the LongHealth benchmark
and on RULER at 64K tokens (Section~\ref{sec:benchmarks}), on a categorized extension of LongHealth whose
questions combine several facts  (Section~\ref{sec:beyond}), and with additional end-to-end training (Appendix~\ref{sec:e2e}). Appendix~\ref{app:timing} reports the time and memory of compression, and Appendix~\ref{sec:additional} adds Gemma-4-31B. We chose models whose attention was designed to keep the cache small: grouped-query attention (GQA), multi-head latent attention (MLA) \citep{deepseekai2024deepseekv2} whose cache
is already a low-dimensional latent, and hybrid models that interleave
global layers with sliding-window local layers. Appendix~\ref{app:models}
lists the models and describes how \method{} handles each design.

\subsection{LongHealth and RULER}
\label{sec:benchmarks}

LongHealth \citep{adams2024longhealth} asks multiple-choice questions
about the clinical records of fictional patients. Following Attention
Matching \citep{zweiger2026attentionmatching}, we use four contexts of
five patients each, about 60K tokens and 100 questions per context. Each
question is asked twice with the options shuffled, and the model answers
directly, without chain-of-thought. (Appendix~\ref{app:protocol}). RULER \citep{hsieh2024ruler} tests retrieval, multi-hop tracing, aggregation, and question answering over a long synthetic context, in 13 tasks. We generate contexts of 64K tokens, five per task, compress each at $20\times$, and score with the benchmark's string match (Appendix~\ref{app:ruler}).

We compare \methodpp{} and \method{} with three groups of baselines (see all methods' details and protocols in Appendix~\ref{app:baseline-protocol}). See Table~\ref{tab:main} for the strongest baselines of each group, as well as full results in Appendix~\ref{app:lh-full}. \emph{Eviction, low rank, and quantization}: SnapKV \citep{li2024snapkv}, PyramidKV \citep{cai2024pyramidkv}, Ada-KV \citep{feng2024adakv}, KVzip \citep{kim2025kvzip}, Ada(KVzip), MixedDimKV \citep{miao2026mixeddimkv}, and Palu \citep{chang2025palu}; KVzip and Ada(KVzip) are the strongest of this group.  \emph{Fitted per context}: Attention Matching \citep{zweiger2026attentionmatching} (in its highest-attention-keys variant) and KV-Surgeon \citep{wagner2026kvsurgeon}, each fitted to repeat-context queries (fast) or to queries from conversations the model generates about the context  (self-study); Table~\ref{tab:main} reports the version of each that is best overall (Attention Matching: fast, KV-Surgeon: self-study), and both versions are in Appendix~\ref{app:lh-full}. \emph{Trained once per model}: RestoreKV \citep{jiang2026restorekv} and LCLM \citep{li2026lclm}. We also report KVzip + KIVI-2 and Ada(KVzip) + KIVI-2 \citep{liu2024kivi} as examples of eviction combined with quantization. Every cache is compressed before any question is known, and the fitted and trained baselines run in their authors' code with their settings. We also evaluate \methodpp{} as the initialization of end-to-end training on self-study data, as in Cartridges \citep{eyuboglu2025cartridges}, in Appendix~\ref{sec:e2e}.

\methodpp{} stays within 1.1 points of
the uncompressed cache on LongHealth at $10\times$ and $20\times$ on every model, within 2.3 points on RULER at $20\times$, and within 3.8 points on LongHealth at $50\times$. The 8 gradient steps matter at $50\times$ on the two larger models: without refinement, \methodpp{} is 6.8 points below the uncompressed cache on GPT-OSS-120B and 26.6 on GLM-4.7-Flash. At $10\times$ and $20\times$, and on the two smaller models at every ratio, the cache without refinement is within 1.8 points of the refined one. The fitted baselines, KV-Surgeon and Attention Matching, stay within 5 points of the uncompressed cache on LongHealth through $20\times$ and fall 5 to 16 points short at $50\times$, and on RULER they fall 12 to 34 points short at $20\times$. The two composites of eviction (KVzip or Ada(KVzip)) with quantization (KIVI-2) are within one point on LongHealth at $20\times$ on Qwen3-4B, and Ada(KVzip) + KIVI-2 also on GLM-4.7-Flash; however, both fall 6 to 24 points short on RULER.

\begin{table}[t]
\centering\small
\setlength{\tabcolsep}{3pt}
\resizebox{\linewidth}{!}{%
\begin{tabular}{lcccccccccccccccc}
\toprule
 & \multicolumn{4}{c}{Qwen3-4B} & \multicolumn{4}{c}{Llama-3.1-8B} & \multicolumn{4}{c}{GPT-OSS-120B} & \multicolumn{4}{c}{GLM-4.7-Flash} \\
\cmidrule(lr){2-5}\cmidrule(lr){6-9}\cmidrule(lr){10-13}\cmidrule(lr){14-17}
 & \multicolumn{3}{c}{LongHealth} & RULER & \multicolumn{3}{c}{LongHealth} & RULER & \multicolumn{3}{c}{LongHealth} & RULER & \multicolumn{3}{c}{LongHealth} & RULER \\
\midrule
Uncompressed cache: size (MB) & \multicolumn{3}{c}{8{,}705} & 10{,}326 & \multicolumn{3}{c}{7{,}361} & 8{,}480 & \multicolumn{3}{c}{2{,}035} & 2{,}358 & \multicolumn{3}{c}{3{,}041} & 3{,}587 \\
Uncompressed cache: score & \multicolumn{3}{c}{77.5} & 88.3 & \multicolumn{3}{c}{74.8} & 79.9 & \multicolumn{3}{c}{76.6} & 70.4 & \multicolumn{3}{c}{76.2} & 84.0 \\
No context: score & \multicolumn{3}{c}{34.9} & -- & \multicolumn{3}{c}{39.2} & -- & \multicolumn{3}{c}{43.0} & -- & \multicolumn{3}{c}{34.5} & -- \\
\midrule
Compression ratio & $10\times$ & $20\times$ & $50\times$ & $20\times$ & $10\times$ & $20\times$ & $50\times$ & $20\times$ & $10\times$ & $20\times$ & $50\times$ & $20\times$ & $10\times$ & $20\times$ & $50\times$ & $20\times$ \\
Compressed cache: size (MB) & 871 & 435 & 174 & 516 & 736 & 368 & 147 & 424 & 204 & 102 & 41 & 118 & 304 & 152 & 61 & 180 \\
\midrule
KVzip & 73.1 & 63.5 & 44.8 & 28.1 & 64.2 & 53.0 & 46.6 & 40.1 & 57.8 & 47.6 & 44.5 & 26.5 & 45.8 & 39.1 & 33.8 & 20.0 \\
Ada(KVzip) & 69.0 & 54.1 & 43.0 & 37.1 & 69.2 & 58.6 & 43.8 & 48.1 & 68.4 & 48.4 & 42.5 & 24.7 & 60.9 & 41.9 & 37.6 & 41.0 \\
Ada(KVzip) + KIVI-2 & \underline{76.2} & \underline{76.6} & 68.4 & 74.4 & 71.5 & 70.4 & 62.5 & \underline{73.1} & 69.1 & 66.9 & 56.9 & 46.2 & \underline{77.6} & \underline{76.5} & 59.4 & \underline{78.4} \\
KVzip + KIVI-2 & \underline{\textbf{78.6}} & \underline{77.6} & 71.0 & 76.5 & 70.4 & 67.2 & 57.4 & 70.6 & 69.9 & 64.9 & 57.1 & 46.5 & \underline{76.5} & 72.8 & 48.4 & \underline{75.1} \\
Attention Matching & \underline{76.9} & \underline{75.1} & 61.5 & 54.6 & 72.2 & \underline{72.8} & 62.0 & 68.0 & -- & -- & -- & -- & -- & -- & -- & -- \\
KV-Surgeon & 75.6 & \underline{77.6} & 72.5 & 55.2 & \underline{74.0} & 70.5 & 64.9 & 59.8 & -- & -- & -- & -- & -- & -- & -- & -- \\
RestoreKV & 72.9 & 69.2 & 57.2 & 54.8 & 69.9 & 62.5 & 51.5 & 47.2 & -- & -- & -- & -- & -- & -- & -- & -- \\
LCLM & \underline{73.8}$^{\dagger}$ & 66.2$^{\ddagger}$ & -- & 53.9$^{\ddagger}$ & -- & -- & -- & -- & -- & -- & -- & -- & -- & -- & -- & -- \\
\midrule
\method{} without refinement & \underline{76.9} & \underline{75.8} & 72.5 & 73.5 & 72.8 & 72.0 & 65.9 & 65.2 & \underline{75.4} & 73.0 & 66.1 & 51.9 & 73.2 & 68.4 & 55.4 & 70.0 \\
\method{} & \underline{76.4} & 75.1 & 72.5 & 73.5 & 72.6 & 72.1 & 66.4 & 63.9 & 73.8 & 72.9 & 65.2 & 51.9 & 73.6 & 70.1 & 64.6 & 71.8 \\
\methodpp{} without refinement & \underline{77.4} & \underline{\textbf{78.0}} & \underline{\textbf{77.2}} & \underline{\textbf{89.5}} & \underline{\textbf{74.4}} & \underline{\textbf{74.5}} & \underline{74.0} & \underline{\textbf{80.1}} & \underline{\textbf{76.6}} & \underline{75.2} & 69.9 & \underline{\textbf{68.2}} & \textbf{77.9} & \underline{\textbf{77.2}} & 49.6 & \underline{\textbf{84.2}} \\
\methodpp{} & \underline{77.6} & \underline{77.5} & \underline{\textbf{77.2}} & \underline{87.7} & \underline{74.2} & \underline{73.9} & \underline{\textbf{74.4}} & \underline{\textbf{80.1}} & \underline{76.4} & \underline{\textbf{75.5}} & \textbf{72.8} & \underline{68.1} & \underline{77.2} & \underline{\textbf{77.2}} & \underline{\textbf{74.6}} & \underline{\textbf{84.2}} \\
\bottomrule
\end{tabular}}
\caption{LongHealth accuracy (\%, 800 answers per cell) at three compression ratios and RULER score (\%) at 64K tokens and $20\times$ (65 contexts). Bold: the best compressed cache of a column. Underlined: within two standard errors of the uncompressed cache. --: not run on this model. LCLM at its marked ratios: $^{\dagger}$ $8\times$, $^{\ddagger}$ $16\times$. See all baselines and models in Appendix~\ref{app:lh-full}.}
\label{tab:main}
\end{table}

\subsection{Beyond Benchmark Scores}
\label{sec:beyond}

\begin{figure}[t]
  \centering
  \includegraphics[width=0.85\linewidth]{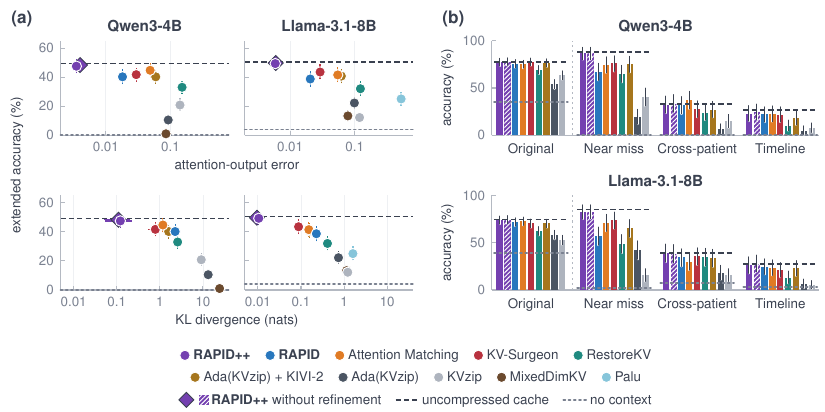}
  \caption{Extended questions at $20\times$ on Qwen3-4B and Llama-3.1-8B. \textbf{(a)} Accuracy (\%) on the answerable extended questions vs attention-output error (top) and KL divergence (bottom), all three measured on the same 300 questions. \textbf{(b)} Accuracy on the original questions and on each extended category. Bars are 95\% confidence intervals over questions.}
  \label{fig:lhx}
  \label{fig:measures-acc}
  \end{figure}

Every LongHealth question concerns a single patient, and most ask for
one documented fact. To test which caches survive harder questions, we
extend the benchmark with 400 categorized multiple-choice questions on
the same four contexts (Appendix~\ref{app:lhx}): a precise detail whose
distractors are values from the same record in a different role
(\emph{near miss}); a comparison across two or more patients
(\emph{cross-patient}); a link between events documented at different
points of one patient's course (\emph{timeline}); and questions that
sound grounded but are not answered by the records
(\emph{unanswerable}). We report accuracy on the three answerable
categories on Qwen3-4B and Llama-3.1-8B (Figure~\ref{fig:lhx}b);
GLM-4.7-Flash and GPT-OSS-120B are in Figure~\ref{fig:lhx-large}, and
every value in Table~\ref{tab:ext-full}.

The extended questions require more than retrieving one fact: the answer
may depend on several sections spread across records, which makes the
attention lookups they need more complex. They separate the methods far
more than the original questions do. At $20\times$, \methodpp{} stays
within 2.3 points of the uncompressed cache on the mean of the three
categories, on every model. Its gap to the strongest baseline, at most
1.1 points on the original questions, grows to 2.8 points on Qwen3-4B
(Attention Matching) and 5.8 on Llama-3.1-8B (KV-Surgeon), most of it on
the near-miss questions.

\myparagraph{Attention reconstruction on test queries.} To understand the difference between \methodpp{} and the baselines, we measure, for every cache, the
quantity \method{} minimizes, but on queries that no method fits: the relative attention-output error Eqn.~\ref{eq:apx-layer-loss}, averaged over layers, on the tokens of each benchmark question (Figure~\ref{fig:lhx}a). We also measure the KL divergence between the next-token distributions that the uncompressed and the compressed cache give after the last token of the question, the position that produces the first token of the answer. At $20\times$, \methodpp{} has a lower error than every baseline on all four models, on both question sets, and in every category, 5 to 11 times lower than the best baseline, and a KL 4 to 12 times lower. Its error
on the extended questions is the same as on the original ones (0.0060 and 0.0064 on Llama-3.1-8B,
0.0035 and 0.0037 on Qwen3-4B), although the reference queries it was optimized on come from the context alone. Cross-patient questions have the lowest error for most caches; Attention Matching on Llama-3.1-8B is an exception, with its highest error  ($12\times$ of \methodpp{}).

\section{Serving from the compressed cache}
\label{sec:serving}

Here we highlight further algorithmic choices made for an efficient decode kernel serving \method{}-compressed
caches, without explicitly decompressing them, while increasing the token
throughput.
See Appendix~\ref{app:kernel} for full details.

\myparagraph{Quantization.}  The default \method{} cache uses Lloyd--Max codebooks (Section~\ref{sec:rapid-stage1}), which are dequantized by table lookups. To avoid these lookups in the kernel, we also implement a version of \method{} with a \emph{clipped uniform grid}: for each latent coordinate $j$ we fit an offset $z_j$ and a step $\Delta_j$, and an entry
stores only its step count $n_{tj}\in {\mathbb Z}$:
$\widehat c_t[j]=z_j+\Delta_j\,n_{tj}$ for $j\le r_t$. The offset and the
step are shared by all tokens,
to be factored out for attention scores (see below),
as in TurboAttention
\citep{kang2025turboattention}.
Results outside this section use the Lloyd--Max codebooks unless stated.

\myparagraph{Attention score.} We
rearrange the attention score as in multi-head latent attention (MLA)
\citep{deepseekai2024deepseekv2}.
 We
absorb the projection $P_\ell$ into the query and run attention in the
latent space.
 Let $q$ be a query, $P^{K}$ the key
columns of its head in $P_\ell$, and $\widehat c_t$ the stored latent of
token $t$, with prefix length $r_t$. Rebuilding the key,
$\widehat k_t=P^{K\top}\widehat c_t$, and computing the score is equivalent to:
\begin{equation}
 q^{\top}\widehat k_t
   \;=\; q^{\top}\bigl(P^{K\top}\widehat c_t\bigr)
   \;=\; \bigl(\underbrace{P^{K}q}_{\tilde q}\bigr)^{\!\top}\widehat c_t
   \;=\; \sum_{j\le r_t}\bigl(\tilde q_j\,\Delta_j\bigr)\,n_{tj}
    \;+\;\sum_{j\le r_t}\tilde q_j\,z_j .
\label{eq:serving-absorb}
\end{equation}
The only term that differs from token to token is the step count $n_{tj}$, so the per-token work is a single dot product of the rescaled query with integer codes, which the tensor cores compute efficiently. Everything else is applied once per query and prefix length. The output is handled the same way, since $\sum_t a_t\widehat v_t=(P^{V})^{\top}\sum_t a_t\widehat c_t$: the kernel accumulates the attention-weighted codes and applies the steps, the offsets, and $P^{V}$ once at the end.

The codes $n_{tj}$ are packed into whole
bytes. The kernel loads
the packed codes and unpacks them in registers with bitwise operations,
following BitDecoding \citep{du2025bitdecoding}. The unpacked codes are
not dequantized, and instead
use Eqn.~\eqref{eq:serving-absorb} from above.

\myparagraph{A kernel-aligned algorithm.} In order to avoid extra padding when the codes
are loaded, we consider a kernel-aware version of \method{}: where the bit allocation from Section~\ref{sec:rapid-stage1} is kernel-aligned. Specifically, we restrict prefix lengths to be multiples
of 64, and we add a packing restriction to the solver that the bit widths of
the coordinates must fill whole bytes ($8$, $4{+}4$, or $3{+}3{+}2$
bits).
Furthermore, we cap the prefix length at 256 coordinates: the solver tends to keep a long tail of coordinates at 2 or 3 bits, which cost little storage but slow the dot products, since every code is unpacked into an fp16 operand whatever its width. We call the resulting cache \emph{kernel-aligned}, and compare it with the default cache in Section~\ref{sec:serving-eval}. See also Table~\ref{tab:kernel-settings} that lists the settings that change.

\subsection{Evaluation}
\label{sec:serving-eval}

\myparagraph{Setup.} We serve GLM-4.7-Flash and GPT-OSS-120B at $20\times$ on one H100, at batch sizes from 1 to 64. The batch size is the number of context--question pairs decoded at once: every sequence in the batch holds its own cached LongHealth context of 51K to 59K tokens and is prompted with a question about it. We report throughput as the number of tokens generated per second, summed over the entire batch. We compare four KV cache settings: 1) the uncompressed cache, served by FlashMLA \citep{deepseek2025flashmla} on GLM-4.7-Flash and by FlashInfer on GPT-OSS-120B \citep{ye2025flashinfer}; 2) KVzip at $20\times$, whose kept tokens are uncompressed rows read by the same two kernels; 3) the default
\methodpp{} cache, whose codes are unpacked one layer at a time; and 4) the
kernel-aligned \methodpp{} cache, read directly by our kernel.
We describe further details on how each cache is served and the measurement protocol in Appendix~\ref{app:kernel}.

\begin{figure}[H]
\centering
\includegraphics[width=0.85\linewidth]{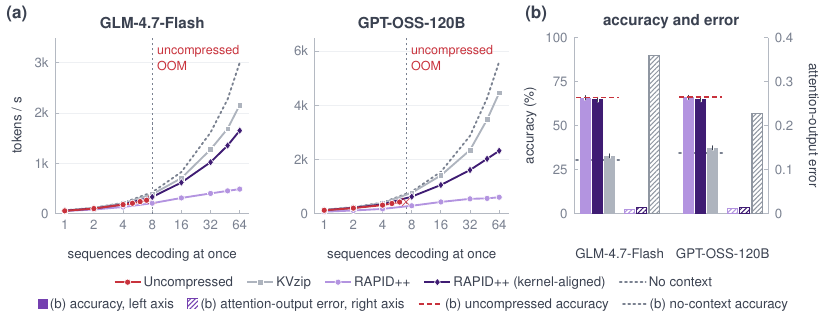}
\caption{Serving at $20\times$ on one H100, on LongHealth contexts of 51K
to 59K tokens. \textbf{(a)} Decode throughput against batch  size. \textbf{(b)} Accuracy over the original and the extended
LongHealth questions (solid bars, left axis), and attention-output
error on the question tokens (hatched bars, right axis).}
\label{fig:serving}
\end{figure}

\myparagraph{Results.} The uncompressed cache runs out of memory beyond 7 contexts on GLM-4.7-Flash and 6 on GPT-OSS-120B
(Figure~\ref{fig:serving}a). The kernel-aligned \methodpp{} cache, at 64 contexts, generates $6.2\times$ and $5.4\times$ more tokens per second than the largest
uncompressed batch. %
At batch of size one, our kernel's attention read is faster than the uncompressed read on GLM-4.7-Flash, and as fast on GPT-OSS-120B (Table~\ref{tab:serving-latency}). The kernel-aligned restrictions on compression cost about one point of accuracy: averaged over the original and the extended LongHealth questions, the kernel-aligned cache is 0.9 and
1.1 points below the default \methodpp{} cache
which is $3.4\times$ and $3.8\times$ slower. KVzip
is $1.3\times$ and $1.9\times$ faster than our
kernel, but it does not keep the answers at this ratio (33 and 37
percent, against our 65).

\section{Limitations and Future Work}
\label{sec:limitations}
\vspace{-2ex}

\myparagraph{The optimization problem.} Eqn.~\eqref{eq:objective} is hard to optimize directly due to its
discrete bit-allocation decisions \citep{wu2018mixed}. RAPID produces a feasible solution but not by minimizing Eqn.~\eqref{eq:objective} directly. We expect that algorithms that more directly solve Eqn.~\eqref{eq:objective}, e.g., by developing a continuous relaxation, and apply gradient-based optimizations to it could further enhance performance. In particular, once we get to last-step refinement, the bit allocation is frozen, which may be suboptimal.

\myparagraph{Improved quantization.} The current approximation may benefit from more quantization strategies, including support for non-integer effective precision budgets. See, e.g., \cite{vqbench}.
Also, our quantization patterns are quite rigid, in order to save the space on storing the pattern itself. There could be alternative patterns: e.g., for each latent, specify the prefix $p_b$ length of $b$-bit quantized coordinates (in our experiments, the coordinate bit-precision is almost decreasing in index $j$).

\textbf{Decoding kernel.} Our decode kernel (Section~\ref{sec:serving}, Appendix~\ref{app:kernel}) is a research prototype, and yet to be integrated into an inference engine such as vLLM or SGLang. Aligning the allocation with the requirements of the kernel also needs more work: e.g., a promising next step is a solver that prices the allocation by the measured decoding time, instead of the bytes stored on the device.

\textbf{Online/streaming compaction.} Long-context interactions provide a natural setting for online KV-cache compaction. Extending RAPID to support iterative compression, together with evaluating its feasibility in resource-constrained environments with limited memory and computational capacity, remains an important direction for future work.

\textbf{Further compression through end-to-end adaptation.} As observed in Appendix~\ref{sec:e2e}, adding an additional end-to-end training stage using a relatively small dataset can improve the achievable compression rate while preserving the original model quality. Further investigation is needed to characterize and improve the extent of compression achievable through this adaptation stage.

\newpage
\subsection*{AI use statement}

In this work, we used generative AI tools primarily for algorithm implementation, and running experiments, as well as for limited polishing of writing. AI tools were also used for finding all the (quite substantial) relevant literature.

We have not used generative AI tools for ideating, and generating the main steps of the algorithm. Nearly all fundamental ideas (e.g., using latent decomposition, with variable dimension and bit allocations, refinement) came from the authors.

We have reviewed all AI-assisted work. {\em Implementations:} the code was verified and tested by at least 2 persons. In order to ensure the claimed compression ratios, our code outputs the compressed KV cache in a special format file \texttt{.rapid}, which is how we measure the compression. {\em Writing:} while AI had input into the writing process, the authors rewrote, polished, or reviewed all AI output.

We take full responsibility for the final content of this work,
including text, claims or artifacts produced with the aid of generative AI.

\subsection*{Ethics statement}

Our work focuses on efficiency of now-standard parts of LLMs. We do not feel that our work raises questions regarding the Code of Ethics.

\subsection*{Reproducibility statement}

We release the full source code of \method{} and \methodpp{}, including
every baseline we ran, as supplementary material. The repository contains
the configuration of every experiment in the paper. The
algorithm is specified in Section~\ref{sec:rapid}; the reference queries,
the storage accounting, and every hyperparameter of the allocation and the
refinement are given in Appendix~\ref{apx:algorithmAppendix}, and the
models and the adaptations for each architecture in
Appendix~\ref{app:models}. The benchmarks, baselines, and evaluation
settings are described in Section~\ref{sec:experiments}, the answer
protocol in Appendix~\ref{app:protocol}, and every result behind the
figures is listed in Appendix~\ref{app:lh-full}. The construction and
validation of the extended LongHealth questions are described in
Appendix~\ref{app:lhx}, and the questions themselves and the prompts that
generated them are included with the code. All models and public
benchmarks we use are openly available.

\bibliographystyle{iclr2027_conference}

\bibliography{references}

\clearpage
\appendix

The appendix follows the order in which the main text relies on it: further related work
(Appendix~\ref{apx:related}), the
algorithm (Appendix~\ref{apx:algorithmAppendix}), the models
(Appendix~\ref{app:models}), the benchmarks, the answer protocol, and the baselines (Appendix~\ref{app:benchmarks}), and every result behind the figures and tables (Appendix~\ref{app:lh-full}); ablations of design choices (Appendices~\ref{app:ablation} and~\ref{app:allocation}), our components added to the baselines (Appendix~\ref{app:baselines}), end-to-end training (Appendix~\ref{sec:e2e}), additional model and benchmark (Appendix~\ref{sec:additional}); time and memory of compression (Appendix~\ref{app:timing}), the relation between the attention-output error, the reconstruction error of the keys and values, and the answers (Appendix~\ref{app:attn-kv}), the choice of objective and of reference queries (Appendix~\ref{app:objectives}), and the serving kernel (Appendix~\ref{app:kernel}).

\section{Additional related work}
\label{apx:related}

\myparagraph{Compressing the context rather than the cache.}
Text-space methods shorten the prompt itself, for example by dropping
low-information tokens~\citep{jiang2023llmlingua}. Soft-prompt methods
train the model to write the context into a few continuous vectors: gist
tokens~\citep{mu2023gist}, AutoCompressors~\citep{chevalier2023autocompressors},
and the in-context autoencoder~\citep{ge2024icae}. Both descend from prefix
tuning~\citep{li2021prefix}, which optimizes a short KV prefix per task, and
from context distillation~\citep{snell2022distilling}, which trains the model
to behave as if the context were present; Cartridges
\citep{eyuboglu2025cartridges} combines the two per context. All of these
train the model, or train per model. \method{} operates on the cache the
frozen model produced and needs only each layer's attention projections.

\myparagraph{Architectures with smaller caches.}
Multi-query~\citep{shazeer2019mqa} and grouped-query
attention~\citep{ainslie2023gqa} share KV heads across query heads;
multi-head latent attention~\citep{deepseekai2024deepseekv2} caches one
low-dimensional latent per token from which every head's keys and values
are up-projected; cross-layer attention~\citep{brandon2024cla} and
YOCO~\citep{sun2024yoco} share the cache across layers; hybrid models
interleave global layers with sliding-window layers
\citep{gemmateam2026gemma4,openai2025gptoss}. These choices are made at
training time. Every model in Table~\ref{tab:models} uses at least one of
them, so the ratios we report are on top of the architecture's own savings.
MLA is the template for our per-layer latent
(Section~\ref{sec:rapid-representation}), applied after the fact to a realized
cache, with a rank chosen per token.

\myparagraph{Eviction and merging.}
StreamingLLM~\citep{xiao2024streamingllm} keeps a window plus the first few
tokens; Scissorhands~\citep{liu2023scissorhands} and
H$_2$O~\citep{zhang2023h2o} keep tokens that have received the most
attention; FastGen~\citep{ge2024fastgen} chooses a policy per head from its
attention profile; TOVA~\citep{oren2024tova} evicts by the attention of the
most recent token; SnapKV~\citep{li2024snapkv} scores tokens from an
observation window at the end of the prompt; PyramidKV~\citep{cai2024pyramidkv}
shrinks the budget with depth and Ada-KV~\citep{feng2024adakv} redistributes
it across heads; KeyDiff~\citep{park2025keydiff}, KVzip~\citep{kim2025kvzip},
and Expected Attention~\citep{devoto2025expectedattention} score without the
question, respectively by key dissimilarity, by the attention received while
the model reconstructs the context, and by the expected attention under a
Gaussian model of future queries; DuoAttention~\citep{xiao2025duoattention}
keeps full caches only for retrieval heads; Random
Attention~\citep{wang2026randomattention} evicts generated reasoning tokens
rather than the prompt. Merging methods fold evicted pairs into retained
ones instead of dropping them~\citep{zhang2024cam,wan2025d2o,wang2024kvmerger};
GRKV~\citep{peng2026grkv} does so by a ridge regression that minimizes the
attention-output discrepancy between the compressed and the full cache, the
closed-form relative of our objective among merging methods. The audit of
\citet{luo2026queryvisibility} shows that scorers which see the question at
compression time lose most of their advantage when it is withheld, the
setting that cache reuse requires; we run every eviction baseline in that setting.
In \eqref{eq:objective} eviction is the case in which every retained coordinate keeps
full precision, and the attention-coreset lower bounds of
\citet{chen2026tightboundsstreamingattention,liberty2026nearlyoptimal,cohen2026queryoblivious}
show that this case can require many retained pairs.

\myparagraph{Precision.}
KIVI~\citep{liu2024kivi} quantizes keys per channel and values per token at
2--4 bits; KVQuant~\citep{hooper2024kvquant} adds non-uniform codebooks and
outlier handling; GEAR~\citep{kang2024gear} adds a low-rank residual and a
sparse outlier term; MiKV~\citep{yang2024mikv} stores low-importance tokens
at low precision instead of evicting them; TurboQuant~\citep{zandieh2025turboquant}
rotates before scalar quantization and RateQuant~\citep{zuo2026ratequant}
allocates bit widths across heads by reverse water-filling.
Lexico~\citep{kim2025lexico} replaces scalar quantization by sparse coding
over a universal dictionary. All keep every token and every coordinate;
\method{} uses scalar Lloyd--Max codebooks as one axis of a budget in which
precision competes with rank and with the token itself.

\myparagraph{Low rank.}
One family fixes the basis per model: Eigen Attention~\citep{saxena2024eigen},
LoRC~\citep{zhang2024lorc}, and Palu~\citep{chang2025palu} derive it from the
weights or a calibration set, and fuse the reconstruction into the attention read,
as our decode path does. MatryoshkaKV~\citep{lin2024matryoshkakv} trains
orthogonal projections with nested ranks; STAR-KV~\citep{bhatnagar2026starkv}
learns per-head ranks by soft thresholding. Another computes it per context,
as we do: xKV~\citep{chang2025xkv} takes one SVD across a group of layers;
ShadowKV~\citep{sun2025shadowkv} keeps low-rank pre-RoPE keys on the GPU and
offloads the values; OjaKV~\citep{zhu2026ojakv} updates the basis online by
Oja's rule during prefill and decoding; S$^4$R~\citep{s4r2026} takes a
truncated SVD over sampled tokens and reconstructs only the tokens a query
needs; eOptShrinkQ~\citep{eoptshrinkq2026} chooses the rank by optimal
singular-value shrinkage and quantizes the residual. In all of these the rank
is set per layer or head, not per token, and the projected cache is served as
it is. The methods that do vary the rank per token, MixedDimKV, VarRate, and
DynaKV~\citep{miao2026mixeddimkv,esmat2026varrate,lu2026dynakv}, are
discussed in section~\ref{sec:related-work} and in the next paragraph.
\method{} differs from both families in the same way: a rank per token and a precision per coordinate
under one budget, allocated across layers by measured sensitivity, and a
refinement of the stored values against the attention output.

\myparagraph{Joint allocation of rank, precision, and tokens.} Section~\ref{sec:related-work} names the methods that allocate more than one axis under a common budget; this paragraph gives what each of them does. MixedDimKV~\citep{miao2026mixeddimkv} projects each head onto a PCA basis of the current context, gives every token one of four candidate dimensions, and solves the allocation as a Lagrangian dual by bisection; VarRate~\citep{esmat2026varrate} water-fills a graded prefix rank per token, above a floor, over a basis fixed per model from calibration data; DynaKV~\citep{lu2026dynakv} learns a gate that sets each token's rank from its content. All three allocate rank only, take their importance signal from the last tokens of the prompt (the question, when present) or from the token itself, stop at the allocation, and are evaluated mainly at $5\times$--$16\times$ with the question in the prompt; VarRate reports losing 3.5--5.5 points without it. RDKV~\citep{zhang2026rdkv} treats eviction and quantization as endpoints of one bit-allocation problem solved by reverse water-filling; MoE-nD~\citep{sun2026moend} picks a per-layer eviction and quantization configuration greedily; KV-COBRA~\citep{ha2026kvcobra} co-optimizes a rank and a bit width per head on the spectrum of the key projection, and JoLT~\citep{krishnan2026jolt} allocates Tucker ranks and residual bit widths per layer group with a single Lagrangian dual. MixedDimKV is among our baselines (Appendix~\ref{app:lh-full}), run like every other method before any question is known.

\myparagraph{Sparse and retrieval attention.}
Quest~\citep{tang2024quest}, RetrievalAttention~\citep{liu2024retrievalattention},
and MagicPIG~\citep{chen2025magicpig} keep the full cache and read only a
query-dependent part of it at each decode step, through page metadata, a
vector index, or LSH sampling. They cut the bytes read per step, not the
bytes stored, and are complementary: a compressed latent can be indexed and
read sparsely in the same way.

\myparagraph{Test-time memory.} GradMem~\citep{kuratov2026gradmem} and Titans~\citep{behrouz2025titans} write context into a memory by gradient descent at test time, with the memory and its update rule meta-trained; this makes GradMem's writing fast, in a few steps, but ties the memory to the meta-trained model and budget. Cartridges is per-context test-time training of a KV prefix, and Diaz~\citep{diaz2025learnedstructure} improves its convergence through Sampled Chunk Initialization. \method{}'s refinement is also test-time gradient descent, but on a layer-local objective, with the model frozen and never loaded.

\myparagraph{Second-order sensitivity.}
Weighting a compression error by the curvature of a loss goes back to pruning
\citep{lecun1990obd,hassibi1993obs} and guides mixed-precision quantization of weights \citep{dong2019hawq}. Fisher- and activation-weighted SVD factorize weight matrices in a sensitivity metric
\citep{hsu2022fwsvd,chekalina2026gfwsvd,wang2025svdllm}. For KV caches, sensitivity has also been used to fit per-model quantizers of the full cache from calibration data: KVQuant \citep{hooper2024kvquant} fits sensitivity-weighted codebooks, and WUSH-KV \citep{chen2026wushkv} builds invertible transforms of the keys and values from second-order statistics, including Hessians of the attention output. \method{} takes the curvature of each layer's attention-output error on queries from the context itself, and uses it twice: as the metric of the SVD and as the cost of every coordinate in the allocation.

\myparagraph{Bit allocation.}
Trading a hard budget for a price per bit is the generalized Lagrange
multiplier method of \citet{everett1963generalized}; its use for allocating
bits among quantizers is due to \citet{shoham1988efficient}, surveyed by
\citet{ortega1998ratedistortion}, and reverse water-filling is its closed
form for Gaussian sources~\citep[Thm.~10.3.3]{cover2006elements}.
KVTC~\citep{kvtc2025} applies the same transform-coding pipeline, a PCA
basis, per-dimension bit allocation, and entropy coding, to caches in
storage, decompressing them before use. Problem
\eqref{eq:apx-allocation} is a multiple-choice knapsack~\citep{sinha1979mckp}
with two structural constraints, a prefix per token and one width per
coordinate. RDKV, RateQuant, KV-COBRA, and JoLT use the same tools with a
rank or bit width per head or layer group, and MixedDimKV with a dimension
per token at a fixed width; in each of them the relaxed problem separates,
and for MixedDimKV a Shapley--Folkman argument bounds the duality gap by a
constant. Ours does not separate, because the width of a coordinate is
shared by every token that keeps it, which is why the relaxed problem is
solved by alternation (Appendix~\ref{apx:rapid-allocation}).

\myparagraph{Encoder--decoder and amortized compression.}
A separate line trains the model to read a shorter sequence of continuous
tokens in place of the context
\citep{ge2024icae,chevalier2023autocompressors,mu2023gist}.
LCLM~\citep{li2026lclm} scales this up: a 0.6B encoder maps each block of
$N\in\{4,8,16\}$ tokens to one latent that a 4B decoder consumes, with
encoder and decoder continually pre-trained together on about 350B tokens.
The decoder prefills $N\times$ fewer positions, so compression is faster
than a full prefill and the result is an ordinary KV cache that standard
engines serve. In exchange, the ratio is fixed at training time, every base
model and ratio needs its own training run, and the decoder is no longer
the original model. On Qwen3-4B, in our runs of the released mean-pooling
models (Table~\ref{tab:main}), LCLM is 3.7 points below the uncompressed
cache on LongHealth at $8\times$ and 11.3 at $16\times$ (its authors report
6.0 and 10.5 on their LongHealth set), and 34.4 below on RULER at
$16\times$. Two amortized compressors work on the
cache itself rather than on the tokens. Still~\citep{oneill2026still}
trains a small Perceiver per layer, once per model against the frozen base
model, that reads the full cache and emits compact keys and values in one
forward pass, at $8\times$--$200\times$, and can be applied again as the
context grows; RestoreKV~\citep{jiang2026restorekv} keeps query-agnostic
eviction and adds a small restore cache, generated in one pass by LoRA
adapters trained once by self-distillation; at $20\times$ in our runs it
is 8 and 12 points below the uncompressed cache on LongHealth, and 34 and 33
below on RULER, on Qwen3-4B and Llama-3.1-8B. All of these amortize a
training run per model over every later context. \method{} is the
complementary point in this space: no training, any frozen model, any
ratio chosen per context, and within 2.3 points of the uncompressed cache
at $20\times$ on LongHealth and RULER, at the price of a per-context optimization that
a feed-forward compressor does not pay. The two compose: \method{}
compresses the cache of an LCLM decoder, or the compact cache Still emits,
like any other.

\myparagraph{Benchmarks and protocols.}
SCBench~\citep{li2025scbench} evaluates long-context methods across the
KV-cache lifecycle, with shared contexts reused over multi-turn and
multi-request workloads, and reports that sub-linear-memory methods degrade
once the cache is reused; \citet{agrawal2026benchmarking} measure eviction,
quantization, and merging methods jointly on task quality and serving
throughput and find that the compression ratio alone predicts neither.
Together with the query-visibility audit above, these studies motivate our
protocol: one compressed cache per context, all questions answered from it,
budgets matched in bytes including side information, and per-question
comparisons paired with the uncompressed cache.

\section{Algorithm details}
\label{apx:algorithmAppendix}

This appendix gives the full description of the three steps of
Section~\ref{sec:rapid}, with every hyperparameter.

\subsection{Notation, objective, and reference queries}

Each attention layer has $H_Q$ query heads and $H_{KV}$ key--value (KV)
heads of dimension $d$; in grouped-query attention (GQA)
\citep{ainslie2023gqa} $H_{KV}<H_Q$ and query head $h$ reads KV head
$g(h)$. Keys are stored after positional encoding. For a query
$q_{\ell ih}$ of head $h$ at position $i$, the layer computes
\begin{equation}
 a_{\ell ih}=\operatorname{softmax}\!\Bigl(
   \tfrac{1}{\sqrt d}\,q_{\ell ih}K_{\ell,g(h)}^{\top}+m_{i}\Bigr),
 \qquad
 o_{\ell i}=\operatorname{Concat}_{h=1}^{H_Q}\bigl(a_{\ell ih}V_{\ell,g(h)}\bigr)\,W_{O,\ell},
\label{eq:apx-attention}
\end{equation}
where $K_{\ell,g}$ is the block of KV head $g$ and $m_i$ is the causal
mask; $a_{\ell iht}$ is the weight query $i$ of head $h$ places on
cached token $t$. Only the cached rows are approximated; everything
else in \eqref{eq:apx-attention} stays frozen.

\myparagraph{Per-layer objective.}
For layer $\ell$, $\mathcal I_\ell$ indexes the reference queries,
$o^{\mathrm{tgt}}_{\ell i}$ is \eqref{eq:apx-attention} on the exact
cache, and $\hat o_{\ell i}$ is the same computation on the compressed
cache. Both are taken after $W_{O,\ell}$, where attention enters the
residual stream, and both use the same query, formed from the layer
input that the uncompressed model produced (\emph{teacher forcing}).
The layer's term in \eqref{eq:objective} is the relative error
\begin{equation}
 \mathcal L_\ell
 =\frac{\sum_{i\in\mathcal I_\ell}\|\hat o_{\ell i}-o^{\mathrm{tgt}}_{\ell i}\|_2^2}
       {\sum_{i\in\mathcal I_\ell}\|o^{\mathrm{tgt}}_{\ell i}\|_2^2},
 \qquad \mathcal L=\tfrac1L\textstyle\sum_\ell\mathcal L_\ell .
\label{eq:apx-layer-loss}
\end{equation}
Under teacher forcing a compression error in layer $\ell$ does not
change the queries of layer $\ell+1$, so each $\mathcal L_\ell$ can be
measured, and optimized, on its own.

\myparagraph{Reference queries.}
During prefill we record, at every layer and position, the layer input
and the attention output, and rebuild the query from the input with the
layer's own weights when it is needed. These prefill queries are the
reference set of \method{}: every position of the context, reading the
tokens before it, as in H2O \citep{zhang2023h2o}. \methodpp{} uses
repeat-context queries instead, introduced by KVzip \citep{kim2025kvzip} and
used as reference queries by Attention Matching
\citep{zweiger2026attentionmatching}: the context is fed once more after
the exact cache, so that every query reads all $T$ tokens. Unlike KVzip,
we feed the raw context without a repeat instruction, in blocks of
2,048 tokens. Every step of the algorithm uses the same reference
set, so the two variants differ only in it. Appendix~\ref{app:objectives} compares these queries with queries from generated conversations and from the test questions themselves.

\subsection{Step 1: representation}
\label{apx:rapid-representation}

\myparagraph{Shared layer basis.}
The keys and values of layer $\ell$,
concatenated, form $X_\ell=[K_\ell\,|\,V_\ell]\in\R^{T\times D}$, one row per token. The basis is the SVD of these rows in the curvature metric of the layer (Section~\ref{sec:rapid}). One backward pass over the reference queries, with one random sign vector per block of queries, gives the gradient $g_b\in\R^{T\times D}$ of the probed attention outputs of block $b$ with respect to the cached rows, and \begin{equation} M_\ell=\textstyle\sum_b g_b^{\top}g_b\in\R^{D\times D}, \qquad \Omega_\ell=\bigl((1-\gamma)\,\bar M_\ell+\gamma I\bigr)^{1/2}, \label{eq:apx-metric} \end{equation} where $\bar M_\ell$ is $M_\ell$ scaled to unit mean eigenvalue and $\gamma=0.1$ shrinks it toward the identity ($\gamma=1$ is the plain SVD). We
split the SVD $X_\ell\Omega_\ell=U_\ell\Sigma_\ell W_\ell^\top$ evenly between two
factors,
\begin{equation}
 X_\ell=C_\ell P_\ell,
 \qquad C_\ell=U_\ell\Sigma_\ell^{1/2}\in\R^{T\times R},\;
        P_\ell=\Sigma_\ell^{1/2}W_\ell^\top\Omega_\ell^{-1}\in\R^{R\times D},
\label{eq:apx-factorization}
\end{equation}
of rank $R=\min\{T,D\}$, with coordinates ordered by
$\sigma_{\ell j}=\Sigma_\ell[j,j]$. Row $t$ of $C_\ell$ represents token
$t$, and $P_\ell$ is shared by the layer and rebuilds all $H_{KV}$
heads. Truncating the factorization at any rank minimizes
$\|(X_\ell-C_\ell P_\ell)\,\Omega_\ell\|_F^2$, the second-order model of
the layer's attention-output error with the curvature pooled over the
tokens, where the plain SVD minimizes the reconstruction error of the
rows; Appendix~\ref{app:attn-kv} compares the two. Appendix~\ref{app:models} adapts the basis to GLM-4.7-Flash, whose cache is already a latent.

\myparagraph{Layout.}
Token $t$ keeps the prefix of its first $r_{\ell t}$ coordinates, and
coordinate $j$ is quantized to $b_{\ell j}$ bits by a codebook
$\mathcal Q_{\ell j}$ of $2^{b_{\ell j}}$ centers, shared by all tokens
that keep it:
\begin{equation}
 \widehat C_\ell[t,j]=
 \begin{cases}
 \mathcal Q_{\ell j}\bigl(C_\ell[t,j]\bigr),& j\le r_{\ell t},\\
 0,& j>r_{\ell t},
 \end{cases}
 \qquad\text{hence}\qquad
 \beta_{\ell tj}=b_{\ell j}\cdot\mathbf 1\{j\le r_{\ell t}\}.
\label{eq:apx-layout}
\end{equation}
Prefix lengths are multiples of 8, so a token stores its length as an
index into this menu. A token with $r_{\ell t}=0$ is evicted from the
layer: it stores nothing there and is masked out of the layer's softmax.
A token may also keep its exact bf16 row in a layer in place of a prefix,
which is one more entry of the menu. There is no floor on the prefix and
no quota of evicted or exact tokens: the allocation of Step~2 decides all
three. Prefixes keep the side information small: naming $r_{\ell t}$
arbitrary coordinates out of $R$ takes
$\log\binom{R}{r_{\ell t}}\approx r_{\ell t}\log R$ bits, a prefix
length $\log R$.

\myparagraph{Storage accounting.}
The models store their cache in bf16, so the uncompressed cache of a
context occupies $B_{\mathrm{full}}=16\,D\,T\,L$ bits when every layer
is compressed. A compressed cache stores $\beta_{\ell tj}$ bits for
coordinate $j$ of token $t$ in layer $\ell$, plus the side information
$B_{\mathrm{side}}$: the projections $P_\ell$ in bf16, the codebooks in
fp16, one index into the prefix menu per token and layer, a 4-bit width code per coordinate, and the rows that are kept exact, in bf16. A compression ratio of $\rho$ means a budget
$B=B_{\mathrm{full}}/\rho$ for everything that is served, relative to
the cache the model stores natively (see Appendix~\ref{app:models} for
caches that are not a plain $[K\,|\,V]$). Our code writes every
compressed cache to a \texttt{.rapid} file. The ratios we report are
measured on that file, and every score in this paper is computed from the file read back. Table~\ref{tab:timing-memory} splits the file into its parts for each model.

\subsection{Step 2: bit allocation}
\label{apx:rapid-allocation}

\myparagraph{Cost model.}
The cost $c_{\ell tj}(b)$ approximates the increase in
\eqref{eq:objective} caused by storing coordinate $(\ell,t,j)$ at $b$
bits ($b=0$: dropped). It is the diagonal part of the second-order model
of Section~\ref{sec:rapid} and has two factors.
\begin{enumerate}
\item \emph{Sensitivity.} With $g_{bt}\in\R^{D}$ the probe gradient of
block $b$ at the row of token $t$ (the same backward pass that gives
$M_\ell$),
\begin{equation}
 F_{\ell tj}=\textstyle\sum_b\bigl(P_\ell[j,:]\,g_{bt}\bigr)^2,
\label{eq:apx-importance}
\end{equation}
an estimate of $[P_\ell\,G_{\ell,tt}\,P_\ell^{\top}]_{jj}$: the increase
of $\mathcal L_\ell$ per unit of squared error in the latent entry
$C_\ell[t,j]$. It is specific to the token and to the coordinate, and it
is in the same units in every layer, because $\mathcal L_\ell$ is a
relative error. The gradients of the metric pass are kept and projected
through $P_\ell$ after the factorization, so the sensitivities need no
second pass; when the gradients do not fit in memory they are computed
again with the same sign vectors.
\item \emph{Quantization error.} For every coordinate $j$ and width $b$
in the menu $\mathcal B=\{0,2,3,4,8,16\}$, a
Lloyd--Max codebook \citep{lloyd1982least,max1960quantizing} of $2^b$
centers is fitted to the column $C_\ell[:,j]$, weighted by
$F_{\ell tj}$ and started from a uniform grid;
$e_{\ell j}(b)$ is its weighted mean squared error.
\end{enumerate}
Combined,
\begin{equation}
 c_{\ell tj}(b)=
 F_{\ell tj}\cdot
 \begin{cases}
 C_\ell[t,j]^2,& b=0,\\
 e_{\ell j}(b),& b\in\mathcal B\setminus\{0\}.
 \end{cases}
\label{eq:apx-cost}
\end{equation}
The cost has no free parameter and takes one backward pass.
Appendix~\ref{app:probes} shows that more passes or another random seed
change neither the allocation nor the result, and
Appendix~\ref{app:allocation} shows the allocation the cost produces.

\myparagraph{The allocation problem and its solution.}
The allocation minimizes the total cost within the budget,
\begin{equation}
 \min_{\mathbf r,\mathbf b}\;
 \sum_{\ell,t,j}c_{\ell tj}\bigl(\beta_{\ell tj}\bigr)
 \quad\text{s.t.}\quad
 \sum_{\ell,t}\sum_{j\le r_{\ell t}}b_{\ell j}
 +B_{\mathrm{side}}(\mathbf r,\mathbf b)\le B,
\label{eq:apx-allocation}
\end{equation}
with $\beta_{\ell tj}$ given by \eqref{eq:apx-layout}. For a price
$\lambda\ge0$ per stored bit we drop the constraint and minimize
\begin{equation}
  \sum_{\ell,t,j} c_{\ell tj}\big(\beta_{\ell tj}\big)
  \;+\; \lambda\Big(\sum_{\ell,t,j} \beta_{\ell tj} + B_{\mathrm{side}}\Big),
\label{eq:apx-lagrangian}
\end{equation}
which splits into one problem per layer. Within a layer it does not
separate, since $b_{\ell j}$ is shared by every token that keeps
coordinate $j$, so we alternate two exact block updates:
\begin{itemize}
  \item \emph{Token prefix.} With the widths fixed, token $t$ chooses the
  prefix $r_{\ell t}$ on the menu maximizing
  $\sum_{j \le r}\big[c_{\ell tj}(0) - c_{\ell tj}(b_{\ell j}) - \lambda\, b_{\ell j}\big]$,
  one cumulative sum per token. The empty prefix evicts the token, and the token keeps its exact row instead when the bits of that row cost less at price $\lambda$ than the error and the bits of its best prefix.
  \item \emph{Bits per coordinate.} With the prefixes fixed, coordinate
  $j$ takes the width in $\mathcal{B}$ minimizing the summed cost of its
  keepers plus $\lambda$ times their bits and its codebook; the rank of the layer is the prefix length beyond which the keepers' gain no longer exceeds $\lambda$ times the bits of the projection rows.
\end{itemize}

Each price runs four alternations, and at most 80 bisection steps find the smallest $\lambda$ whose allocation fits in $B$, stopping once the stored size is within $10^{-3}$ of the budget. The price is shared by all layers, so the split of the budget across layers is an output of the solve and not a setting (Appendix~\ref{app:allocation}). An exact minimizer of \eqref{eq:apx-lagrangian} would be optimal among all allocations of its size \citep{everett1963generalized}, the standard guarantee of Lagrangian bit allocation \citep{shoham1988efficient}. The alternation instead returns a point at which no token can improve its prefix and no coordinate its width at price $\lambda$: every stored bit, in any layer, saves at least $\lambda$ of surrogate error and every unstored bit at most $\lambda$, the equal-slope condition that reverse water-filling instantiates for
Gaussian sources \citep[Thm.~10.3.3]{cover2006elements}.

\myparagraph{Refitting the projection.}
The projection $P_\ell$ of \eqref{eq:apx-factorization}  is optimal for the unquantized latents, but
the cache serves $\widehat C_\ell$: the latents truncated to the solved prefixes and rounded to the solved codebooks. With $\widehat C_\ell$
fixed, two least-squares problems with closed forms refit the projection. The first refits all of it to the exact rows,
\begin{equation}
 P_\ell^{\star}
 =\bigl(\widehat C_\ell^{\top}\widehat C_\ell+\mu_\ell I\bigr)^{-1}
  \widehat C_\ell^{\top}X_\ell,
 \qquad
 \mu_\ell=10^{-6}\cdot\tfrac1R\operatorname{tr}\bigl(\widehat C_\ell^{\top}\widehat C_\ell\bigr),
\label{eq:apx-refit}
\end{equation}
and is kept only if it lowers
$\|(X_\ell-\widehat C_\ell P)\,\Omega_\ell\|_F^2$, the error in the
metric of the factorization. The second uses the fact that, with the
served keys fixed, the attention output is linear in the value half of
the projection: that half is refitted by ridge least squares to the
attention outputs of the reference queries on the exact cache, with the
evicted tokens masked as the served cache masks them, and is kept per
layer only if it lowers $\mathcal L_\ell$. Both refits change the values
of the projection only: the prefixes, widths, codebooks, and stored size
are unchanged. Without the second refit the attention-output error on
the question tokens is 31 to 76 percent higher
(Appendix~\ref{app:ablation}). The refitted cache is the cache we call \methodpp{} (or \method{}) \emph{without refinement} in our figures and tables, and the initialization of Step~3.

\subsection{Step 3: refinement}
\label{apx:rapid-refinement}

In \eqref{eq:rapid-refinement}, $\Pi_\ell$ is the solved prefix mask and
$\mathcal Q_\ell$ rounds every kept coordinate to its solved codebook.
The rounding has no useful gradient, so the backward pass treats it as
the identity (a straight-through estimator), while the forward pass
reads the quantized values, so the loss is measured on the cache that
will be served. Only the latents are quantized; $P_\ell$ is trained in
full precision and stored in bf16. Each layer's subproblem holds only
its latents, projection, and reference queries.

\myparagraph{The update.}
Every step accumulates the gradient over the reference blocks of 2,048
positions, using every second query of a block, before one Adam update. The step is relative: tensor $p$
receives the learning rate
$\eta_p=\eta\,\mathrm{RMS}(p)/\operatorname{median}_{p'}\mathrm{RMS}(p')$,
so the latents and the projection move by the same fraction of their
size. We use $\eta=3\times10^{-3}$ and 8 steps ($3\times10^{-4}$ and 16
steps for Gemma-4-31B), and a layer keeps the result of its steps only
if its loss fell. The cache after the steps is the cache we call \methodpp{} (or \method{}). The steps are optional: at $10\times$ and $20\times$
they change the results little, and at $50\times$ they matter on the two
larger models (Section~\ref{sec:benchmarks}).
Appendix~\ref{app:probes} varies their number and the learning rate, and
Table~\ref{tab:settings} lists every setting of the algorithm.

\begin{table}[H]
\centering\footnotesize
\begin{tabular}{p{3.9cm}p{6.6cm}l}
\toprule
Setting & Value & Varied in \\
\midrule
Reference queries & repeat read of the context (\methodpp{}), prefill read (\method{}) & Appendix~\ref{app:objectives} \\
Query block & 2,048 tokens & \\
Backward passes for the curvature & 1, one random sign vector per block & Table~\ref{tab:probes} \\
Shrinkage of the metric, $\gamma$ & 0.1 & Table~\ref{tab:shrink-widths} \\
Prefix lengths & multiples of 8, the empty prefix (eviction), or the exact row & Table~\ref{tab:ablation} \\
Bit widths, $\mathcal B$ & 0, 2, 3, 4, 8, 16 & Table~\ref{tab:shrink-widths} \\
Codebooks & Lloyd--Max, sensitivity-weighted, 15 iterations from a uniform grid & Table~\ref{tab:ablation} \\
Alternations per price & 4 & \\
Price search & bisection, at most 80 steps, size within $10^{-3}$ of the budget & \\
Refits of the projection & rows (ridge $10^{-6}$), then values (ridge $10^{-4}$) & Table~\ref{tab:ablation} \\
Gradient steps & 8, Adam, relative step $3\times10^{-3}$, every second query & Table~\ref{tab:steps-lr} \\
\bottomrule
\end{tabular}
\caption{The settings of \method{} and \methodpp{}. They are the same for every model, context, and ratio
of this paper, except the gradient steps on Gemma-4-31B (16 steps at $3\times10^{-4}$).}
\label{tab:settings}
\end{table}

\section{Models and architecture adaptations}
\label{app:models}

Table~\ref{tab:models} lists the models and their caches. \method{}
needs only the rows a layer caches and the attention that reads them;
three designs depart from a plain $[K\,|\,V]$ cache and need small
adaptations.

\begin{table}[H]
\centering
\small
\setlength{\tabcolsep}{4.5pt}
\resizebox{\linewidth}{!}{%
\begin{tabular}{llllrrrrr}
\toprule
Model & Params & Attention & Local window & Layers & $L$ & $H_Q$ & $H_{KV}$ & $D$ \\
\midrule
Llama-3.2-3B  & 3.2B & GQA & -- & 28 & 28 & 24 & 8 & 2048 \\
Qwen3-4B      & 4.0B & GQA & -- & 36 & 36 & 32 & 8 & 2048 \\
Llama-3.1-8B  & 8.0B & GQA & -- & 32 & 32 & 32 & 8 & 2048 \\
GLM-4.7-Flash & 30B (3B active) & MLA & -- & 47 & 47 & 20 & -- & 576 \\
Gemma-4-31B   & 31B & GQA, local 5:1 global & 1,024, compressed & 60 & 60 & 32 & 16 / 4 & 8192 / 2048 \\
GPT-OSS-120B  & 117B (5.1B active) & GQA, local 1:1 global & 128, exact & 36 & 18 & 64 & 8 & 1024 \\
\bottomrule
\end{tabular}}
\caption{The models, in increasing size. Attention: grouped-query (GQA)
or multi-head latent (MLA); for the hybrid models, the ratio of local
(sliding-window) to global layers and the window length in tokens.
$L$ is the number of layers we compress, $H_Q$ and $H_{KV}$ the query
and key--value heads, and $D$ the row width: the number of bf16 values
one token occupies in one layer's uncompressed cache, $D=2H_{KV}d$ for
$d$ the head dimension. Gemma-4-31B lists local / global layers.}
\label{tab:models}
\end{table}

\myparagraph{Multi-head latent attention (GLM-4.7-Flash).}
GLM-4.7-Flash does not cache keys and values. It caches one
576-dimensional row per token and layer: a 512-dimensional latent, from
which the model's up-projection produces every head's keys and values,
and a 64-dimensional key that carries RoPE and is shared by all heads.
We compress this row, and $B_{\mathrm{full}}$ counts it, not the keys
and values it expands to. The row is factorized as one, like the
$[K\,|\,V]$ row of the other models. The curvature metric is taken with
respect to the 576 cached values, through the model's up-projection, so
it weighs the two parts of the row by their effect on the attention
output, and the prefix rule and the allocation apply unchanged. At
inference, the model's up-projection is multiplied into $P_\ell$ once,
and attention runs in the latent space as for the other models
(Section~\ref{sec:serving}).

\myparagraph{Local layers.}
GPT-OSS-120B alternates global layers with local layers that attend
only to the last 128 tokens. These windows are 0.2 percent of its cache
on our contexts, so we keep them exact and count them,
$16\cdot128\cdot D$ bits per layer, in both $B_{\mathrm{full}}$ and the
compressed size. Gemma-4-31B interleaves local and global layers at
5:1: 50 of its 60 layers attend a window of 1,024 tokens, with 16 KV
heads of dimension 256, and 10 attend the whole context, with 4 KV
heads of dimension 512. On a 58K-token LongHealth context the windows
hold about a quarter of the cache, so compressing only the global
layers at $30\times$ would shrink the whole cache by $3.5\times$, and
removing the global cache entirely by $3.8\times$. We therefore
compress both kinds of layer and split the allocation into two
problems, one budget for the local layers and one for the global
layers, each at the target ratio, so that every layer competes for bits
only with layers of its own type. The refinement runs unchanged.

\myparagraph{Keys and values from one projection (Gemma-4-31B).}
In Gemma-4-31B's global layers, keys and values come from the same
projection of the token. The keys then receive a learned per-channel
normalization and RoPE, and the values a normalization without a scale
and no rotation. The reference implementation caches both
\citep{wolf2020transformers}, so a global layer stores two vectors per
head where one projection produced both. They are no longer equal but
remain strongly related, which suits the shared basis. We compress the
two stored vectors as they are, so the stored keys already carry the
rotation and the decode path is unchanged. To stay conservative,
$B_{\mathrm{full}}$ counts a single copy per global head; measured
against the cache the implementation actually stores, our $10\times$,
$20\times$, and $50\times$ are about $17\times$, $34\times$,
and $85\times$ with the medium MTOB book in context and
$18\times$, $37\times$, and $92\times$ with the long
one.

\section{Benchmarks and evaluation protocol}
\label{app:benchmarks}

\subsection{Answer protocol}
\label{app:protocol}

We score our algorithms and all baselines with a direct protocol: greedy decoding of at most
32 tokens after the answer tag. Attention Matching instead samples a
brief chain of thought of up to 2,048 tokens, which makes every
evaluation much slower: scoring the caches of one context took about 2 minutes under the direct protocol and about 48 under theirs. We scored the same caches of Qwen3-4B under both protocols
(Table~\ref{tab:protocol}). Chain of thought raises the uncompressed cache by 4.2 points and \methodpp{} by 2.2 to 4.5, and leaves Attention Matching almost where it was (0.8 points at $20\times$, 0.0 at $50\times$). The
order of the methods is the same under both protocols, and the gap
between \methodpp{} and Attention Matching is larger under theirs
(3.8 points instead of 2.2 at $20\times$,
13.8 instead of 9.2 at $50\times$), so the direct
protocol is the conservative choice for \method{}, and it allows cheaper
and hence larger evaluations.

\begin{table}[H]
\centering\small
\begin{tabular}{lccc}
\toprule
Cache & Direct & Chain of thought & Difference \\
\midrule
Uncompressed cache & 77.5 (310) & 81.8 (327) & $+$4.2 \\
\midrule
Attention Matching (self-study), $20\times$ & 75.5 (302) & 76.2 (305) & $+$0.8 \\
\methodpp{} without refinement, $20\times$ & 78.0 (312) & 81.0 (324) & $+$3.0 \\
\methodpp{}, $20\times$ & 77.8 (311) & 80.0 (320) & $+$2.2 \\
\midrule
Attention Matching (self-study), $50\times$ & 67.8 (271) & 67.8 (271) & $+$0.0 \\
\methodpp{} without refinement, $50\times$ & 77.0 (308) & 80.0 (320) & $+$3.0 \\
\methodpp{}, $50\times$ & 77.0 (308) & 81.5 (326) & $+$4.5 \\
\bottomrule
\end{tabular}
\caption{The same caches of Qwen3-4B scored with our direct protocol and with the brief chain-of-thought protocol of Attention Matching, on the four LongHealth contexts: accuracy in percent and, in parentheses, correct answers of 400 (one option order). Attention Matching is the self-study version in its authors' code. Chain of thought: sampled at the model's defaults, up to 2,048 tokens, one sample per question, parsed with their parser.}
\label{tab:protocol}
\end{table}

\subsection{Extended LongHealth questions}
\label{app:lhx}

The extension adds 100 questions to each of the four 5-patient contexts
of Section~\ref{sec:benchmarks} (patients 1--5, 6--10, 11--15, 16--20),
25 in each of four categories. Every question keeps LongHealth's
format: four content options, shuffled, and a fifth option, always E,
stating that the records do not contain enough information. It is the
answer to the unanswerable questions and a distractor everywhere else,
so its presence gives nothing away. Table~\ref{tab:lhx-examples} shows
one question per category next to an original LongHealth question.

\begin{table}[H]
\centering\small
\renewcommand{\arraystretch}{1.25}
\begin{tabular}{p{2.1cm}p{11.2cm}}
\toprule
Category & Question and options (answer in bold) \\
\midrule
LongHealth (original) & From the PSMA-PET-CT scan results for Mr.\ Williams, which vertebra showed the most notable PSMA uptake? \newline C4 \,/\, L1 \,/\, \textbf{Th4} \,/\, Th7 \,/\, L5 \\
Near miss & What was Mr.\ John Williams's serum potassium level upon his admission on November 12, 2022? \newline 5.1 \,/\, 8.6 \,/\, 4.9 \,/\, \textbf{5.8} mEq/L \\
Cross-patient & Which two patients are explicitly documented to have a radiological finding of cardiomegaly? \newline Mrs.\ Anderson and Mrs.\ Sample \,/\, Mrs.\ Sample and Mrs.\ Done \,/\, \textbf{Mrs.\ Anderson and Mr.\ Williams} \,/\, Mr.\ Miller and Mr.\ Williams \\
Timeline & How many days elapsed between the placement of Mrs.\ Anna Sample's port and the administration of Pegfilgrastim? \newline 7 \,/\, 10 \,/\, \textbf{12} \,/\, 15 days \\
Unanswerable & What was Mrs.\ Jane Done's Lactate Dehydrogenase (LDH) level upon her discharge in January 2021? \newline 342 \,/\, 450 \,/\, 366 \,/\, 244 U/L \,/\, \textbf{not enough information} \\
\bottomrule
\end{tabular}
\caption{One extended question per category and an original LongHealth
question, all from the context of patients 1--5. Every extended question
also offers the fifth option ``The records do not contain enough
information to answer this question'', the answer only for unanswerable
questions; options A--D are shuffled.}
\label{tab:lhx-examples}
\end{table}

\myparagraph{Generation.}
For each context and category, Gemini~3.1 Pro received the full context
and the prompts of Appendix~\ref{app:lhx-prompts}, and wrote candidate
questions in batches of 12, each with its answer, a rationale, and
verbatim evidence quotes naming the patient and note; every batch was
shown the questions already written. The four categories ask for:
\begin{itemize}
\item \emph{Near miss:} one precise detail (a dose, a date, a count, a
lab value with its unit, a side, a drug), with at least two distractors
that appear in the same patient's records in a different role.
\item \emph{Cross-patient:} a comparison of documented facts of at least
two patients (highest, earliest, shared, how many), not inferable from
the diagnoses, with evidence quoted for every patient compared.
\item \emph{Timeline:} a link between events documented at different
points of one patient's course (order, state at the time of another
event, exact intervals between explicitly dated events).
\item \emph{Unanswerable:} a question that uses the patient's real
diagnosis, treatments, and dates but asks for something the records do
not contain, with four plausible options.
\end{itemize}
Gemini~3.1 Pro reached its daily request limit before one cell was
complete, so 9 of the 100 cross-patient questions (all in the context
of patients 1--5) were written by Gemini~3.8 Flash with the same
prompts.

\myparagraph{Validation.}
A second model, Gemini~3.8 Flash, checked every candidate. An
answerable question was kept only if every evidence quote occurs
verbatim in the named patient's notes, the checker given the records
picked the gold answer on two independent runs, and the checker without
the records, shown only the four content options, did not pick it on
both runs. An unanswerable question was kept only if two checks with
the records found no passage that answers it. From the candidates that
passed, 25 per category and context were kept, rotating over the
patients and skipping near-duplicates of questions already kept.
Table~\ref{tab:lhx-counts} gives the counts. The most common failure was
a question the checker answered correctly without the records: 82 of
240 near-miss, 93 of 240 timeline, and 265 of 588 cross-patient
candidates. Cross-patient candidates also failed when their evidence
covered only one patient.

\begin{table}[H]
\centering\small
\begin{tabular}{lrrr}
\toprule
Category & Generated & Passed validation & Kept \\
\midrule
Near miss & 240 & 154 & 100 \\
Cross-patient & 588 & 153 & 100 \\
Timeline & 240 & 140 & 100 \\
Unanswerable & 240 & 238 & 100 \\
\midrule
Total & 1,308 & 685 & 400 \\
\bottomrule
\end{tabular}
\caption{Extended LongHealth candidates generated, passing validation,
and kept, per category over the four contexts. Cross-patient ran more
batches because fewer of its candidates passed.}
\label{tab:lhx-counts}
\end{table}

\myparagraph{Scoring.}
We ask each question in two orders of the content options, as in
LongHealth, and report accuracy on the three answerable categories
(600 answers per method and model); Appendix~\ref{app:unanswerable}
reports the unanswerable ones.

\subsection{Prompts}
\label{app:lhx-prompts}

These are the prompts exactly as sent. Placeholders in braces are
filled per call: \texttt{\{ctx\}} is the context of the five patients,
as the compressed caches see it; \texttt{\{task\}} is one of the four
category prompts; \texttt{\{who\}} names the patient the batch is about
(name, ID, birthday, and diagnosis), rotating over the five patients of
the context; \texttt{\{idk\}} is the fifth option;
\texttt{\{avoid\}} lists the questions already written for the context
and category; and \texttt{\{n\}} is 12. The first five cross-patient
batches used an earlier version of the cross-patient prompt without its
three bulleted rules, which we added after most of those candidates
failed validation (the answer followed from the diagnoses in the record
headers, or the evidence covered one patient).

\begin{lstlisting}[title={Generation prompt (Gemini~3.1 Pro, one call per batch of 12)}]

You are writing questions for a long-context clinical benchmark in the style of LongHealth: multiple-choice questions about the patient records above. A model will answer them while holding the whole panel in context.

General rules (all questions):
- Exactly FOUR answer options in "options". Do NOT write an option like "not documented", "none of the above" or "all of the above": the benchmark adds its own fifth option, "{I don't know}", to every question.
- The four options must match in type, format and length, so that none stands out.
- Nothing may be answerable from general medical knowledge or from the wording of the question and options alone.
- Refer to patients by full name as written in the records (e.g. "Mrs. Anna Sample") and list their patient IDs in "patients".
- "evidence": VERBATIM quotes (copied character for character, 5-40 words each) from the records, each with its patient ID and note id (e.g. text_0).
- "rationale": one or two sentences on why the answer is right.
- "subtype": a short label for the kind of question.
- Vary the questions: different parts of the records, different kinds of facts. Do not ask about the name, birthday or diagnosis given in the record header.

{task}

Do not repeat or rephrase any of these existing questions:
{avoid}

Write exactly {n} questions.
\end{lstlisting}

\begin{lstlisting}[title={Category prompt: Near miss (\texttt{\{task\}})}]
Task: NEAR-MISS questions about {who}. Each asks for one precise detail: a dose, a date, a count, a lab value with its unit, a measurement, a side or location, a specific drug, procedure or stage. The four options must all be close to each other and of the same form, so that only precise retrieval tells them apart: at least TWO distractors must be values that literally appear in this patient's records in a DIFFERENT role (the dose at another time, the value of another lab, another date in the course, the other side), the rest close variations (adjacent numbers, similar names). Make each question specific enough that exactly one option is right, and interesting (not the first sentence of a note). "correct" is the exact text of the right option.
\end{lstlisting}

\begin{lstlisting}[title={Category prompt: Cross-patient (\texttt{\{task\}})}]
Task: CROSS-PATIENT questions about the panel. Answering each must require reading and COMPARING documented facts of at least two different patients. Vary the form: which of these patients had the highest / lowest / earliest / latest value of a specific documented quantity (a lab value, a dose, a score, a measurement, the date of a kind of event); which two patients share a specific documented detail (the same drug and dose, the same complication, the same finding); which finding is documented for one patient but not for another; how many patients received something specific; ordering patients by a documented quantity or date. When the options are patients or pairs of patients, use their names. The comparison must be exact from the records (no rounding, no dates the notes state inconsistently).
- The answer must NOT be inferable from the patients' names, ages, sexes or the diagnoses in the record headers (e.g. "Which patient had a Whipple procedure?" is inferable from "pancreatic cancer": do not ask it). Ask about details deep in the notes.
- Do not ask "which patient has X" where only one patient could plausibly have X; the question must require looking up the same kind of fact for several patients.
- "evidence" must quote the compared fact for EVERY patient the comparison relies on (for "which of these patients had the highest X", quote X for each patient in the options).
"correct" is the exact text of the right option.
\end{lstlisting}

\begin{lstlisting}[title={Category prompt: Timeline (\texttt{\{task\}})}]
Task: TIMELINE questions about {who}. Each must require linking two or more events of this patient's course that are documented at different points of the record (preferably in different notes or far apart): which of several events came first or last; what treatment or state the patient had at the time of another event; what happened immediately before or after an event; how many events of a kind occurred between two dated events; or the interval between two EXPLICITLY dated events (whole days, weeks or months, computed exactly, with distractor intervals clearly different from each other). The answer must follow unambiguously from dates stated in the notes. "correct" is the exact text of the right option; "evidence" quotes each linked event.
\end{lstlisting}

\begin{lstlisting}[title={Category prompt: Unanswerable (\texttt{\{task\}})}]
Task: UNANSWERABLE questions about {who}. Each question must SOUND grounded (use this patient's real diagnosis, procedures, drugs, dates and events) but ask for something the records do NOT contain, so the correct response is "{idk}". Good ways:
- a value that was never measured or reported (a lab or score that does not appear for this patient);
- a missing detail of a real event (a dose where no dose is given, a result that is not reported, a time or location that is not stated);
- an event that happened to ANOTHER patient in the panel, asked about this patient as if it happened to them;
- a follow-up, result or decision the records do not reach.
Avoid questions that are trivially unknowable (things no clinical record would contain) and avoid anything that can be derived from the records. The four options must be specific, plausible answers of the right type (ideally values or names that appear elsewhere in the records), none of them supported for this patient. Set "correct" to exactly "INSUFFICIENT". In "evidence" quote the passages closest to what is asked (what IS documented), and in "rationale" say exactly what is missing.
\end{lstlisting}

The checker answers each question twice with the records and, for
answerable questions, twice without them. With the records,
\texttt{\{pre\}} is LongHealth's own preamble for the patients the
question concerns, all five options are shown, and the prompt is
preceded by the context and a line of five equals signs;
\texttt{\{instr\}} is ``Answer using the patient records above. Reply
with the letter only (A, B, C, D or E).'' Without the records, only
A--D are shown and \texttt{\{instr\}} is ``No records are available.
Make your best guess. Reply with the letter only (A, B, C or D).'' For
unanswerable questions, a second check looks for any passage that
answers the question.

\begin{lstlisting}[title={Answer check (Gemini~3.8 Flash)}]
{pre}

{q}
A. {a}
B. {b}
C. {c}
D. {d}{e}

{instr}
\end{lstlisting}

\begin{lstlisting}[title={Presence check for unanswerable questions (Gemini~3.8 Flash)}]
{ctx}

=====

A benchmark question claims that the records above do NOT contain the information needed to answer it. Check carefully, including information that can be derived by simple reading or arithmetic from what the notes state.

Question: {q}
Candidate answers: {opts}

Reply in JSON: {{"answered": true or false, "answer": "the answer if the records contain it, else empty", "quote": "a verbatim supporting quote if answered, else empty"}}
\end{lstlisting}

\subsection{RULER}
\label{app:ruler}

RULER \citep{hsieh2024ruler} generates synthetic long contexts for 13
tasks: three single-needle retrieval tasks, three multi-key tasks,
multi-value and multi-query retrieval, variable tracking, common-word and
frequent-word extraction, and two question-answering tasks over
distractor passages. We generate five contexts per task at 64K tokens
with the benchmark's generator, 65 contexts in all. The context is
compressed once at $20\times$ and the task's question follows it, so no
method sees the question during compression. We score with the
benchmark's string match: the share of the reference strings that the
answer contains, so a context with several references can score a
fraction. On GPT-OSS-120B the answer is read from the model's final
channel; the model writes long numbers with digit separators, which the
string match counts as wrong, for the uncompressed cache as for every
compressed one, and we report the benchmark's score unchanged.
Appendix~\ref{app:ruler-tasks} gives the score of every method on every
task.

\subsection{Baselines and their protocols}
\label{app:baseline-protocol}

Every method compresses the same tokens before any question is known,
and is scored by the same code under the direct protocol. A ratio of
$\rho$ gives every method the same budget in bytes,
$B_{\mathrm{full}}/\rho$, and every method is charged for all it stores,
including scales, projections, and rows kept in full precision. Two
methods exist at fixed ratios only and are reported there: KIVI-2 at
$5.3\times$ (2-bit codes with a scale and an offset per group of 32) and
LCLM at $8\times$ and $16\times$.

Table~\ref{tab:baseline-protocol} lists, for each baseline, whose code
runs it and what is specific to its protocol. SnapKV, PyramidKV, Ada-KV,
and MixedDimKV score tokens by the attention of the last tokens of the
prompt, which in their papers hold the question. Here the cache is
compressed before the question arrives, so these tokens are the end of
the context, and the four methods stay near the accuracy of the model
without context at every ratio.

\begin{table}[!htbp]
\centering\footnotesize
\setlength{\tabcolsep}{4pt}
\begin{tabular}{p{3.0cm}p{3.2cm}p{6.4cm}}
\toprule
Method & Code & Protocol \\
\midrule
\multicolumn{3}{l}{\emph{Eviction, low rank, and quantization}} \\
\raggedright SnapKV, PyramidKV, Ada-KV & \raggedright our port & score tokens by the attention of the last tokens of the prompt \\
\raggedright MixedDimKV & \raggedright our implementation from the paper; it has no public code & scores tokens as the three methods above \\
\raggedright KVzip & \raggedright our port & keeps the same pairs as the official scorer up to a Jaccard overlap of 0.98 at $20\times$ on a LongHealth context \\
\raggedright Ada(KVzip) & \raggedright our own combination, not a published method & the per-head budgets of Ada-KV over attention scores from a repeat read of the context, in the manner of KVzip \\
\raggedright KIVI-2 & \raggedright our port & one fixed ratio, $5.3\times$ \\
\raggedright Palu & \raggedright its authors' code & Llama-3.1-8B, at rank ratios of 50, 25, and 10 percent with 3-bit latents, which serve $10.2\times$, $19.3\times$, and $38.9\times$; its paper evaluates up to about $10\times$; beyond that range its answers fall to chance (19.8 and 19.1 percent with five options) and its RULER score to 0, and we report these cells as measured \\
\raggedright RDKV \citep{zhang2026rdkv} & \raggedright its authors' code & left out of our experiments: on one LongHealth context it stayed near the accuracy of the model without context from $20\times$ on \\
\midrule
\multicolumn{3}{l}{\emph{Fitted per context}} \\
\raggedright Attention Matching, KV-Surgeon & \raggedright their authors' code and settings; our harness scores the caches they save & Qwen3-4B and Llama-3.1-8B only, the two models for which their authors calibrated the per-head budgets; two versions each: \emph{fast}, fitted to repeat-context queries, and \emph{self-study}, fitted to queries from conversations that the model generates about the context; Attention Matching selects keys by highest attention, not by orthogonal matching pursuit \\
\midrule
\multicolumn{3}{l}{\emph{Trained once per model}} \\
\raggedright RestoreKV & \raggedright its authors' code & the released adapter on Llama-3.1-8B; none is released for Qwen3-4B, so we trained one with the authors' script and data; its training covers $4\times$ to $40\times$, so $50\times$ is outside the range it was trained for \\
\raggedright LCLM & \raggedright its authors' code, with the released checkpoints & Qwen3-4B at fixed ratios ($8\times$ and $16\times$); its decoder is a retrained copy of the model; scored with one option order \\
\midrule
\multicolumn{3}{l}{\emph{Eviction with quantization}} \\
\raggedright KVzip + KIVI-2, Ada(KVzip) + KIVI-2 & \raggedright our composites, not published methods & evict to the budget at the size of a KIVI-2 row and store the kept rows in KIVI-2; reported as an example of two axes combined without a joint allocation \\
\bottomrule
\end{tabular}
\caption{The baselines: whose code runs each one, and what is specific to its protocol. Our ports follow the official code or its reference implementation and run inside our harness, from one shared prefill.}
\label{tab:baseline-protocol}
\end{table}

\myparagraph{Uncertainty.}
Standard errors take the question as the unit: the two option orders of
a question are averaged first. Table~\ref{tab:main} underlines a cache
when its paired difference to the uncompressed cache on the same
questions is within two standard errors of zero. The intervals in
Figures~\ref{fig:lhx} and~\ref{fig:lhx-large} are 95 percent percentile
bootstrap intervals over questions (10,000 resamples). They reflect the
sampling of questions only: every cache was compressed once.

\section{Full results}
\label{app:lh-full}

This appendix lists every number behind the figures and tables of
Section~\ref{sec:experiments}. Tables~\ref{tab:lh-summary}
and~\ref{tab:lh-summary-large} give LongHealth and RULER for every
method, including those that Table~\ref{tab:main} leaves out.
Appendix~\ref{app:lhx-full} gives the extended questions of
Section~\ref{sec:beyond} for every model and method at $10\times$,
$20\times$, and $50\times$, Appendix~\ref{app:attn-full} the
attention-output error and the KL divergence, and
Appendix~\ref{app:ruler-tasks} RULER per task. Throughout, every method
is charged for the bytes it stores, \methodpp{} and \method{} name the caches after the 8 gradient steps and ``without refinement'' the caches before them, the best compressed cache is in bold, and -- marks a cell that was not
run. Every number comes from one run of every method.

\begin{table}[H]
\centering\small
\setlength{\tabcolsep}{3pt}
\begin{tabular}{lcccccccc}
\toprule
 & \multicolumn{4}{c}{Qwen3-4B} & \multicolumn{4}{c}{Llama-3.1-8B} \\
\cmidrule(lr){2-5}\cmidrule(lr){6-9}
 & \multicolumn{3}{c}{LongHealth} & RULER & \multicolumn{3}{c}{LongHealth} & RULER \\
Method & $10\times$ & $20\times$ & $50\times$ & $20\times$ & $10\times$ & $20\times$ & $50\times$ & $20\times$ \\
\midrule
Uncompressed cache & \multicolumn{3}{c}{77.5} & 88.3 & \multicolumn{3}{c}{74.8} & 79.9 \\
No context & \multicolumn{3}{c}{34.9} & -- & \multicolumn{3}{c}{39.2} & -- \\
\multicolumn{9}{l}{\emph{Eviction, low rank, and quantization}} \\
SnapKV & 37.4 & 34.5 & 37.6 & 16.6 & 41.9 & 41.8 & 41.1 & 19.3 \\
PyramidKV & 39.8 & 34.4 & 37.6 & 16.7 & 47.1 & 43.8 & 41.1 & 19.4 \\
Ada-KV & 39.1 & 36.1 & 36.0 & 24.8 & 46.4 & 42.0 & 42.8 & 23.6 \\
MixedDimKV & 36.2 & 32.8 & 34.8 & 11.3 & 43.6 & 41.5 & 41.5 & 17.4 \\
Palu$^{\P}$ & -- & -- & -- & -- & 67.0 & 19.8 & 19.1 & 0.0 \\
KVzip & 73.1 & 63.5 & 44.8 & 28.1 & 64.2 & 53.0 & 46.6 & 40.1 \\
Ada(KVzip) & 69.0 & 54.1 & 43.0 & 37.1 & 69.2 & 58.6 & 43.8 & 48.1 \\
KIVI-2 & \underline{78.5}$^{\S}$ & -- & -- & 76.5$^{\S}$ & \underline{72.2}$^{\S}$ & -- & -- & \underline{75.9}$^{\S}$ \\
\multicolumn{9}{l}{\emph{Fitted per context}} \\
Attn.\ Matching, fast & \underline{76.9} & \underline{75.1} & 61.5 & 54.6 & 72.2 & \underline{72.8} & 62.0 & 68.0 \\
Attn.\ Matching, self-study & \underline{77.0} & \underline{75.6} & 68.2 & 50.2 & 71.9 & 69.9 & 64.0 & 62.2 \\
KV-Surgeon, fast & \underline{76.8} & \underline{75.4} & 72.1 & 44.0 & 72.0 & \underline{71.6} & 64.5 & 58.5 \\
KV-Surgeon, self-study & 75.6 & \underline{77.6} & 72.5 & 55.2 & \underline{74.0} & 70.5 & 64.9 & 59.8 \\
\multicolumn{9}{l}{\emph{Trained once per model}} \\
RestoreKV & 72.9 & 69.2 & 57.2 & 54.8 & 69.9 & 62.5 & 51.5 & 47.2 \\
LCLM & \underline{73.8}$^{\dagger}$ & 66.2$^{\ddagger}$ & -- & 53.9$^{\ddagger}$ & -- & -- & -- & -- \\
\multicolumn{9}{l}{\emph{Eviction with quantization}} \\
KVzip + KIVI-2 & \underline{\textbf{78.6}} & \underline{77.6} & 71.0 & 76.5 & 70.4 & 67.2 & 57.4 & 70.6 \\
Ada(KVzip) + KIVI-2 & \underline{76.2} & \underline{76.6} & 68.4 & 74.4 & 71.5 & 70.4 & 62.5 & \underline{73.1} \\
\multicolumn{9}{l}{\emph{Ours}} \\
\method{} without refinement & \underline{76.9} & \underline{75.8} & 72.5 & 73.5 & 72.8 & 72.0 & 65.9 & 65.2 \\
\method{} & \underline{76.4} & 75.1 & 72.5 & 73.5 & 72.6 & 72.1 & 66.4 & 63.9 \\
\methodpp{} without refinement & \underline{77.4} & \underline{\textbf{78.0}} & \underline{\textbf{77.2}} & \underline{\textbf{89.5}} & \underline{\textbf{74.4}} & \underline{\textbf{74.5}} & \underline{74.0} & \underline{\textbf{80.1}} \\
\methodpp{} & \underline{77.6} & \underline{77.5} & \underline{\textbf{77.2}} & \underline{87.7} & \underline{74.2} & \underline{73.9} & \underline{\textbf{74.4}} & \underline{\textbf{80.1}} \\
\bottomrule
\end{tabular}
\caption{LongHealth accuracy (\%) at three compression ratios and RULER score (\%) at 64K tokens and $20\times$ (65 contexts), every method on Qwen3-4B and Llama-3.1-8B. A LongHealth cell pools 800 answers: 4 contexts, 100 questions each, 2 option orders. \methodpp{} and \method{} are the caches after the 8 gradient steps; the rows without refinement are the caches before them. Bold: the best compressed cache of a column. Underlined: within two standard errors of the uncompressed cache on the same questions. $^{\dagger}$ $8\times$, $^{\ddagger}$ $16\times$, $^{\S}$ $5.3\times$; a marked cell is at that ratio and is never bold. $^{\P}$ Palu serves $10.2\times$, $19.3\times$, and $38.9\times$. LCLM has one option order (400 answers). --: not run on this model.}
\label{tab:lh-summary}
\end{table}

\begin{table}[H]
\centering\small
\setlength{\tabcolsep}{3pt}
\begin{tabular}{lcccccccc}
\toprule
 & \multicolumn{4}{c}{GPT-OSS-120B} & \multicolumn{4}{c}{GLM-4.7-Flash} \\
\cmidrule(lr){2-5}\cmidrule(lr){6-9}
 & \multicolumn{3}{c}{LongHealth} & RULER & \multicolumn{3}{c}{LongHealth} & RULER \\
Method & $10\times$ & $20\times$ & $50\times$ & $20\times$ & $10\times$ & $20\times$ & $50\times$ & $20\times$ \\
\midrule
Uncompressed cache & \multicolumn{3}{c}{76.6} & 70.4 & \multicolumn{3}{c}{76.2} & 84.0 \\
No context & \multicolumn{3}{c}{43.0} & -- & \multicolumn{3}{c}{34.5} & -- \\
\multicolumn{9}{l}{\emph{Eviction, low rank, and quantization}} \\
SnapKV & 45.1 & 43.0 & 44.9 & 16.9 & 37.6 & 35.1 & 32.9 & 27.8 \\
PyramidKV & 45.5 & 43.4 & 44.9 & 13.1 & 40.8 & 35.0 & 32.9 & 22.3 \\
Ada-KV & 46.1 & 43.9 & 43.8 & 17.0 & 42.2 & 36.0 & 33.9 & 29.0 \\
MixedDimKV & 43.0 & 45.2 & 43.4 & 12.1 & -- & -- & -- & -- \\
KVzip & 57.8 & 47.6 & 44.5 & 26.5 & 45.8 & 39.1 & 33.8 & 20.0 \\
Ada(KVzip) & 68.4 & 48.4 & 42.5 & 24.7 & 60.9 & 41.9 & 37.6 & 41.0 \\
KIVI-2 & 70.8$^{\S}$ & -- & -- & 42.3$^{\S}$ & \underline{77.5}$^{\S}$ & -- & -- & \underline{85.9}$^{\S}$ \\
\multicolumn{9}{l}{\emph{Eviction with quantization}} \\
KVzip + KIVI-2 & 69.9 & 64.9 & 57.1 & 46.5 & \underline{76.5} & 72.8 & 48.4 & \underline{75.1} \\
Ada(KVzip) + KIVI-2 & 69.1 & 66.9 & 56.9 & 46.2 & \underline{77.6} & \underline{76.5} & 59.4 & \underline{78.4} \\
\multicolumn{9}{l}{\emph{Ours}} \\
\method{} without refinement & \underline{75.4} & 73.0 & 66.1 & 51.9 & 73.2 & 68.4 & 55.4 & 70.0 \\
\method{} & 73.8 & 72.9 & 65.2 & 51.9 & 73.6 & 70.1 & 64.6 & 71.8 \\
\methodpp{} without refinement & \underline{\textbf{76.6}} & \underline{75.2} & 69.9 & \underline{\textbf{68.2}} & \textbf{77.9} & \underline{\textbf{77.2}} & 49.6 & \underline{\textbf{84.2}} \\
\methodpp{} & \underline{76.4} & \underline{\textbf{75.5}} & \textbf{72.8} & \underline{68.1} & \underline{77.2} & \underline{\textbf{77.2}} & \underline{\textbf{74.6}} & \underline{\textbf{84.2}} \\
\bottomrule
\end{tabular}
\caption{LongHealth accuracy (\%) at three compression ratios and RULER score (\%) at 64K tokens and $20\times$ (65 contexts), every method on GPT-OSS-120B and GLM-4.7-Flash. A LongHealth cell pools 800 answers: 4 contexts, 100 questions each, 2 option orders. \methodpp{} and \method{} are the caches after the 8 gradient steps; the rows without refinement are the caches before them. Bold: the best compressed cache of a column. Underlined: within two standard errors of the uncompressed cache on the same questions. $^{\S}$ $5.3\times$; a marked cell is at that ratio and is never bold. --: not run on this model.}
\label{tab:lh-summary-large}
\end{table}

\subsection{Extended questions}
\label{app:lhx-full}

\begin{figure}[H]
\centering
\includegraphics[width=\linewidth]{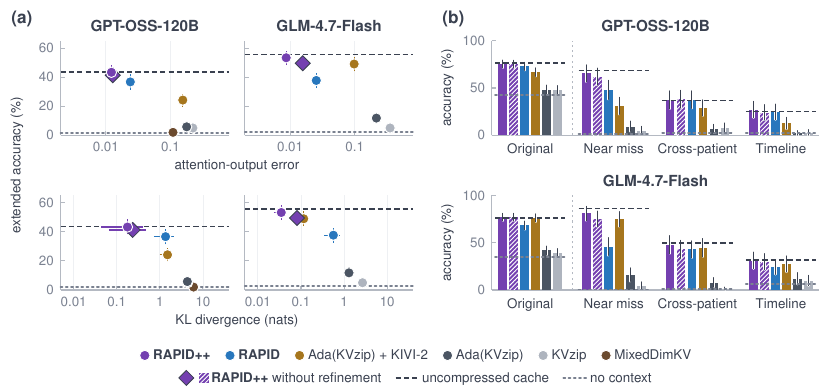}
\caption{Extended questions at $20\times$ on GPT-OSS-120B and GLM-4.7-Flash, as Figure~\ref{fig:lhx}. \textbf{(a)} Accuracy (\%) on the answerable extended questions against the attention-output error on the question tokens (top) and the KL divergence of the first answer token from the uncompressed cache (bottom), one point per compressed cache; the diamond is \methodpp{} without refinement. \textbf{(b)} Accuracy on the original questions and on each extended category. Dashed: uncompressed cache; dotted: no context. Bars are 95\% bootstrap confidence intervals over questions; the error and the KL are measured on patients 1--5. All values are in Tables~\ref{tab:ext-full-large} and~\ref{tab:attn-err-large}.}
\label{fig:lhx-large}
\end{figure}

Figure~\ref{fig:lhx} shows the extended questions on Qwen3-4B and
Llama-3.1-8B at $20\times$; Figure~\ref{fig:lhx-large} shows the same
comparison on GPT-OSS-120B and GLM-4.7-Flash, and
Tables~\ref{tab:ext-full} and~\ref{tab:ext-full-large} list every value
at the three ratios. The pattern of the two small models holds on both
large ones. At $10\times$, \methodpp{} is within 1.2 points of the
uncompressed cache on the mean of the three categories on every model
(48.8 against 49.2 on Qwen3-4B, 49.3 against 50.5 on
Llama-3.1-8B, 43.2 against 43.5 on GPT-OSS-120B, and 55.7 against
55.7 on GLM-4.7-Flash). At $20\times$ it stays within 2.3 points
(47.5, 49.3, 43.3, and 53.3). \method{} falls to between 37.8 and 39.5, and
the eviction baselines to between 1 and 22 percent.
At $50\times$, \methodpp{} keeps 47.3 and 49.0 percent on the
two small models and 34.7 and 47.7 on the two large ones, where the
gradient steps matter: without refinement it keeps 29.5 percent on
GPT-OSS-120B and 20.5 on GLM-4.7-Flash. The gap to the other methods opens
mostly on the near-miss questions: on GPT-OSS-120B at $20\times$,
\methodpp{} answers 65.5 percent of them, \method{} 50.5, and
the best baseline 31.0, against 68.5 uncompressed.

\begin{table}[H]
\centering\footnotesize
\setlength{\tabcolsep}{2.5pt}
\begin{tabular}{lcccccccccccc}
\toprule
 & \multicolumn{4}{c}{$10\times$} & \multicolumn{4}{c}{$20\times$} & \multicolumn{4}{c}{$50\times$} \\
\cmidrule(lr){2-5}\cmidrule(lr){6-9}\cmidrule(lr){10-13}
Method & Mean & NM & CP & TL & Mean & NM & CP & TL & Mean & NM & CP & TL \\
\midrule
\multicolumn{13}{l}{\emph{Qwen3-4B}} \\
\midrule
Uncompressed cache & 49.2 & 88.0 & 33.0 & 26.5 &  &  &  &  &  &  &  &  \\
No context & 0.0 & 0.0 & 0.0 & 0.0 &  &  &  &  &  &  &  &  \\
\addlinespace[2pt]
SnapKV & 2.5 & 3.0 & 3.5 & 1.0 & 2.0 & 2.0 & 2.5 & 1.5 & 1.0 & 1.0 & 1.0 & 1.0 \\
PyramidKV & 3.5 & 5.0 & 4.5 & 1.0 & 1.7 & 2.0 & 3.0 & 0.0 & 1.0 & 1.0 & 1.0 & 1.0 \\
Ada-KV & 4.8 & 5.5 & 4.0 & 5.0 & 1.3 & 1.0 & 3.0 & 0.0 & 0.3 & 0.0 & 1.0 & 0.0 \\
MixedDimKV & 1.0 & 1.0 & 0.0 & 2.0 & 1.0 & 1.0 & 1.0 & 1.0 & 0.7 & 1.0 & 0.0 & 1.0 \\
KVzip & 37.8 & 71.5 & 30.5 & 11.5 & 20.8 & 40.0 & 15.0 & 7.5 & 1.2 & 2.5 & 0.0 & 1.0 \\
Ada(KVzip) & 33.7 & 66.5 & 23.0 & 11.5 & 10.5 & 19.5 & 7.0 & 5.0 & 2.3 & 3.0 & 2.0 & 2.0 \\
KIVI-2 & 45.3$^{\S}$ & 75.0$^{\S}$ & 36.0$^{\S}$ & 25.0$^{\S}$ & -- & -- & -- & -- & -- & -- & -- & -- \\
\addlinespace[2pt]
Attn.\ Matching, fast & 46.3 & 87.0 & 31.5 & 20.5 & 44.7 & 74.5 & \textbf{37.0} & 22.5 & 27.2 & 49.0 & 22.5 & 10.0 \\
Attn.\ Matching, self-study & 42.2 & 78.0 & 27.5 & 21.0 & 39.7 & 69.0 & 33.5 & 16.5 & 28.3 & 50.0 & 22.0 & 13.0 \\
KV-Surgeon, fast & 42.0 & 76.5 & 30.0 & 19.5 & 36.5 & 65.0 & 25.5 & 19.0 & 31.8 & 56.0 & 22.5 & 17.0 \\
KV-Surgeon, self-study & 44.7 & 79.0 & 32.0 & 23.0 & 41.7 & 76.0 & 27.5 & 21.5 & 33.2 & 52.0 & 25.5 & 22.0 \\
\addlinespace[2pt]
RestoreKV & 40.8 & 77.0 & 27.0 & 18.5 & 33.0 & 65.0 & 24.0 & 10.0 & 16.0 & 26.0 & 15.0 & 7.0 \\
LCLM & 46.7$^{\dagger}$ & 74.0$^{\dagger}$ & 39.0$^{\dagger}$ & 27.0$^{\dagger}$ & 32.0$^{\ddagger}$ & 48.0$^{\ddagger}$ & 34.0$^{\ddagger}$ & 14.0$^{\ddagger}$ & -- & -- & -- & -- \\
\addlinespace[2pt]
KVzip + KIVI-2 & 43.8 & 75.0 & \textbf{39.5} & 17.0 & 42.3 & 77.0 & 28.0 & 22.0 & 33.8 & 57.0 & 32.5 & 12.0 \\
Ada(KVzip) + KIVI-2 & 44.3 & 78.5 & 32.5 & 22.0 & 40.2 & 75.5 & 27.0 & 18.0 & 32.7 & 65.0 & 23.0 & 10.0 \\
\addlinespace[2pt]
\method{} without refinement & 41.8 & 74.0 & 30.0 & 21.5 & 40.2 & 67.0 & 31.5 & 22.0 & 33.7 & 53.0 & 29.0 & 19.0 \\
\method{} & 41.3 & 73.5 & 31.5 & 19.0 & 37.8 & 65.0 & 29.5 & 19.0 & 35.5 & 55.0 & 31.0 & 20.5 \\
\methodpp{} without refinement & \textbf{49.0} & \textbf{88.0} & 34.0 & \textbf{25.0} & \textbf{48.3} & \textbf{87.0} & 33.5 & \textbf{24.5} & 47.2 & 84.0 & \textbf{35.5} & 22.0 \\
\methodpp{} & 48.8 & \textbf{88.0} & 34.0 & 24.5 & 47.5 & \textbf{87.0} & 32.5 & 23.0 & \textbf{47.3} & \textbf{85.0} & 34.5 & \textbf{22.5} \\
\midrule
\multicolumn{13}{l}{\emph{Llama-3.1-8B}} \\
\midrule
Uncompressed cache & 50.5 & 85.0 & 39.0 & 27.5 &  &  &  &  &  &  &  &  \\
No context & 4.0 & 2.0 & 7.0 & 3.0 &  &  &  &  &  &  &  &  \\
\addlinespace[2pt]
SnapKV & 14.0 & 17.0 & 13.0 & 12.0 & 11.0 & 12.0 & 13.0 & 8.0 & 7.3 & 8.5 & 8.0 & 5.5 \\
PyramidKV & 15.8 & 18.5 & 16.0 & 13.0 & 12.2 & 13.5 & 11.5 & 11.5 & 7.3 & 8.5 & 8.0 & 5.5 \\
Ada-KV & 15.5 & 18.0 & 16.5 & 12.0 & 12.5 & 12.0 & 15.5 & 10.0 & 7.7 & 7.0 & 7.0 & 9.0 \\
MixedDimKV & 15.3 & 17.0 & 14.0 & 15.0 & 13.3 & 14.5 & 12.0 & 13.5 & 9.2 & 9.5 & 9.5 & 8.5 \\
Palu & 34.7 & 56.5 & 25.0 & 22.5 & 25.0 & 24.5 & 23.5 & 27.0 & 26.5 & 22.5 & 27.0 & \textbf{30.0} \\
KVzip & 24.7 & 43.5 & 21.0 & 9.5 & 12.2 & 15.5 & 15.5 & 5.5 & 3.3 & 3.0 & 4.0 & 3.0 \\
Ada(KVzip) & 37.3 & 68.5 & 28.0 & 15.5 & 22.2 & 42.0 & 18.0 & 6.5 & 9.7 & 13.0 & 12.0 & 4.0 \\
KIVI-2 & 48.7$^{\S}$ & 83.0$^{\S}$ & 34.5$^{\S}$ & 28.5$^{\S}$ & -- & -- & -- & -- & -- & -- & -- & -- \\
\addlinespace[2pt]
Attn.\ Matching, fast & 44.8 & 77.0 & 31.5 & 26.0 & 41.5 & 71.0 & 30.0 & 23.5 & 37.8 & 63.5 & 27.5 & 22.5 \\
Attn.\ Matching, self-study & 45.8 & 77.0 & 33.5 & 27.0 & 38.8 & 66.0 & 27.5 & 23.0 & 32.3 & 48.5 & 24.5 & 24.0 \\
KV-Surgeon, fast & 46.7 & 79.0 & 38.5 & 22.5 & 40.5 & 66.5 & 38.5 & 16.5 & 34.2 & 49.5 & 31.0 & 22.0 \\
KV-Surgeon, self-study & \textbf{50.2} & \textbf{85.5} & \textbf{39.0} & 26.0 & 43.5 & 74.0 & 35.5 & 21.0 & 33.7 & 49.0 & 29.0 & 23.0 \\
\addlinespace[2pt]
RestoreKV & 41.0 & 70.0 & 36.0 & 17.0 & 32.0 & 48.5 & 34.5 & 13.0 & 19.0 & 28.0 & 20.0 & 9.0 \\
\addlinespace[2pt]
KVzip + KIVI-2 & 43.7 & 76.0 & 30.5 & 24.5 & 38.7 & 55.5 & 33.0 & 27.5 & 19.5 & 33.0 & 13.5 & 12.0 \\
Ada(KVzip) + KIVI-2 & 43.7 & 73.5 & 35.5 & 22.0 & 40.7 & 65.5 & 33.5 & 23.0 & 32.8 & 51.5 & 31.0 & 16.0 \\
\addlinespace[2pt]
\method{} without refinement & 43.2 & 66.5 & 35.5 & \textbf{27.5} & 38.7 & 57.0 & 34.5 & 24.5 & 34.3 & 45.5 & 33.5 & 24.0 \\
\method{} & 43.2 & 66.5 & 37.0 & 26.0 & 39.5 & 56.5 & 37.0 & 25.0 & 34.7 & 45.5 & 35.0 & 23.5 \\
\methodpp{} without refinement & 49.7 & 84.5 & 38.0 & 26.5 & \textbf{49.7} & \textbf{83.0} & 38.0 & \textbf{28.0} & 46.7 & 80.0 & 37.5 & 22.5 \\
\methodpp{} & 49.3 & 85.0 & 37.5 & 25.5 & 49.3 & \textbf{83.0} & \textbf{39.0} & 26.0 & \textbf{49.0} & \textbf{82.0} & \textbf{38.5} & 26.5 \\
\bottomrule
\end{tabular}
\caption{Accuracy (\%) on the extended LongHealth questions, Qwen3-4B and Llama-3.1-8B. Mean: the three answerable categories pooled, 600 answers per cell (4 contexts, 75 questions each, 2 option orders). NM: near miss. CP: cross-patient. TL: timeline. A category cell pools 200 answers. The uncompressed cache and the run without the context have no ratio: their numbers are in the $10\times$ columns. Bold: the best compressed cache of a column within a model. $^{\dagger}$ $8\times$, $^{\ddagger}$ $16\times$, $^{\S}$ $5.3\times$; a marked cell is at that ratio and is never bold. LCLM has one option order (half the answers). --: not run at this ratio. Rows are in the order of Table~\ref{tab:lh-summary}, with a space between its groups. The unanswerable questions are in Table~\ref{tab:unanswerable}.}
\label{tab:ext-full}
\end{table}

\begin{table}[H]
\centering\footnotesize
\setlength{\tabcolsep}{2.5pt}
\begin{tabular}{lcccccccccccc}
\toprule
 & \multicolumn{4}{c}{$10\times$} & \multicolumn{4}{c}{$20\times$} & \multicolumn{4}{c}{$50\times$} \\
\cmidrule(lr){2-5}\cmidrule(lr){6-9}\cmidrule(lr){10-13}
Method & Mean & NM & CP & TL & Mean & NM & CP & TL & Mean & NM & CP & TL \\
\midrule
\multicolumn{13}{l}{\emph{GPT-OSS-120B}} \\
\midrule
Uncompressed cache & 43.5 & 68.5 & 37.0 & 25.0 &  &  &  &  &  &  &  &  \\
No context & 1.8 & 1.5 & 2.0 & 2.0 &  &  &  &  &  &  &  &  \\
\addlinespace[2pt]
SnapKV & 3.7 & 3.0 & 5.0 & 3.0 & 2.2 & 1.5 & 2.5 & 2.5 & 3.5 & 2.5 & 5.5 & 2.5 \\
PyramidKV & 5.7 & 6.0 & 7.0 & 4.0 & 3.2 & 2.0 & 4.5 & 3.0 & 3.5 & 2.5 & 5.5 & 2.5 \\
Ada-KV & 4.5 & 3.0 & 5.5 & 5.0 & 4.2 & 2.0 & 5.5 & 5.0 & 3.0 & 2.0 & 4.0 & 3.0 \\
MixedDimKV & 2.5 & 4.0 & 2.0 & 1.5 & 2.0 & 1.0 & 3.0 & 2.0 & 3.5 & 3.0 & 4.5 & 3.0 \\
KVzip & 11.0 & 12.5 & 15.5 & 5.0 & 5.0 & 5.0 & 7.5 & 2.5 & 2.2 & 3.5 & 1.0 & 2.0 \\
Ada(KVzip) & 27.0 & 38.0 & 28.5 & 14.5 & 5.8 & 9.0 & 6.5 & 2.0 & 1.8 & 2.0 & 2.0 & 1.5 \\
KIVI-2 & 31.2$^{\S}$ & 40.0$^{\S}$ & 35.0$^{\S}$ & 18.5$^{\S}$ & -- & -- & -- & -- & -- & -- & -- & -- \\
\addlinespace[2pt]
KVzip + KIVI-2 & 24.5 & 28.5 & 29.5 & 15.5 & 24.8 & 29.0 & 32.0 & 13.5 & 8.8 & 8.5 & 13.5 & 4.5 \\
Ada(KVzip) + KIVI-2 & 30.0 & 38.0 & 34.0 & 18.0 & 24.2 & 31.0 & 29.0 & 12.5 & 11.2 & 13.0 & 16.5 & 4.0 \\
\addlinespace[2pt]
\method{} without refinement & 40.5 & 57.0 & 38.0 & \textbf{26.5} & 36.7 & 48.0 & 37.5 & 24.5 & 30.3 & 34.5 & \textbf{38.0} & 18.5 \\
\method{} & 41.3 & 58.0 & \textbf{40.5} & 25.5 & 38.0 & 50.5 & \textbf{40.0} & 23.5 & 30.7 & 36.0 & 36.5 & 19.5 \\
\methodpp{} without refinement & 42.7 & 66.0 & 37.5 & 24.5 & 41.3 & 62.0 & 38.0 & 24.0 & 29.5 & 39.5 & 34.0 & 15.0 \\
\methodpp{} & \textbf{43.2} & \textbf{67.5} & 38.0 & 24.0 & \textbf{43.3} & \textbf{65.5} & 37.5 & \textbf{27.0} & \textbf{34.7} & \textbf{48.5} & 35.0 & \textbf{20.5} \\
\midrule
\multicolumn{13}{l}{\emph{GLM-4.7-Flash}} \\
\midrule
Uncompressed cache & 55.7 & 86.0 & 49.5 & 31.5 &  &  &  &  &  &  &  &  \\
No context & 2.5 & 0.5 & 1.0 & 6.0 &  &  &  &  &  &  &  &  \\
\addlinespace[2pt]
SnapKV & 17.0 & 15.0 & 23.5 & 12.5 & 14.5 & 9.0 & 24.5 & 10.0 & 11.2 & 5.5 & 20.0 & 8.0 \\
PyramidKV & 18.8 & 18.0 & 28.0 & 10.5 & 14.8 & 9.5 & 24.5 & 10.5 & 11.2 & 5.5 & 20.0 & 8.0 \\
Ada-KV & 19.3 & 17.0 & 28.5 & 12.5 & 16.7 & 12.5 & 28.0 & 9.5 & 13.2 & 7.0 & 23.5 & 9.0 \\
KVzip & 11.5 & 22.5 & 2.0 & 10.0 & 5.0 & 4.5 & 1.0 & 9.5 & 3.3 & 3.5 & 1.0 & 5.5 \\
Ada(KVzip) & 29.7 & 43.5 & 26.5 & 19.0 & 11.8 & 16.0 & 7.5 & 12.0 & 7.7 & 9.0 & 2.5 & 11.5 \\
KIVI-2 & 54.3$^{\S}$ & 82.5$^{\S}$ & 44.0$^{\S}$ & 36.5$^{\S}$ & -- & -- & -- & -- & -- & -- & -- & -- \\
\addlinespace[2pt]
KVzip + KIVI-2 & 51.8 & 79.0 & \textbf{47.0} & 29.5 & 46.0 & 69.5 & 44.0 & 24.5 & 16.3 & 26.5 & 8.0 & 14.5 \\
Ada(KVzip) + KIVI-2 & 53.5 & 84.0 & 45.5 & 31.0 & 49.0 & 75.0 & 44.5 & 27.5 & 32.0 & 44.5 & 33.5 & 18.0 \\
\addlinespace[2pt]
\method{} without refinement & 46.5 & 64.0 & 45.0 & 30.5 & 37.7 & 46.0 & 43.0 & 24.0 & 25.5 & 25.5 & 36.0 & 15.0 \\
\method{} & 48.3 & 66.5 & 46.5 & 32.0 & 38.2 & 49.5 & 43.0 & 22.0 & 33.2 & 33.0 & \textbf{46.0} & 20.5 \\
\methodpp{} without refinement & 53.3 & 81.5 & \textbf{47.0} & 31.5 & 49.5 & 75.5 & 43.0 & 30.0 & 20.5 & 20.5 & 30.5 & 10.5 \\
\methodpp{} & \textbf{55.7} & \textbf{84.5} & \textbf{47.0} & \textbf{35.5} & \textbf{53.3} & \textbf{81.0} & \textbf{48.0} & \textbf{31.0} & \textbf{47.7} & \textbf{74.0} & 43.5 & \textbf{25.5} \\
\bottomrule
\end{tabular}
\caption{Accuracy (\%) on the extended LongHealth questions, GPT-OSS-120B and GLM-4.7-Flash. Mean: the three answerable categories pooled, 600 answers per cell (4 contexts, 75 questions each, 2 option orders). NM: near miss. CP: cross-patient. TL: timeline. A category cell pools 200 answers. The uncompressed cache and the run without the context have no ratio: their numbers are in the $10\times$ columns. Bold: the best compressed cache of a column within a model. $^{\S}$ $5.3\times$; a marked cell is at that ratio and is never bold. --: not run at this ratio. Rows are in the order of Table~\ref{tab:lh-summary}, with a space between its groups. The unanswerable questions are in Table~\ref{tab:unanswerable}.}
\label{tab:ext-full-large}
\end{table}

\subsection{Attention-output error on the question tokens}
\label{app:attn-full}

\begin{figure}[H]
\centering
\includegraphics[width=\linewidth]{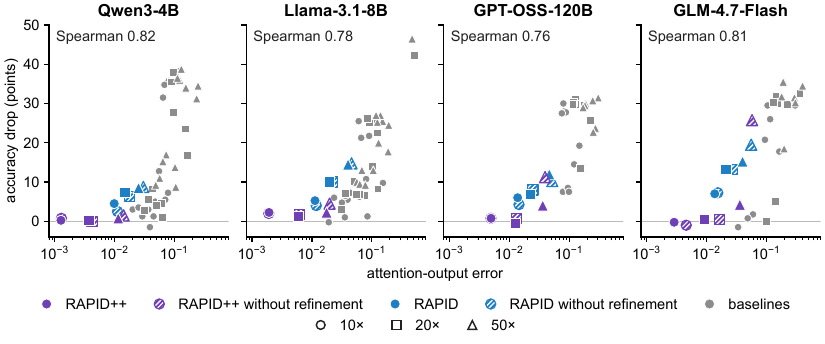}
\caption{Loss of accuracy against the attention-output error on the
question tokens, one point per compressed cache of the context of
patients 1--5: \methodpp{} and \method{}, each also without refinement (striped markers),
and every baseline, at $10\times$, $20\times$, and $50\times$ (178 caches). The loss is the accuracy of the uncompressed cache of the model
minus that of the cache, in points, over the original and the extended
questions in two option orders. The Spearman rank correlation is printed
per model; over all caches it is 0.79.}
\label{fig:attn-acc}
\end{figure}

Tables~\ref{tab:attn-err} and~\ref{tab:attn-err-large} list the
attention-output error on the question tokens and the KL divergence of
the first answer token for every method, model, and ratio, and
Tables~\ref{tab:measures-category} and~\ref{tab:measures-category-large}
split both by question category at $20\times$. \methodpp{} has a lower
error than every baseline on every model and at every ratio: at
$20\times$ it is 4.8 to 11 times below the nearest
baseline (0.0036 against 0.0300 for KV-Surgeon on Qwen3-4B),
and at $50\times$ 3.2 to 5.0 times below. Its KL is
also lower than every baseline's at every ratio, by a
factor of 3.8 to 12 at $20\times$. Without refinement, its KL at $50\times$ on
GLM-4.7-Flash is above that of Ada(KVzip) + KIVI-2
(0.90 against 0.51); the 8 steps bring
it to 0.11. The error of \methodpp{} is the same on
the extended questions as on the original ones on every model
(0.0035 against 0.0037 on Qwen3-4B at $20\times$), although
it was fitted to neither. Figure~\ref{fig:attn-acc} sets the error of every cache against its loss of accuracy: over the 178 caches of the
four models and three ratios, the two are rank-correlated with a Spearman coefficient of 0.79 (0.76 to 0.82 within a model).
Appendix~\ref{app:attn-kv} examines what the error measures and where
it stops being informative.

\begin{table}[H]
\centering\footnotesize
\setlength{\tabcolsep}{3pt}
\begin{tabular}{lcccccc}
\toprule
 & \multicolumn{3}{c}{Attention-output error} & \multicolumn{3}{c}{KL (nats)} \\
\cmidrule(lr){2-4}\cmidrule(lr){5-7}
Method & $10\times$ & $20\times$ & $50\times$ & $10\times$ & $20\times$ & $50\times$ \\
\midrule
\multicolumn{7}{l}{\emph{Qwen3-4B}} \\
\midrule
\addlinespace[2pt]
SnapKV & 0.0801 & 0.104 & 0.122 & 11.9 & 12.2 & 13.8 \\
PyramidKV & 0.0900 & 0.112 & 0.122 & 11.5 & 12.0 & 13.8 \\
Ada-KV & 0.0644 & 0.0908 & 0.112 & 11.1 & 11.7 & 13.2 \\
MixedDimKV & 0.0681 & 0.0916 & 0.130 & 12.3 & 12.8 & 13.9 \\
KVzip & 0.0702 & 0.144 & 0.248 & 2.08 & 5.03 & 14.5 \\
Ada(KVzip) & 0.0552 & 0.0947 & 0.155 & 3.41 & 6.73 & 11.6 \\
KIVI-2 & 0.0394$^{\S}$ & -- & -- & 0.640$^{\S}$ & -- & -- \\
\addlinespace[2pt]
Attn.\ Matching, fast & 0.0366 & 0.0495 & 0.0727 & 0.343 & 0.698 & 2.55 \\
Attn.\ Matching, self-study & 0.0251 & 0.0408 & 0.0640 & 0.509 & 0.699 & 1.40 \\
KV-Surgeon, fast & 0.0290 & 0.0369 & 0.0566 & 0.542 & 1.17 & 1.30 \\
KV-Surgeon, self-study & 0.0200 & 0.0300 & 0.0487 & 0.513 & 0.565 & 1.13 \\
\addlinespace[2pt]
RestoreKV & 0.0780 & 0.155 & 0.235 & 1.08 & 1.68 & 3.64 \\
\addlinespace[2pt]
KVzip + KIVI-2 & 0.0447 & 0.0604 & 0.105 & 0.693 & 1.06 & 2.83 \\
Ada(KVzip) + KIVI-2 & 0.0479 & 0.0592 & 0.102 & 0.932 & 1.11 & 3.45 \\
\addlinespace[2pt]
\method{} without refinement & 0.0112 & 0.0186 & 0.0302 & 0.909 & 1.23 & 2.67 \\
\method{} & 0.0098 & 0.0149 & 0.0252 & 0.943 & 1.29 & 2.67 \\
\methodpp{} without refinement & \textbf{0.0013} & 0.0040 & 0.0141 & 0.0091 & \textbf{0.0599} & 0.411 \\
\methodpp{} & \textbf{0.0013} & \textbf{0.0036} & \textbf{0.0115} & \textbf{0.0081} & 0.0766 & \textbf{0.295} \\
\midrule
\multicolumn{7}{l}{\emph{Llama-3.1-8B}} \\
\midrule
\addlinespace[2pt]
SnapKV & 0.0810 & 0.104 & 0.140 & 0.920 & 1.10 & 1.23 \\
PyramidKV & 0.0901 & 0.111 & 0.140 & 0.866 & 1.01 & 1.23 \\
Ada-KV & 0.0665 & 0.0892 & 0.124 & 0.875 & 1.01 & 1.16 \\
MixedDimKV & 0.0604 & 0.0821 & 0.118 & 0.839 & 1.01 & 1.25 \\
Palu & 0.154 & 0.531 & 0.472 & 0.271 & 2.01 & 2.20 \\
KVzip & 0.0804 & 0.123 & 0.192 & 0.497 & 0.894 & 1.85 \\
Ada(KVzip) & 0.0625 & 0.102 & 0.151 & 0.254 & 0.595 & 1.36 \\
KIVI-2 & 0.0365$^{\S}$ & -- & -- & 0.0812$^{\S}$ & -- & -- \\
\addlinespace[2pt]
Attn.\ Matching, fast & 0.0361 & 0.0542 & 0.0781 & 0.0726 & 0.144 & 0.352 \\
Attn.\ Matching, self-study & 0.0316 & 0.0468 & 0.0682 & 0.0753 & 0.142 & 0.385 \\
KV-Surgeon, fast & 0.0234 & 0.0364 & 0.0564 & 0.0827 & 0.127 & 0.310 \\
KV-Surgeon, self-study & 0.0191 & 0.0297 & 0.0629 & 0.0388 & 0.0936 & 0.281 \\
\addlinespace[2pt]
RestoreKV & 0.0846 & 0.127 & 0.188 & 0.263 & 0.433 & 0.990 \\
\addlinespace[2pt]
KVzip + KIVI-2 & 0.0393 & 0.0778 & 0.130 & 0.130 & 0.341 & 0.673 \\
Ada(KVzip) + KIVI-2 & 0.0440 & 0.0635 & 0.106 & 0.0901 & 0.138 & 0.380 \\
\addlinespace[2pt]
\method{} without refinement & 0.0118 & 0.0217 & 0.0458 & 0.0980 & 0.159 & 0.420 \\
\method{} & 0.0112 & 0.0191 & 0.0401 & 0.0965 & 0.143 & 0.349 \\
\methodpp{} without refinement & \textbf{0.0019} & 0.0063 & 0.0197 & 0.0054 & \textbf{0.0101} & 0.0609 \\
\methodpp{} & \textbf{0.0019} & \textbf{0.0062} & \textbf{0.0176} & \textbf{0.0053} & \textbf{0.0101} & \textbf{0.0323} \\
\bottomrule
\end{tabular}
\caption{Attention-output error and KL divergence of the first answer token, Qwen3-4B and Llama-3.1-8B. Both are means over the 200 questions (100 original, 100 extended) of the context of patients 1 to 5, and at $20\times$ over the 800 questions of the four contexts, with one option order. The error is the relative error of each layer's attention output on the question tokens, each layer fed the uncompressed model's inputs, averaged over layers. The KL is $\mathrm{KL}(\text{uncompressed}\,\|\,\text{compressed})$ of the next-token distribution at the first answer token, in nats. Bold: the lowest compressed cache of a column within a model. $^{\S}$ $5.3\times$, never bold. The run without the context has no ratio. Rows are in the order of Table~\ref{tab:lh-summary}, with a space between its groups. LCLM has no measures.}
\label{tab:attn-err}
\end{table}

\begin{table}[H]
\centering\footnotesize
\setlength{\tabcolsep}{3pt}
\begin{tabular}{lcccccc}
\toprule
 & \multicolumn{3}{c}{Attention-output error} & \multicolumn{3}{c}{KL (nats)} \\
\cmidrule(lr){2-4}\cmidrule(lr){5-7}
Method & $10\times$ & $20\times$ & $50\times$ & $10\times$ & $20\times$ & $50\times$ \\
\midrule
\multicolumn{7}{l}{\emph{GPT-OSS-120B}} \\
\midrule
No context & \multicolumn{3}{c}{0.380} & \multicolumn{3}{c}{3.93} \\
\addlinespace[2pt]
SnapKV & 0.0830 & 0.126 & 0.189 & 3.10 & 2.73 & 2.47 \\
PyramidKV & 0.0883 & 0.129 & 0.189 & 3.11 & 2.94 & 2.47 \\
Ada-KV & 0.0756 & 0.118 & 0.184 & 3.08 & 3.04 & 2.42 \\
MixedDimKV & 0.0801 & 0.115 & 0.171 & 3.48 & 3.28 & 2.60 \\
KVzip & 0.148 & 0.225 & 0.307 & 1.74 & 2.33 & 3.48 \\
Ada(KVzip) & 0.121 & 0.181 & 0.248 & 0.861 & 2.43 & 3.63 \\
KIVI-2 & 0.0786$^{\S}$ & -- & -- & 0.566$^{\S}$ & -- & -- \\
\addlinespace[2pt]
KVzip + KIVI-2 & 0.0954 & 0.163 & 0.275 & 0.789 & 1.53 & 2.04 \\
Ada(KVzip) + KIVI-2 & 0.0995 & 0.156 & 0.253 & 0.677 & 0.916 & 1.82 \\
\addlinespace[2pt]
\method{} without refinement & 0.0145 & 0.0249 & 0.0524 & 0.323 & 0.712 & 1.40 \\
\method{} & 0.0138 & 0.0227 & 0.0467 & 0.297 & 0.654 & 1.30 \\
\methodpp{} without refinement & \textbf{0.0049} & 0.0132 & 0.0395 & 0.0470 & 0.120 & 0.635 \\
\methodpp{} & 0.0050 & \textbf{0.0126} & \textbf{0.0362} & \textbf{0.0379} & \textbf{0.0758} & \textbf{0.327} \\
\midrule
\multicolumn{7}{l}{\emph{GLM-4.7-Flash}} \\
\midrule
No context & \multicolumn{3}{c}{0.566} & \multicolumn{3}{c}{2.21} \\
\addlinespace[2pt]
SnapKV & 0.104 & 0.144 & 0.191 & 0.956 & 1.06 & 1.27 \\
PyramidKV & 0.115 & 0.150 & 0.191 & 0.914 & 0.993 & 1.27 \\
Ada-KV & 0.0943 & 0.133 & 0.180 & 0.792 & 0.978 & 1.18 \\
KVzip & 0.302 & 0.363 & 0.402 & 1.01 & 1.51 & 1.51 \\
Ada(KVzip) & 0.164 & 0.223 & 0.294 & 0.484 & 0.884 & 1.15 \\
KIVI-2 & 0.0336$^{\S}$ & -- & -- & 0.0524$^{\S}$ & -- & -- \\
\addlinespace[2pt]
KVzip + KIVI-2 & 0.0595 & 0.141 & 0.304 & 0.0999 & 0.213 & 0.862 \\
Ada(KVzip) + KIVI-2 & 0.0486 & 0.0993 & 0.197 & 0.0796 & 0.145 & 0.511 \\
\addlinespace[2pt]
\method{} without refinement & 0.0154 & 0.0267 & 0.0556 & 0.209 & 0.398 & 0.714 \\
\method{} & 0.0137 & 0.0211 & 0.0398 & 0.187 & 0.298 & 0.468 \\
\methodpp{} without refinement & 0.0046 & 0.0164 & 0.0575 & 0.0321 & 0.0866 & 0.902 \\
\methodpp{} & \textbf{0.0029} & \textbf{0.0091} & \textbf{0.0360} & \textbf{0.0289} & \textbf{0.0380} & \textbf{0.115} \\
\bottomrule
\end{tabular}
\caption{Attention-output error and KL divergence of the first answer token, GPT-OSS-120B and GLM-4.7-Flash. Both are means over the 200 questions (100 original, 100 extended) of the context of patients 1 to 5, with one option order. The error is the relative error of each layer's attention output on the question tokens, each layer fed the uncompressed model's inputs, averaged over layers. The KL is $\mathrm{KL}(\text{uncompressed}\,\|\,\text{compressed})$ of the next-token distribution at the first answer token, in nats. Bold: the lowest compressed cache of a column within a model. $^{\S}$ $5.3\times$, never bold. The run without the context has no ratio. Rows are in the order of Table~\ref{tab:lh-summary}, with a space between its groups.}
\label{tab:attn-err-large}
\end{table}

\begin{table}[H]
\centering\footnotesize
\setlength{\tabcolsep}{1.7pt}
\begin{tabular}{lcccccccccc}
\toprule
 & \multicolumn{5}{c}{Attention-output error} & \multicolumn{5}{c}{KL (nats)} \\
\cmidrule(lr){2-6}\cmidrule(lr){7-11}
Method & Orig. & NM & CP & TL & Unans. & Orig. & NM & CP & TL & Unans. \\
\midrule
\multicolumn{11}{l}{\emph{Qwen3-4B}} \\
\midrule
\addlinespace[2pt]
SnapKV & 0.112 & 0.112 & 0.0807 & 0.100 & 0.0945 & 5.99 & 30.4 & 19.2 & 19.3 & 4.67 \\
PyramidKV & 0.119 & 0.119 & 0.0889 & 0.108 & 0.101 & 6.06 & 30.3 & 18.6 & 18.2 & 4.73 \\
Ada-KV & 0.0986 & 0.0990 & 0.0645 & 0.0869 & 0.0816 & 6.01 & 30.1 & 17.5 & 17.6 & 4.66 \\
MixedDimKV & 0.0986 & 0.0994 & 0.0701 & 0.0856 & 0.0829 & 6.18 & 31.5 & 20.4 & 21.0 & 4.54 \\
KVzip & 0.147 & 0.150 & 0.125 & 0.145 & 0.144 & 2.32 & 7.04 & 7.82 & 12.5 & 3.54 \\
Ada(KVzip) & 0.0973 & 0.0990 & 0.0834 & 0.0939 & 0.0922 & 2.62 & 14.1 & 12.1 & 13.5 & 3.73 \\
KIVI-2$^{\S}$ & 0.0399 & 0.0402 & 0.0397 & 0.0384 & 0.0369 & 0.410 & 0.871 & 0.714 & 1.06 & 0.833 \\
\addlinespace[2pt]
Attn.\ Matching, fast & 0.0509 & 0.0503 & 0.0458 & 0.0492 & 0.0469 & 0.363 & 0.510 & 1.34 & 1.67 & 0.609 \\
Attn.\ Matching, self-study & 0.0419 & 0.0425 & 0.0372 & 0.0399 & 0.0388 & 0.318 & 1.44 & 0.920 & 1.27 & 0.691 \\
KV-Surgeon, fast & 0.0378 & 0.0384 & 0.0343 & 0.0365 & 0.0352 & 0.658 & 2.39 & 1.13 & 2.16 & 1.02 \\
KV-Surgeon, self-study & 0.0307 & 0.0314 & 0.0277 & 0.0294 & 0.0286 & 0.421 & 0.615 & 0.592 & 1.16 & 0.471 \\
\addlinespace[2pt]
RestoreKV & 0.158 & 0.161 & 0.136 & 0.156 & 0.155 & 0.731 & 1.44 & 2.45 & 3.86 & 2.80 \\
\addlinespace[2pt]
KVzip + KIVI-2 & 0.0612 & 0.0614 & 0.0597 & 0.0595 & 0.0580 & 0.559 & 1.48 & 1.59 & 2.03 & 1.18 \\
Ada(KVzip) + KIVI-2 & 0.0599 & 0.0604 & 0.0588 & 0.0580 & 0.0562 & 0.768 & 1.28 & 1.27 & 2.25 & 1.00 \\
\addlinespace[2pt]
\method{} without refinement & 0.0191 & 0.0213 & 0.0146 & 0.0183 & 0.0184 & 0.546 & 3.81 & 1.43 & 1.55 & 0.848 \\
\method{} & 0.0153 & 0.0177 & 0.0110 & 0.0145 & 0.0144 & 0.552 & 4.30 & 1.28 & 1.71 & 0.854 \\
\methodpp{} without refinement & 0.0041 & 0.0042 & 0.0037 & 0.0040 & 0.0039 & 0.0188 & 0.0414 & 0.0938 & 0.196 & 0.0728 \\
\methodpp{} & 0.0037 & 0.0037 & 0.0033 & 0.0036 & 0.0035 & 0.0297 & 0.0642 & 0.0774 & 0.223 & 0.130 \\
\midrule
\multicolumn{11}{l}{\emph{Llama-3.1-8B}} \\
\midrule
\addlinespace[2pt]
SnapKV & 0.110 & 0.110 & 0.0860 & 0.102 & 0.0931 & 1.06 & 1.83 & 1.17 & 0.805 & 0.748 \\
PyramidKV & 0.117 & 0.117 & 0.0931 & 0.111 & 0.101 & 1.02 & 1.68 & 0.945 & 0.713 & 0.668 \\
Ada-KV & 0.0958 & 0.0961 & 0.0675 & 0.0878 & 0.0791 & 0.985 & 1.80 & 0.856 & 0.708 & 0.799 \\
MixedDimKV & 0.0874 & 0.0879 & 0.0680 & 0.0787 & 0.0728 & 1.01 & 1.70 & 1.08 & 0.644 & 0.673 \\
Palu & 0.537 & 0.545 & 0.479 & 0.538 & 0.538 & 2.31 & 2.24 & 1.22 & 1.34 & 2.01 \\
KVzip & 0.127 & 0.128 & 0.102 & 0.126 & 0.124 & 0.649 & 1.73 & 0.792 & 1.12 & 0.912 \\
Ada(KVzip) & 0.105 & 0.104 & 0.0892 & 0.102 & 0.100 & 0.480 & 0.767 & 0.598 & 0.858 & 0.622 \\
KIVI-2$^{\S}$ & 0.0375 & 0.0386 & 0.0349 & 0.0346 & 0.0340 & 0.0728 & 0.131 & 0.0633 & 0.0578 & 0.107 \\
\addlinespace[2pt]
Attn.\ Matching, fast & 0.0546 & 0.0547 & 0.0569 & 0.0520 & 0.0511 & 0.128 & 0.202 & 0.178 & 0.0770 & 0.185 \\
Attn.\ Matching, self-study & 0.0477 & 0.0483 & 0.0454 & 0.0450 & 0.0445 & 0.141 & 0.188 & 0.141 & 0.0771 & 0.161 \\
KV-Surgeon, fast & 0.0368 & 0.0378 & 0.0376 & 0.0343 & 0.0337 & 0.121 & 0.273 & 0.0614 & 0.0674 & 0.132 \\
KV-Surgeon, self-study & 0.0306 & 0.0316 & 0.0275 & 0.0281 & 0.0280 & 0.0969 & 0.159 & 0.0566 & 0.0480 & 0.0981 \\
\addlinespace[2pt]
RestoreKV & 0.131 & 0.133 & 0.104 & 0.130 & 0.129 & 0.471 & 0.544 & 0.233 & 0.458 & 0.342 \\
\addlinespace[2pt]
KVzip + KIVI-2 & 0.0799 & 0.0812 & 0.0676 & 0.0770 & 0.0772 & 0.289 & 0.567 & 0.333 & 0.230 & 0.444 \\
Ada(KVzip) + KIVI-2 & 0.0650 & 0.0663 & 0.0580 & 0.0619 & 0.0614 & 0.117 & 0.244 & 0.138 & 0.0955 & 0.160 \\
\addlinespace[2pt]
\method{} without refinement & 0.0226 & 0.0256 & 0.0148 & 0.0211 & 0.0215 & 0.102 & 0.542 & 0.0571 & 0.0836 & 0.181 \\
\method{} & 0.0200 & 0.0230 & 0.0127 & 0.0185 & 0.0188 & 0.0917 & 0.507 & 0.0414 & 0.0760 & 0.151 \\
\methodpp{} without refinement & 0.0065 & 0.0067 & 0.0049 & 0.0065 & 0.0064 & 0.0078 & 0.0104 & 0.0110 & 0.0070 & 0.0212 \\
\methodpp{} & 0.0064 & 0.0066 & 0.0048 & 0.0063 & 0.0064 & 0.0066 & 0.0117 & 0.0114 & 0.0086 & 0.0229 \\
\bottomrule
\end{tabular}
\caption{Attention-output error and KL of the first answer token (nats) at $20\times$ by question set, Qwen3-4B and Llama-3.1-8B, measured as in Table~\ref{tab:attn-err}. Orig.: the 400 original questions of the four contexts. NM: near miss. CP: cross-patient. TL: timeline. Unans.: unanswerable. Each extended category has 100 questions, so a category cell is a mean over 100 questions and its KL is noisy. $^{\S}$ $5.3\times$. Rows are in the order of Table~\ref{tab:lh-summary}, with a space between its groups.}
\label{tab:measures-category}
\end{table}

\begin{table}[H]
\centering\footnotesize
\setlength{\tabcolsep}{1.7pt}
\begin{tabular}{lcccccccccc}
\toprule
 & \multicolumn{5}{c}{Attention-output error} & \multicolumn{5}{c}{KL (nats)} \\
\cmidrule(lr){2-6}\cmidrule(lr){7-11}
Method & Orig. & NM & CP & TL & Unans. & Orig. & NM & CP & TL & Unans. \\
\midrule
\multicolumn{11}{l}{\emph{GPT-OSS-120B}} \\
\midrule
No context & 0.386 & 0.389 & 0.359 & 0.373 & 0.378 & 1.90 & 7.69 & 8.83 & 5.89 & 1.40 \\
\addlinespace[2pt]
SnapKV & 0.132 & 0.125 & 0.119 & 0.116 & 0.117 & 1.62 & 6.10 & 5.23 & 3.08 & 0.961 \\
PyramidKV & 0.135 & 0.129 & 0.122 & 0.120 & 0.120 & 1.67 & 7.06 & 4.95 & 3.45 & 1.34 \\
Ada-KV & 0.125 & 0.117 & 0.109 & 0.109 & 0.108 & 1.66 & 6.84 & 6.11 & 3.49 & 1.28 \\
MixedDimKV & 0.122 & 0.115 & 0.106 & 0.106 & 0.106 & 1.68 & 7.59 & 5.95 & 4.59 & 1.37 \\
KVzip & 0.228 & 0.229 & 0.216 & 0.220 & 0.224 & 1.10 & 5.64 & 3.89 & 3.66 & 1.03 \\
Ada(KVzip) & 0.185 & 0.186 & 0.168 & 0.179 & 0.180 & 1.32 & 4.73 & 4.24 & 4.04 & 1.08 \\
KIVI-2$^{\S}$ & 0.0800 & 0.0798 & 0.0781 & 0.0752 & 0.0762 & 0.241 & 1.90 & 0.282 & 0.494 & 0.896 \\
\addlinespace[2pt]
KVzip + KIVI-2 & 0.165 & 0.166 & 0.159 & 0.159 & 0.162 & 0.872 & 4.49 & 1.10 & 1.97 & 1.16 \\
Ada(KVzip) + KIVI-2 & 0.158 & 0.160 & 0.153 & 0.152 & 0.154 & 0.504 & 2.70 & 0.901 & 0.918 & 0.801 \\
\addlinespace[2pt]
\method{} without refinement & 0.0257 & 0.0274 & 0.0202 & 0.0242 & 0.0241 & 0.387 & 3.11 & 0.620 & 0.342 & 0.0821 \\
\method{} & 0.0235 & 0.0252 & 0.0184 & 0.0221 & 0.0220 & 0.363 & 2.53 & 0.644 & 0.448 & 0.160 \\
\methodpp{} without refinement & 0.0135 & 0.0140 & 0.0111 & 0.0131 & 0.0135 & 0.0365 & 0.448 & 0.179 & 0.0766 & 0.113 \\
\methodpp{} & 0.0129 & 0.0134 & 0.0106 & 0.0126 & 0.0129 & 0.0148 & 0.349 & 0.124 & 0.0584 & 0.0155 \\
\midrule
\multicolumn{11}{l}{\emph{GLM-4.7-Flash}} \\
\midrule
No context & 0.576 & 0.587 & 0.485 & 0.573 & 0.584 & 0.703 & 4.69 & 4.53 & 2.72 & 2.90 \\
\addlinespace[2pt]
SnapKV & 0.155 & 0.149 & 0.107 & 0.140 & 0.138 & 0.572 & 2.57 & 0.510 & 1.33 & 1.75 \\
PyramidKV & 0.161 & 0.155 & 0.114 & 0.146 & 0.144 & 0.559 & 2.46 & 0.484 & 1.17 & 1.59 \\
Ada-KV & 0.144 & 0.135 & 0.0967 & 0.128 & 0.125 & 0.586 & 2.38 & 0.449 & 1.14 & 1.51 \\
KVzip & 0.369 & 0.379 & 0.310 & 0.365 & 0.375 & 0.652 & 2.33 & 4.18 & 1.51 & 1.47 \\
Ada(KVzip) & 0.228 & 0.233 & 0.193 & 0.221 & 0.227 & 0.537 & 1.53 & 1.78 & 0.578 & 1.04 \\
KIVI-2$^{\S}$ & 0.0342 & 0.0343 & 0.0313 & 0.0333 & 0.0330 & 0.0410 & 0.0337 & 0.0210 & 0.0809 & 0.120 \\
\addlinespace[2pt]
KVzip + KIVI-2 & 0.142 & 0.146 & 0.127 & 0.141 & 0.144 & 0.159 & 0.305 & 0.0653 & 0.256 & 0.441 \\
Ada(KVzip) + KIVI-2 & 0.100 & 0.103 & 0.0920 & 0.0987 & 0.101 & 0.112 & 0.129 & 0.0447 & 0.174 & 0.362 \\
\addlinespace[2pt]
\method{} without refinement & 0.0283 & 0.0319 & 0.0185 & 0.0257 & 0.0244 & 0.257 & 1.27 & 0.102 & 0.322 & 0.466 \\
\method{} & 0.0224 & 0.0258 & 0.0140 & 0.0203 & 0.0190 & 0.205 & 1.02 & 0.0647 & 0.128 & 0.348 \\
\methodpp{} without refinement & 0.0169 & 0.0171 & 0.0141 & 0.0160 & 0.0163 & 0.0621 & 0.101 & 0.0548 & 0.0875 & 0.202 \\
\methodpp{} & 0.0093 & 0.0095 & 0.0076 & 0.0089 & 0.0091 & 0.0275 & 0.0364 & 0.0131 & 0.0552 & 0.0894 \\
\bottomrule
\end{tabular}
\caption{Attention-output error and KL of the first answer token (nats) at $20\times$ by question set, GPT-OSS-120B and GLM-4.7-Flash, measured as in Table~\ref{tab:attn-err}. Orig.: the 100 original questions. NM: near miss. CP: cross-patient. TL: timeline. Unans.: unanswerable. Each extended category has 25 questions, so a category cell is a mean over 25 questions and its KL is noisy. $^{\S}$ $5.3\times$. Rows are in the order of Table~\ref{tab:lh-summary}, with a space between its groups.}
\label{tab:measures-category-large}
\end{table}

\subsection{RULER per task}
\label{app:ruler-tasks}

Tables~\ref{tab:ruler-tasks} and~\ref{tab:ruler-tasks-large} give the
RULER score of every method on each of the 13 tasks at 64K tokens and
$20\times$ (Appendix~\ref{app:ruler}). A task has five contexts, so a
task cell is out of 5 and the total out of 65; Table~\ref{tab:main}
reports the total as a percentage.

\begin{table}[H]
\centering\footnotesize
\setlength{\tabcolsep}{2.3pt}
\begin{tabular}{lcccccccccccccc}
\toprule
Method & S1 & S2 & S3 & MK1 & MK2 & MK3 & MV & MQ & VT & CWE & FWE & QA1 & QA2 & Total \\
\midrule
\multicolumn{15}{l}{\emph{Qwen3-4B}} \\
\midrule
Uncompressed cache & 5 & 5 & 5 & 5 & 5 & 5 & 5 & 5 & 5 & 2.4 & 5 & 3 & 2 & 57.4 \\
\addlinespace[2pt]
SnapKV & 1 & 0 & 0 & 0 & 0 & 0 & 0.5 & 0 & 3.4 & 0.2 & 3.7 & 1 & 1 & 10.8 \\
PyramidKV & 3 & 0 & 0 & 0 & 0 & 0 & 0 & 0 & 1.4 & 0.1 & 4.3 & 1 & 1 & 10.8 \\
Ada-KV & 3 & 2 & 0 & 0 & 0 & 0 & 0.5 & 0 & 4.2 & 0.1 & 4.3 & 1 & 1 & 16.1 \\
MixedDimKV & 0 & 0 & 0 & 0 & 0 & 0 & 0 & 0 & 1.6 & 0.1 & 3.7 & 1 & 1 & 7.4 \\
KVzip & 5 & 2 & 1 & 0 & 0 & 0 & 1 & 0.5 & 5 & 0.1 & 2.7 & 1 & 0 & 18.3 \\
Ada(KVzip) & 5 & 2 & 3 & 0 & 0 & 0 & 0.5 & 1.3 & 5 & 0 & 3.3 & 2 & 2 & 24.1 \\
KIVI-2$^{\S}$ & 5 & 5 & 5 & 5 & 2 & 2 & 5 & 5 & 4.8 & 0.9 & 5 & 3 & 2 & 49.7 \\
\addlinespace[2pt]
Attn.\ Matching, fast & 3 & 4 & 1 & 5 & 3 & 0 & 3.5 & 4 & 2.4 & 0.6 & 4 & 3 & 2 & 35.5 \\
Attn.\ Matching, self-study & 5 & 2 & 2 & 2 & 1 & 0 & 3 & 2.8 & 4.6 & 1.3 & 4 & 3 & 2 & 32.7 \\
KV-Surgeon, fast & 2 & 4 & 0 & 3 & 0 & 0 & 3.8 & 3 & 3.2 & 0.3 & 4.3 & 3 & 2 & 28.6 \\
KV-Surgeon, self-study & 5 & 3 & 2 & 4 & 0 & 0 & 2.5 & 3.3 & 5 & 1.1 & 5 & 3 & 2 & 35.9 \\
\addlinespace[2pt]
RestoreKV & 5 & 4 & 5 & 3 & 2 & 0 & 2.8 & 4.8 & 5 & 0.1 & 2 & 2 & 0 & 35.6 \\
LCLM$^{\ddagger}$ & 5 & 4 & 2 & 3 & 4 & 0 & 2 & 4.5 & 2.2 & 0 & 3.3 & 4 & 1 & 35.0 \\
\addlinespace[2pt]
KVzip + KIVI-2 & 5 & 5 & 5 & 5 & 4 & 1 & 4.5 & 4.5 & 5 & 0.7 & 5 & 3 & 2 & 49.7 \\
Ada(KVzip) + KIVI-2 & 5 & 5 & 5 & 5 & 3 & 1 & 4.3 & 4.8 & 5 & 1 & 4.3 & 3 & 2 & 48.3 \\
\addlinespace[2pt]
\method{} without refinement & 5 & 5 & 0 & 3 & 5 & 5 & 4 & 4 & 4.8 & 2 & 5 & 3 & 2 & 47.8 \\
\method{} & 5 & 5 & 0 & 3 & 5 & 5 & 4.3 & 3.5 & 4.8 & 2.2 & 5 & 3 & 2 & 47.8 \\
\methodpp{} without refinement & 5 & 5 & 5 & 5 & 5 & 5 & 5 & 5 & 5 & 2.2 & 5 & 3 & 3 & \textbf{58.2} \\
\methodpp{} & 5 & 5 & 5 & 5 & 5 & 5 & 5 & 5 & 5 & 2 & 5 & 3 & 2 & 57.0 \\
\midrule
\multicolumn{15}{l}{\emph{Llama-3.1-8B}} \\
\midrule
Uncompressed cache & 5 & 5 & 5 & 4 & 5 & 5 & 4.8 & 4.5 & 5 & 0 & 3.7 & 3 & 2 & 51.9 \\
\addlinespace[2pt]
SnapKV & 5 & 0 & 0 & 0 & 0 & 0 & 0.3 & 0 & 1.6 & 0 & 3.7 & 1 & 1 & 12.5 \\
PyramidKV & 5 & 0 & 0 & 0 & 0 & 0 & 0.5 & 0 & 1.8 & 0 & 3.3 & 1 & 1 & 12.6 \\
Ada-KV & 5 & 1 & 0 & 0 & 0 & 0 & 0 & 0 & 3 & 0 & 4.3 & 1 & 1 & 15.3 \\
MixedDimKV & 4 & 0 & 0 & 0 & 0 & 0 & 0 & 0 & 2 & 0 & 3.3 & 1 & 1 & 11.3 \\
Palu & 0 & 0 & 0 & 0 & 0 & 0 & 0 & 0 & 0 & 0 & 0 & 0 & 0 & 0.0 \\
KVzip & 5 & 3 & 2 & 3 & 0 & 0 & 0.8 & 1.8 & 4.2 & 0 & 2.3 & 3 & 1 & 26.0 \\
Ada(KVzip) & 5 & 4 & 0 & 2 & 2 & 0 & 2.8 & 4.5 & 4 & 0 & 4 & 2 & 1 & 31.3 \\
KIVI-2$^{\S}$ & 5 & 5 & 4 & 4 & 4 & 3 & 4.8 & 5 & 4.6 & 0 & 4 & 3 & 3 & 49.4 \\
\addlinespace[2pt]
Attn.\ Matching, fast & 4 & 5 & 4 & 4 & 3 & 1 & 5 & 5 & 4.2 & 0 & 4 & 3 & 2 & 44.2 \\
Attn.\ Matching, self-study & 5 & 5 & 3 & 3 & 3 & 1 & 4.3 & 3 & 3.2 & 0 & 4 & 4 & 2 & 40.5 \\
KV-Surgeon, fast & 5 & 5 & 0 & 3 & 4 & 0 & 3.5 & 4.3 & 4.6 & 0 & 3.7 & 3 & 2 & 38.0 \\
KV-Surgeon, self-study & 5 & 4 & 2 & 2 & 5 & 1 & 3.5 & 3 & 4.4 & 0 & 4 & 3 & 2 & 38.9 \\
\addlinespace[2pt]
RestoreKV & 5 & 5 & 2 & 3 & 1 & 0 & 1.3 & 3 & 4.4 & 0 & 3 & 2 & 1 & 30.7 \\
\addlinespace[2pt]
KVzip + KIVI-2 & 5 & 5 & 5 & 4 & 4 & 1 & 4.5 & 4.8 & 4.6 & 0.4 & 3.7 & 3 & 1 & 45.9 \\
Ada(KVzip) + KIVI-2 & 5 & 5 & 4 & 4 & 5 & 1 & 5 & 5 & 4.4 & 0.1 & 4 & 3 & 2 & 47.5 \\
\addlinespace[2pt]
\method{} without refinement & 5 & 3 & 0 & 2 & 5 & 5 & 4.3 & 4.5 & 4.6 & 0 & 4 & 3 & 2 & 42.4 \\
\method{} & 5 & 3 & 0 & 2 & 5 & 5 & 4.3 & 4.5 & 3.8 & 0 & 4 & 3 & 2 & 41.6 \\
\methodpp{} without refinement & 5 & 5 & 5 & 4 & 5 & 5 & 4.8 & 4.5 & 4.8 & 0 & 4 & 3 & 2 & \textbf{52.1} \\
\methodpp{} & 5 & 5 & 5 & 4 & 5 & 5 & 4.8 & 4.5 & 4.8 & 0 & 4 & 3 & 2 & \textbf{52.1} \\
\bottomrule
\end{tabular}
\caption{RULER at 64K tokens and $20\times$ per task, Qwen3-4B and Llama-3.1-8B. S1 to S3: single needle (\texttt{niah\_single\_1} to \texttt{3}). MK1 to MK3: multi-key needle. MV: multi-value. MQ: multi-query. VT: variable tracking. CWE: common words. FWE: frequent words. QA1, QA2: question answering. A context scores the fraction of its reference strings found in the answer. Each task cell is the sum over the task's 5 contexts, so it is out of 5, and the total is out of 65. Bold: the best compressed total of a model. $^{\ddagger}$ $16\times$, $^{\S}$ $5.3\times$; a marked row is at that ratio and is never bold. Rows are in the order of Table~\ref{tab:lh-summary}, with a space between its groups.}
\label{tab:ruler-tasks}
\end{table}

\begin{table}[H]
\centering\footnotesize
\setlength{\tabcolsep}{2.3pt}
\begin{tabular}{lcccccccccccccc}
\toprule
Method & S1 & S2 & S3 & MK1 & MK2 & MK3 & MV & MQ & VT & CWE & FWE & QA1 & QA2 & Total \\
\midrule
\multicolumn{15}{l}{\emph{GPT-OSS-120B}} \\
\midrule
Uncompressed cache & 5 & 4 & 5 & 4 & 2 & 5 & 5 & 3 & 2.4 & 0 & 4.3 & 4 & 2 & 45.7 \\
\addlinespace[2pt]
SnapKV & 4 & 0 & 0 & 0 & 0 & 0 & 0 & 0 & 0 & 0.3 & 3.7 & 2 & 1 & 11.0 \\
PyramidKV & 4 & 0 & 0 & 0 & 0 & 0 & 0 & 0 & 0.2 & 0 & 1.3 & 2 & 1 & 8.5 \\
Ada-KV & 5 & 0 & 0 & 0 & 0 & 0 & 0 & 0 & 0.4 & 0 & 2.7 & 2 & 1 & 11.1 \\
MixedDimKV & 2 & 0 & 0 & 0 & 0 & 0 & 0 & 0 & 0 & 0.2 & 2.7 & 2 & 1 & 7.9 \\
KVzip & 5 & 1 & 1 & 1 & 0 & 0 & 0.5 & 0 & 3.6 & 0.1 & 0 & 4 & 1 & 17.2 \\
Ada(KVzip) & 5 & 0 & 1 & 0 & 0 & 0 & 0.3 & 0.3 & 1.2 & 0 & 3.3 & 4 & 1 & 16.0 \\
KIVI-2$^{\S}$ & 5 & 3 & 3 & 2 & 0 & 1 & 5 & 1.3 & 2.6 & 0 & 0.7 & 2 & 2 & 27.5 \\
\addlinespace[2pt]
KVzip + KIVI-2 & 5 & 1 & 5 & 3 & 1 & 0 & 4.8 & 0.8 & 3 & 0.7 & 0 & 4 & 2 & 30.2 \\
Ada(KVzip) + KIVI-2 & 5 & 5 & 4 & 2 & 0 & 0 & 3.5 & 1.8 & 1.8 & 0 & 2 & 3 & 2 & 30.1 \\
\addlinespace[2pt]
\method{} without refinement & 5 & 2 & 1 & 1 & 3 & 2 & 4.8 & 1.5 & 3.8 & 0 & 3.7 & 4 & 2 & 33.7 \\
\method{} & 5 & 2 & 1 & 2 & 2 & 1 & 4.5 & 1.8 & 3.8 & 0 & 4.7 & 4 & 2 & 33.7 \\
\methodpp{} without refinement & 5 & 4 & 5 & 2 & 3 & 5 & 5 & 1.8 & 2.6 & 0 & 5 & 4 & 2 & \textbf{44.4} \\
\methodpp{} & 5 & 4 & 5 & 3 & 2 & 5 & 5 & 2 & 2.6 & 0 & 4.7 & 4 & 2 & 44.3 \\
\midrule
\multicolumn{15}{l}{\emph{GLM-4.7-Flash}} \\
\midrule
Uncompressed cache & 5 & 5 & 5 & 5 & 5 & 5 & 4.8 & 5 & 5 & 0.2 & 4.7 & 3 & 2 & 54.6 \\
\addlinespace[2pt]
SnapKV & 5 & 1 & 0 & 0 & 0 & 0 & 0 & 0.5 & 4.8 & 0.1 & 3.7 & 2 & 1 & 18.1 \\
PyramidKV & 5 & 0 & 0 & 0 & 0 & 0 & 0 & 0 & 2.8 & 0 & 3.7 & 2 & 1 & 14.5 \\
Ada-KV & 5 & 1 & 0 & 0 & 0 & 0 & 0 & 0.5 & 4.8 & 0.2 & 4.3 & 2 & 1 & 18.8 \\
KVzip & 5 & 0 & 0 & 0 & 0 & 0 & 0 & 0 & 5 & 0 & 0 & 2 & 1 & 13.0 \\
Ada(KVzip) & 5 & 3 & 2 & 3 & 1 & 0 & 1.8 & 1.3 & 5 & 0 & 1.7 & 2 & 1 & 26.7 \\
KIVI-2$^{\S}$ & 5 & 5 & 5 & 5 & 4 & 5 & 4.5 & 5 & 5 & 0.7 & 4.7 & 5 & 2 & 55.9 \\
\addlinespace[2pt]
KVzip + KIVI-2 & 5 & 5 & 5 & 4 & 4 & 1 & 3 & 5 & 5 & 0.5 & 4.3 & 5 & 2 & 48.8 \\
Ada(KVzip) + KIVI-2 & 5 & 5 & 5 & 5 & 4 & 3 & 4 & 5 & 5 & 0.3 & 3.7 & 4 & 2 & 51.0 \\
\addlinespace[2pt]
\method{} without refinement & 5 & 5 & 0 & 3 & 4 & 4 & 4.5 & 4.3 & 4.8 & 0.3 & 4.7 & 4 & 2 & 45.5 \\
\method{} & 5 & 5 & 0 & 3 & 5 & 5 & 4.5 & 4.5 & 4.8 & 0.2 & 4.7 & 3 & 2 & 46.7 \\
\methodpp{} without refinement & 5 & 5 & 5 & 5 & 5 & 5 & 4.8 & 5 & 5 & 0.3 & 4.7 & 3 & 2 & \textbf{54.7} \\
\methodpp{} & 5 & 5 & 5 & 5 & 5 & 5 & 4.8 & 5 & 5 & 0.3 & 4.7 & 3 & 2 & \textbf{54.7} \\
\bottomrule
\end{tabular}
\caption{RULER at 64K tokens and $20\times$ per task, GPT-OSS-120B and GLM-4.7-Flash. S1 to S3: single needle (\texttt{niah\_single\_1} to \texttt{3}). MK1 to MK3: multi-key needle. MV: multi-value. MQ: multi-query. VT: variable tracking. CWE: common words. FWE: frequent words. QA1, QA2: question answering. A context scores the fraction of its reference strings found in the answer. Each task cell is the sum over the task's 5 contexts, so it is out of 5, and the total is out of 65. Bold: the best compressed total of a model. $^{\S}$ $5.3\times$; a marked row is at that ratio and is never bold. Rows are in the order of Table~\ref{tab:lh-summary}, with a space between its groups.}
\label{tab:ruler-tasks-large}
\end{table}

\section{Ablations}
\label{app:ablation}

We remove or replace one component of \methodpp{} at a time, on
GPT-OSS-120B and Qwen3-4B at $20\times$ and $50\times$, on two
LongHealth contexts (patients 1--5 and 6--10), and report every variant
before the gradient steps and after 8 (Table~\ref{tab:ablation}). The
attention-output error on the question tokens separates the variants;
accuracy mostly does not, since a cell pools 400 answers and two builds
of the same method differed by up to 7 answers of 200 on one context.
The ratios below are for the caches before the gradient steps.

\myparagraph{Basis and sensitivities.}
The largest effects come from the two uses of the curvature. With a
plain SVD basis in place of the curvature metric the error is 1.5 to 2.7
times that of the full method, and this is the one variant whose
accuracy is lower in every block before the steps, and in all but one
cell after them (22.0 against 40.3 percent on
the extended questions on GPT-OSS-120B at $50\times$, after the steps).
With the sensitivities averaged over the tokens of a layer, so that the
cost no longer tells tokens apart, the error is 1.9 to 5.2 times higher.

\myparagraph{Allocation.}
An equal budget per layer in place of the common price raises the error
by 15 to 25 percent, and one prefix length per layer in place of
per-token prefixes by 20 to 28 percent. Eviction contributes least:
forbidding it raises the error by at most 3 percent.

\myparagraph{Quantization.}
A single bit width of 4 raises the error by 14 to 49 percent. Uniform
codebooks with a clip search in place of the Lloyd--Max codebooks, the
format that the serving kernel reads (Section~\ref{sec:serving}), raise
it by 2 to 3 percent, with accuracy within 1.7 points of the full method
at $20\times$ on both models.

\myparagraph{Exact rows and value refit.}
Without the exact rows the error rises by 12 to 15 percent on
GPT-OSS-120B and is 2.0 to 2.3 times higher on Qwen3-4B. Without the
value refit it rises by 31 to 76 percent.

\begin{table}[H]
\centering\footnotesize
\setlength{\tabcolsep}{4pt}
\begin{tabular}{lcccccc}
\toprule
 & \multicolumn{2}{c}{Error $\times 100$} & \multicolumn{2}{c}{Original (\%)} & \multicolumn{2}{c}{Extended (\%)} \\
\cmidrule(lr){2-3}\cmidrule(lr){4-5}\cmidrule(lr){6-7}
Variant & before & 8 steps & before & 8 steps & before & 8 steps \\
\midrule
\multicolumn{7}{l}{\emph{GPT-OSS-120B, $20\times$}} \\
\midrule
\methodpp{} (full method) & \textbf{1.290} & \textbf{1.236} & 75.8 & 77.0 & 45.7 & 45.7 \\
Plain SVD basis & 2.524 & 2.190 & 73.2 & 74.2 & 36.7 & 41.3 \\
Sensitivities averaged over tokens & 2.430 & 2.230 & 74.0 & 76.2 & 42.0 & 45.7 \\
Equal budget per layer & 1.609 & 1.512 & 76.8 & 77.2 & 42.3 & 46.0 \\
One prefix length per layer & 1.581 & 1.521 & 75.8 & 75.8 & 42.0 & 45.3 \\
One bit width (4 bits) & 1.787 & 1.638 & 76.0 & 75.0 & 43.3 & 43.7 \\
Uniform codebooks, clip search & 1.323 & 1.264 & 76.0 & 76.5 & 44.0 & 45.7 \\
No eviction & 1.306 & 1.250 & 76.5 & 77.0 & 44.0 & 46.3 \\
No exact rows & 1.482 & 1.438 & 76.5 & 77.2 & 44.0 & 44.7 \\
No value refit & 1.693 & 1.339 & 76.8 & 77.8 & 44.3 & 46.0 \\
\midrule
\multicolumn{7}{l}{\emph{GPT-OSS-120B, $50\times$}} \\
\midrule
\methodpp{} (full method) & \textbf{3.959} & \textbf{3.626} & 69.5 & 75.0 & 30.7 & 40.3 \\
Plain SVD basis & 5.942 & 5.139 & 59.2 & 68.2 & 13.3 & 22.0 \\
Sensitivities averaged over tokens & 7.862 & 6.652 & 67.5 & 71.5 & 23.7 & 31.7 \\
Equal budget per layer & 4.656 & 4.277 & 66.8 & 70.5 & 28.3 & 36.0 \\
One prefix length per layer & 5.061 & 4.560 & 68.5 & 72.0 & 25.3 & 32.3 \\
One bit width (4 bits) & 4.528 & 4.066 & 71.0 & 72.2 & 30.7 & 36.3 \\
Uniform codebooks, clip search & 4.035 & 3.689 & 69.0 & 72.8 & 31.0 & 35.3 \\
No eviction & 4.061 & 3.696 & 70.8 & 73.5 & 29.3 & 39.3 \\
No exact rows & 4.445 & 4.016 & 70.5 & 75.5 & 30.3 & 37.3 \\
No value refit & 5.329 & 4.108 & 69.8 & 72.5 & 26.0 & 36.7 \\
\midrule
\multicolumn{7}{l}{\emph{Qwen3-4B, $20\times$}} \\
\midrule
\methodpp{} (full method) & 0.417 & \textbf{0.372} & 79.0 & 79.5 & 52.7 & 50.7 \\
Plain SVD basis & 1.109 & 0.858 & 78.8 & 78.0 & 50.0 & 50.0 \\
Sensitivities averaged over tokens & 2.175 & 2.102 & 79.0 & 79.8 & 52.7 & 51.3 \\
Equal budget per layer & 0.498 & 0.418 & 79.2 & 79.2 & 52.0 & 52.0 \\
One prefix length per layer & 0.515 & 0.432 & 81.0 & 79.5 & 52.7 & 51.7 \\
One bit width (4 bits) & 0.622 & 0.500 & 77.8 & 80.0 & 51.7 & 49.0 \\
Uniform codebooks, clip search & 0.428 & 0.383 & 80.2 & 80.0 & 52.0 & 50.3 \\
No eviction & \textbf{0.416} & \textbf{0.372} & 79.2 & 79.5 & 51.0 & 52.0 \\
No exact rows & 0.966 & 0.970 & 79.0 & 79.2 & 53.7 & 52.7 \\
No value refit & 0.734 & 0.424 & 79.5 & 79.5 & 50.0 & 52.3 \\
\midrule
\multicolumn{7}{l}{\emph{Qwen3-4B, $50\times$}} \\
\midrule
\methodpp{} (full method) & \textbf{1.405} & \textbf{1.146} & 77.8 & 78.8 & 49.0 & 49.7 \\
Plain SVD basis & 2.603 & 1.998 & 72.8 & 79.2 & 36.7 & 41.7 \\
Sensitivities averaged over tokens & 5.749 & 4.187 & 80.8 & 79.0 & 46.0 & 47.7 \\
Equal budget per layer & 1.618 & 1.347 & 78.0 & 78.2 & 51.7 & 49.3 \\
One prefix length per layer & 1.692 & 1.389 & 79.5 & 79.8 & 46.7 & 46.7 \\
One bit width (4 bits) & 1.611 & 1.286 & 78.2 & 78.2 & 49.0 & 49.7 \\
Uniform codebooks, clip search & 1.432 & 1.169 & 78.8 & 79.2 & 51.7 & 49.7 \\
No eviction & 1.444 & 1.157 & 78.0 & 79.0 & 48.7 & 48.3 \\
No exact rows & 2.807 & 2.524 & 78.2 & 78.0 & 49.7 & 49.7 \\
No value refit & 2.349 & 1.338 & 78.2 & 78.2 & 44.7 & 47.3 \\
\bottomrule
\end{tabular}
\caption{Leave-one-out study at $20\times$ and $50\times$. Each row below the first changes one component of \methodpp{}. Columns come in pairs: the cache before the gradient steps and the cache after 8. Error: attention-output error on the question tokens, times 100, mean of the two contexts (patients 1 to 5 and 6 to 10). Original: accuracy on the original LongHealth questions, 400 answers per cell (2 contexts, 100 questions each, 2 option orders). Extended: accuracy on the answerable extended questions (near miss, cross-patient, timeline), 300 answers per cell. Bold: the lowest error of a column within a block. The binomial standard error of an accuracy cell is 2.0 to 2.9 points.}
\label{tab:ablation}
\end{table}

\subsection{Hyperparameters}
\label{app:probes}

The settings of Table~\ref{tab:settings} are varied one at a time on the
context of patients 1--5.

\myparagraph{Backward passes and random seed.}
The curvature is estimated from one backward pass with random signs.
Table~\ref{tab:probes} repeats the build with 2, 4, and 8 passes and
with two other seeds, and the result does not change: the
attention-output error at $20\times$ stays between 1.31 and
1.32 percent on GPT-OSS-120B and between 0.42 and 0.45 on Qwen3-4B. The
cost does: on Qwen3-4B the curvature stage takes 70 seconds with one
pass and 474 with eight. Keeping the gradients of the pass for the
sensitivities, instead of computing them twice, trades memory for time
(24.9 against 12.6~GiB and 70 against 79 seconds on Qwen3-4B; 69.6
against 64.2~GiB and 21 against 41 seconds on GPT-OSS-120B).

\myparagraph{Gradient steps and learning rate.}
With the default rate of $3\times10^{-3}$ the error keeps falling
through 32 steps (Table~\ref{tab:steps-lr}); a rate of $10^{-2}$ is too
high, and at $20\times$ the error does not fall in the first 16 steps. At
$20\times$ the steps change the error and not the answers. At $50\times$
on GPT-OSS-120B they do change the answers, and most of the change comes
in the first 8 steps, which is the number we use.

\myparagraph{Shrinkage of the metric and the menu of bit widths.}
Table~\ref{tab:shrink-widths} varies both on Qwen3-4B. A longer menu of
widths lowers the error slightly (0.40 against 0.42
percent at $20\times$) and is paid in compression time: the
codebook-error tables take 25 seconds with 15 widths against
6 with the default five, while the price search takes the
same time. A menu of two widths raises the error to 0.48. A
smaller shrinkage of the metric gave a lower error than the default of
0.1 (0.33 against 0.42 percent at $20\times$) at the same
accuracy. This is one model and one context, and we kept the value that
was fixed before these runs.

\begin{table}[H]
\centering\footnotesize
\setlength{\tabcolsep}{2.5pt}
\begin{tabular}{lcccccccccc}
\toprule
 & \multicolumn{2}{c}{Error $\times 100$} & \multicolumn{2}{c}{Original (\%)} & \multicolumn{2}{c}{Extended (\%)} & Time & Peak & \multicolumn{2}{c}{To 8 probes} \\
\cmidrule(lr){2-3}\cmidrule(lr){4-5}\cmidrule(lr){6-7}\cmidrule(lr){10-11}
Setting & before & 8 steps & before & 8 steps & before & 8 steps & (s) & (GiB) & TV & rank \\
\midrule
\multicolumn{11}{l}{\emph{GPT-OSS-120B}} \\
\midrule
1 probe (default) & 1.320 & 1.262 & 75.0 & 74.5 & 48.0 & 48.7 & 21 & 69.6 & 0.002 & 0.999 \\
1 probe, gradients recomputed & 1.319 & 1.261 & 75.5 & 75.0 & 48.0 & 50.0 & 41 & 64.2 & 0.003 & 0.999 \\
2 probes & 1.306 & 1.250 & 73.0 & 75.5 & 50.0 & 52.7 & 39 & 75.6 & 0.002 & 0.999 \\
4 probes & 1.306 & 1.253 & 75.0 & 76.0 & 49.3 & 50.0 & 58 & 87.5 & 0.002 & 0.999 \\
8 probes & 1.306 & 1.243 & 73.0 & 74.5 & 50.0 & 49.3 & 200 & 64.2 & 0.000 & 1.000 \\
1 probe, seed 1 & 1.315 & 1.255 & 74.0 & 76.0 & 47.3 & 50.0 & 24 & 69.6 & 0.002 & 0.999 \\
1 probe, seed 2 & 1.317 & 1.263 & 73.0 & 76.5 & 49.3 & 51.3 & 23 & 69.6 & 0.003 & 0.999 \\
\midrule
\multicolumn{11}{l}{\emph{Qwen3-4B}} \\
\midrule
1 probe (default) & 0.420 & 0.371 & 77.0 & 76.5 & 52.7 & 54.7 & 70 & 24.9 & 0.027 & 0.975 \\
1 probe, gradients recomputed & 0.420 & 0.376 & 77.5 & 76.5 & 52.0 & 52.7 & 79 & 12.6 & 0.027 & 0.976 \\
2 probes & 0.426 & 0.382 & 78.0 & 77.5 & 53.3 & 52.0 & 115 & 38.6 & 0.020 & 0.984 \\
4 probes & 0.440 & 0.389 & 78.5 & 77.0 & 50.7 & 50.7 & 188 & 65.8 & 0.011 & 0.994 \\
8 probes & 0.450 & 0.394 & 79.0 & 78.0 & 51.3 & 53.3 & 474 & 12.6 & 0.000 & 1.000 \\
1 probe, seed 1 & 0.419 & 0.378 & 77.0 & 78.0 & 51.3 & 52.7 & 64 & 24.9 & 0.026 & 0.979 \\
1 probe, seed 2 & 0.421 & 0.376 & 77.0 & 76.5 & 54.7 & 52.7 & 83 & 24.9 & 0.027 & 0.973 \\
\bottomrule
\end{tabular}
\caption{Number of probes and probe seed at $20\times$, on the context of patients 1 to 5. Columns come in pairs: the cache before the gradient steps and the cache after 8. Error: attention-output error on the question tokens, times 100. Original: accuracy on the original questions (200 answers: 100 questions, 2 option orders). Extended: accuracy on the answerable extended questions (150 answers). Time and peak: seconds and peak GPU memory of the stage that runs the probe pass and builds the sensitivity table from it. TV: total variation between the layers' shares of the budget and those of the 8-probe build. Rank: rank correlation between the layers' ranks and those of the 8-probe build. Gradients recomputed: the probe gradients are not kept, and the table computes them a second time. The 8-probe build also recomputes them, because they do not fit in memory.}
\label{tab:probes}
\end{table}

\begin{table}[H]
\centering\small
\setlength{\tabcolsep}{4pt}
\begin{tabular}{lcccccccccc}
\toprule
 & \multicolumn{5}{c}{Attention-output error $\times 100$} & \multicolumn{5}{c}{Accuracy, original (\%)} \\
\cmidrule(lr){2-6}\cmidrule(lr){7-11}
Learning rate & 0 & 4 & 8 & 16 & 32 & 0 & 4 & 8 & 16 & 32 \\
\midrule
\multicolumn{11}{l}{\emph{GPT-OSS-120B, $20\times$}} \\
\midrule
$10^{-3}$ & 1.321 & 1.280 & 1.244 & 1.186 & 1.125 & 74.5 & 75.0 & 76.5 & 76.5 & 76.0 \\
$3\times 10^{-3}$ (default) & 1.321 & 1.298 & 1.264 & 1.200 & 1.136 & 76.5 & 76.0 & 75.0 & 74.5 & 74.5 \\
$10^{-2}$ & 1.320 & 1.320 & 1.329 & 1.374 & 1.272 & 76.0 & 75.0 & 75.5 & 74.5 & 74.0 \\
\midrule
\multicolumn{11}{l}{\emph{GPT-OSS-120B, $50\times$}} \\
\midrule
$10^{-3}$ & 3.955 & 3.799 & 3.652 & 3.479 & 3.284 & 67.5 & 69.5 & 69.0 & 71.5 & 73.0 \\
$3\times 10^{-3}$ (default) & 3.954 & 3.754 & 3.617 & 3.438 & 3.130 & 67.5 & 69.5 & 73.5 & 74.5 & 75.5 \\
$10^{-2}$ & 3.954 & 3.891 & 3.760 & 3.617 & 3.373 & 67.0 & 75.0 & 71.5 & 73.0 & 73.5 \\
\midrule
\multicolumn{11}{l}{\emph{Qwen3-4B, $20\times$}} \\
\midrule
$10^{-3}$ & 0.421 & 0.370 & 0.342 & 0.306 & 0.269 & 75.5 & 75.5 & 75.5 & 75.5 & 74.5 \\
$3\times 10^{-3}$ (default) & 0.420 & 0.400 & 0.371 & 0.321 & 0.268 & 77.5 & 75.5 & 76.0 & 76.5 & 77.0 \\
$10^{-2}$ & 0.420 & 0.423 & 0.423 & 0.429 & 0.407 & 75.5 & 77.5 & 76.5 & 79.0 & 77.5 \\
\midrule
\multicolumn{11}{l}{\emph{Qwen3-4B, $50\times$}} \\
\midrule
$10^{-3}$ & 1.415 & 1.282 & 1.191 & 1.076 & 0.954 & 75.0 & 74.0 & 75.0 & 75.5 & 76.0 \\
$3\times 10^{-3}$ (default) & 1.416 & 1.242 & 1.152 & 1.028 & 0.870 & 75.5 & 75.0 & 75.0 & 76.0 & 76.5 \\
$10^{-2}$ & 1.415 & 1.402 & 1.354 & 1.263 & 1.031 & 75.0 & 74.0 & 76.0 & 78.5 & 76.0 \\
\bottomrule
\end{tabular}
\caption{Number of gradient steps and learning rate, on the context of patients 1 to 5. The column heads are the number of steps; 0 is the cache before the steps. Left: attention-output error on the question tokens, times 100. Right: accuracy on the original questions (200 answers: 100 questions, 2 option orders). Each learning rate is one run, scored at every step count of its row.}
\label{tab:steps-lr}
\end{table}

\begin{table}[H]
\centering\footnotesize
\setlength{\tabcolsep}{3pt}
\begin{tabular}{lcccccccccc}
\toprule
 & \multicolumn{3}{c}{$20\times$} & \multicolumn{3}{c}{$50\times$} & & \multicolumn{3}{c}{Seconds at $20\times$} \\
\cmidrule(lr){2-4}\cmidrule(lr){5-7}\cmidrule(lr){9-11}
Setting & Error & Orig. & Ext. & Error & Orig. & Ext. & Bits & tables & search & fits \\
\midrule
Default & 0.420 & 77.5 & 52.7 & 1.416 & 75.5 & 49.3 & 3.79 & 6 & 27 & 8 \\
Shrinkage 0 & 0.330 & 77.5 & 52.0 & 1.312 & 74.5 & 49.3 & 4.01 & 6 & 32 & 8 \\
Shrinkage 0.01 & 0.331 & 75.5 & 52.0 & 1.306 & 76.5 & 49.3 & 4.00 & 6 & 29 & 8 \\
Widths 0 to 14 and 16 & 0.399 & 77.0 & 53.3 & 1.370 & 75.5 & 50.7 & 3.63 & 25 & 30 & 12 \\
Widths 0/4/8 & 0.481 & 77.0 & 52.7 & 1.633 & 76.0 & 52.0 & 4.66 & 5 & 32 & 6 \\
\bottomrule
\end{tabular}
\caption{Shrinkage of the metric and menu of bit widths on Qwen3-4B, before the gradient steps, on the context of patients 1 to 5. The default is shrinkage 0.1 and the widths 0/2/3/4/8/16; each other row changes one of the two. Error: attention-output error on the question tokens, times 100. Orig.: accuracy (\%) on the original questions (200 answers). Ext.: accuracy (\%) on the answerable extended questions (150 answers). Bits: mean bits per kept coordinate at $20\times$. Seconds at $20\times$: the codebook-error tables (every coordinate's error at every width of the menu), the price search, and the final codebook fits. The times are stage clocks of one accuracy run each.}
\label{tab:shrink-widths}
\end{table}

\section{How the budget is allocated}
\label{app:allocation}

This appendix shows what the allocation decides,
on GPT-OSS-120B and LongHealth, where only the 18 full-attention layers
are compressed.

\begin{figure}[H]
\centering
\includegraphics[width=\linewidth]{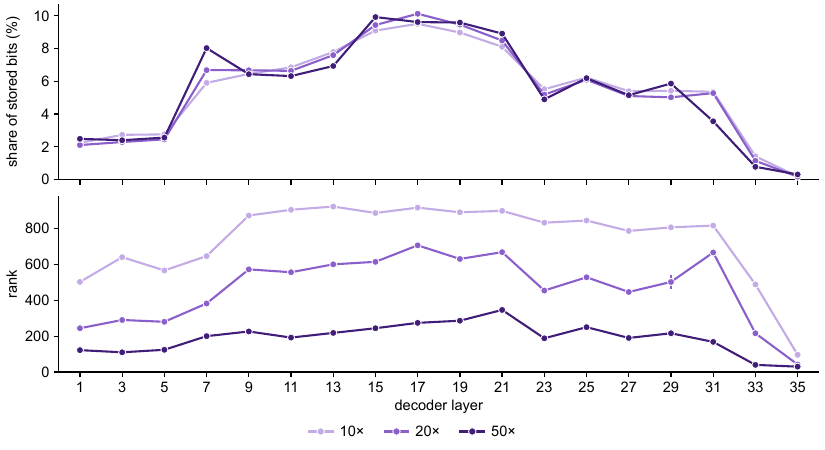}
\caption{The allocation of \methodpp{} on GPT-OSS-120B at $10\times$,
$20\times$, and $50\times$: each layer's share of the stored bits (top,
percent) and its rank (bottom), averaged over the four LongHealth
contexts; error bars are $\pm1$ standard error over contexts. The x axis
lists the 18 compressed layers by their index in the model.}
\label{fig:alloc-ratio}
\end{figure}

\myparagraph{How the allocation changes with the budget.}
The common price spreads the budget unevenly across layers and nearly
the same way at every ratio (Figure~\ref{fig:alloc-ratio}). The middle
layers receive the most, 7.6 to 10.1 percent of the
bits each for layers 13 to 21 at $20\times$, the first three compressed
layers 2.1 to 2.5 percent, and the last one
0.2 percent. From $10\times$ to $50\times$ a layer's share moves
by at most 2.1 points, while its rank falls about fourfold: the
mean rank over layers is 739 at $10\times$, 466 at
$20\times$, and 190 at $50\times$. Precision falls far less,
from 4.0 bits per stored coordinate to 3.6 and
3.4: as the budget tightens, the solver cuts rank and tokens
before precision. Eviction grows from 6.4 to 13.8 percent
of the token--layer pairs and is concentrated at the two ends of the
model: at $20\times$ the last layer evicts 78 percent of its
tokens and the first compressed layer 33, while layers 7 to
31 evict at most 2.7 percent.

\begin{figure}[H]
\centering
\includegraphics[width=\linewidth]{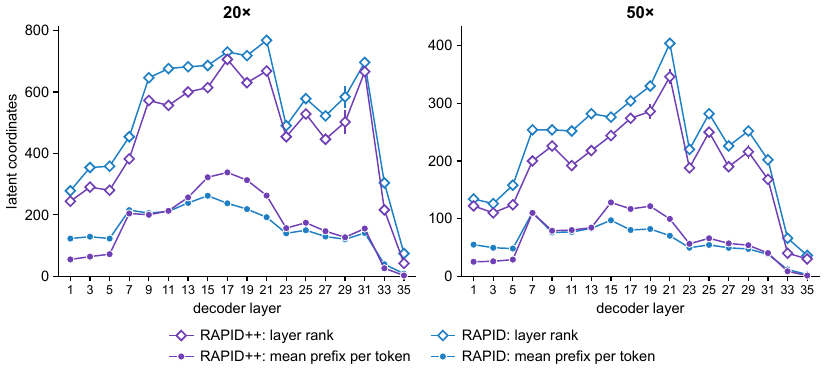}
\caption{Layer rank (hollow diamonds) and mean prefix per token (filled
circles) of \method{} and \methodpp{} on GPT-OSS-120B at $20\times$ and
$50\times$, averaged over the four LongHealth contexts; error bars are
$\pm1$ standard error over contexts.}
\label{fig:alloc-rapid-pp}
\end{figure}

\myparagraph{Ranks and per-token prefixes.}
The rank of a layer is the longest prefix any token keeps; the mean
prefix is what a typical token keeps (Figure~\ref{fig:alloc-rapid-pp}).
In both variants a typical token keeps about a third of the layer's
rank: at $20\times$ the mean prefix is 37 percent of the rank
for \methodpp{} and 30 percent for \method{}. At $20\times$ on GPT-OSS-120B the ranks of \methodpp{} reach 706 of the 1,024 dimensions of a row, while a token keeps 172 coordinates on average; this long tail of coordinates is what the cap of the serving kernel removes (Appendix~\ref{app:kernel}). The two differ in
where the bits go. \methodpp{} gives the middle layers longer prefixes
(a mean of 338 coordinates in layer 17 at $20\times$, against
237 for \method{}) and the first layers shorter ones
(55 against 123 in layer 1), where it also evicts
more. \method{} evicts a few percent of the tokens in every layer, and
about 820 tokens of a context in all layers at once;
\methodpp{} evicts no token in all layers. The two variants differ only
in their reference queries, and so in the sensitivities the allocation
receives.

\section{Our components added to the baselines}
\label{app:baselines}

The baselines of Section~\ref{sec:benchmarks} are run as published.
Here we add each of our two components to them, on Qwen3-4B.
The baselines in this appendix come from a separate run of each method,
so their scores differ from those of Appendix~\ref{app:lh-full} by up to
1.4 points on LongHealth and 5.3 on the extended questions.

\begin{figure}[H]
\centering
\includegraphics[width=0.85\linewidth]{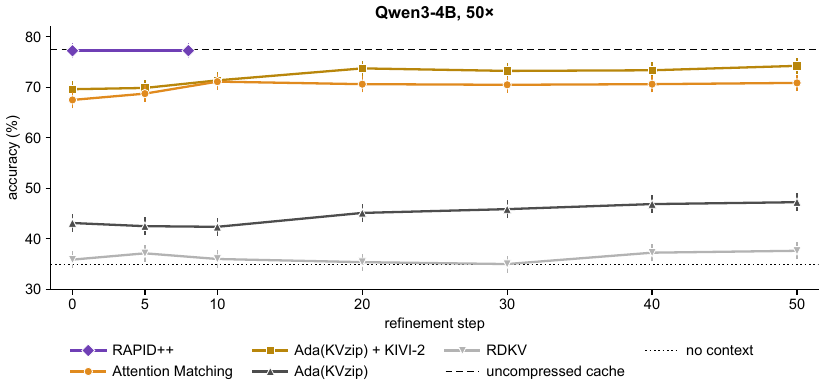}
\caption{Qwen3-4B at $50\times$: accuracy against refinement step when
the refinement of \methodpp{} starts from each method's cache. Step 0 is
the method's own cache: for Attention Matching its published
$50\times$ highest-attention-keys cache; RDKV and Ada(KVzip) + KIVI-2, which store
quantized rows, are trained together with their quantization grids. Each point pools the four
contexts and two answer orders (800 answers); error bars and bands are
$\pm1$ binomial standard error. The baselines are refined for 50 steps; \methodpp{} is shown
without refinement (step 0) and after its 8 steps.}
\label{fig:refine}
\end{figure}

\myparagraph{Refinement.}
To separate the effect of the refinement from that of our allocation,
we refine the $50\times$ cache of each baseline with the refinement of
\methodpp{} (the same reference queries, objective, and optimizer), run
for 50 steps (Figure~\ref{fig:refine}).
Refinement raises the Attention Matching cache from 67.5 to 70.9
percent and Ada(KVzip) from 43.1 to 47.2, and barely moves RDKV (35.9
to 37.6, near the no-context level).
Ada(KVzip) + KIVI-2, trained together with its quantization grid
like RDKV, rises from 69.6 to 74.2 and stays served at $50\times$.
\methodpp{} scores 77.2 at this ratio, with and without its
refinement (Table~\ref{tab:main}), above
every refined baseline.
Refinement helps every cache that keeps enough of the context, but it
does not close the gap left by a weaker allocation.

\myparagraph{Quantization.}
Storing the pairs Ada(KVzip) keeps in KIVI-2 lets eviction keep about
five times as many tokens at the same size, and helps it substantially:
at $20\times$, from 55.0 to 75.2 percent on LongHealth and from 10.2 to
43.0 on the extended questions (Table~\ref{tab:baselines-quant}).
Quantizing Attention Matching's $10\times$ cache instead of compacting
it further matches or slightly improves on its own caches of the same
size: at 8 bits ($17.8\times$) it scores as its $20\times$ cache on
LongHealth and 1.7 points higher on the extended questions, and at 2
bits ($52.7\times$) it is on par with its $50\times$ cache.

\begin{table}[H]
\centering\small
\begin{tabular}{lccc}
\toprule
Method & Served ratio & LongHealth & Extended questions \\
\midrule
Uncompressed cache & $1\times$ & 77.5 & 49.3 \\
\midrule
\multicolumn{4}{l}{\emph{About $20\times$}} \\
Ada(KVzip) & $20\times$ & 55.0 & 10.2 \\
Ada(KVzip) + KIVI-2 & $20\times$ & 75.2 & 43.0 \\
Attention Matching (highest-attention keys) & $20\times$ & 75.8 & 35.3 \\
Attention Matching $10\times$ + KIVI-8 & $17.8\times$ & 75.8 & 37.0 \\
\methodpp{} & $20\times$ & \textbf{77.5} & \textbf{47.5} \\
\midrule
\multicolumn{4}{l}{\emph{About $50\times$}} \\
Ada(KVzip) & $50\times$ & 43.2 & 2.0 \\
Ada(KVzip) + KIVI-2 & $50\times$ & 69.6 & 30.3 \\
Attention Matching (OMP) & $50\times$ & 67.8 & 23.0 \\
Attention Matching $10\times$ + KIVI-2 & $52.7\times$ & 68.0 & 24.7 \\
\methodpp{} & $50\times$ & \textbf{77.2} & \textbf{47.3} \\
\bottomrule
\end{tabular}
\caption{Quantization added to two baselines on Qwen3-4B, each at the
size it is served. Eviction: the pairs Ada(KVzip) keeps, stored in
KIVI-2. Attention Matching: its own $10\times$ cache
\citep{zweiger2026attentionmatching} quantized with KIVI-8 or KIVI-2,
next to its own $20\times$ and $50\times$ caches. LongHealth: 800
answers per cell; extended questions: the three answerable categories,
600 answers. \methodpp{}: the rows of
Appendix~\ref{app:lh-full}; the baseline rows are from the separate run of this appendix. Best compressed cache per block in bold.}
\label{tab:baselines-quant}
\end{table}

\myparagraph{Summary.}
Each component helps a baseline on its own, and neither closes the gap
to \methodpp{}, which chooses how many tokens to keep, in how many
dimensions, and at what precision within one budget, and then refines
every layer against its attention output.
KVzip + KIVI-2 and Ada(KVzip) + KIVI-2 are now rows of the main
comparison (Table~\ref{tab:main}); the other combinations are not
published methods, and we keep them out of it.

\section{End-to-end training}
\label{sec:e2e}

\begin{figure}[h]
\centering
\includegraphics[width=\linewidth]{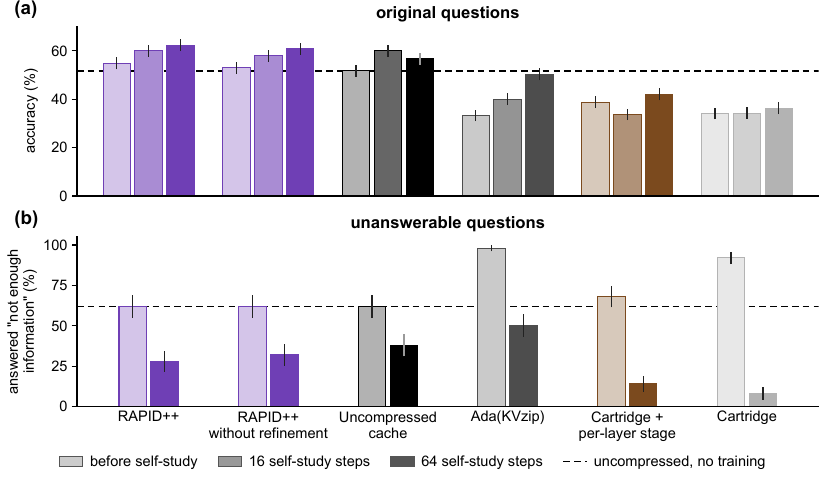}
\caption{Llama-3.2-3B on one 110K-token context of 10 patients at
$53\times$, before and after self-study from each starting cache.
\textbf{(a)} LongHealth accuracy (\%, 400 answers) after 0, 16, and 64
self-study steps. \textbf{(b)} The share of the unanswerable extended
questions answered with ``the records do not contain enough
information'', the right answer there, after 0 and 64 steps (higher is
better); 50 questions, one option order. The cartridge is trained with the recipe of Cartridges from its
own initialization, and the other caches continue with the same
self-study data; the uncompressed cache has all of its rows trainable.
Dashed lines are the uncompressed cache without training; error bars are
$\pm1$ binomial standard error.}
\label{fig:e2e-bars}
\end{figure}

In many practical settings, traces of how users query a context are
available, and a few steps of end-to-end training on them may be
affordable. We measure what such training adds using the self-study
data and objective of Cartridges \citep{eyuboglu2025cartridges}: we
continue training the compressed caches end to end, and compare with a
cartridge trained by their recipe at the same size
(Figure~\ref{fig:e2e-bars}).

We run this comparison on Llama-3.2-3B with a 110K-token context at
$53\times$, the setting of Cartridges (Appendix~\ref{app:e2e}). Without
any end-to-end training the uncompressed cache answers 51.8 percent of
the LongHealth questions and \methodpp{} 54.8 (53.0 without
refinement). Sixteen self-study steps raise \methodpp{}
to 60.0 percent and 32 steps to 62.5, while the caches that do not
start from a good approximation of the context stay far behind: after 64
steps Ada(KVzip) is at 50.2 percent and the cartridge at 36.2
(Figure~\ref{fig:e2e-bars}). The same training also raises the
uncompressed cache, from 51.8 to 60.5 percent, so the gain is a property
of the self-study signal. The better the starting cache, the better the trained
cache: \methodpp{}, at 224~MiB, follows the uncompressed cache through that
training, and the other starts of the same size do not. End-to-end training on generated
conversations also makes every cache more willing to answer questions it
has no information for: on the unanswerable extended questions, the
share answered with ``the records do not contain enough information''
falls from 62 percent to between 28 and 38 for the uncompressed cache
and \methodpp{}, and from 92 to 8 for the cartridge
(Appendix~\ref{app:unanswerable}).

Cartridges showed that end-to-end training on self-study data can bring
a compact cache close to the full context. Our runs add two observations
(Figure~\ref{fig:e2e-bars}). First, the start matters: with the same
data and the same 64 steps, a cache that starts from \methodpp{} ends 12
points above one that starts from Ada(KVzip) and 26 above
the cartridge. Second, the trained caches can exceed the untrained
uncompressed cache when the context is long enough to degrade the
model's own use of it: Llama-3.2-3B answers 69.0 percent of these
questions with one patient's record in context and 52.0 with ten. We ran
64 self-study steps from every start; a full run of the cartridge with
its authors' code, 2,048 steps, reaches 46.3 percent
(Appendix~\ref{app:e2e}). The accuracy at every step, the uncompressed
model on shorter contexts, and the extended questions are in
Appendix~\ref{app:e2e}.

We leave the analysis of this mechanism to future work. The control with
the uncompressed cache shows that the gain is not specific to a
compressed start, so it is not explained by per-layer errors that
compound across layers and that end-to-end training would correct. A
more likely reading is that self-study distills the answers the model
gives when it reads a short part of the context into a cache that the
model reads whole. Whether a per-layer objective with such targets
recovers part of the gain without a backward pass through the model is
open.

\subsection{Llama-3.2-3B on a 110K-token context}
\label{app:e2e}

We now evaluate on Llama-3.2-3B at
$53\times$: the accuracy of every starting cache at every scored step,
the same training applied to the uncompressed cache, the uncompressed
model on shorter contexts, and abstention on the unanswerable questions. The cartridge is trained with the recipe of Cartridges
\citep{eyuboglu2025cartridges} from its own initialization, and the
other caches continue with the same self-study data.

\begin{figure}[H]
\centering
\includegraphics[width=\linewidth]{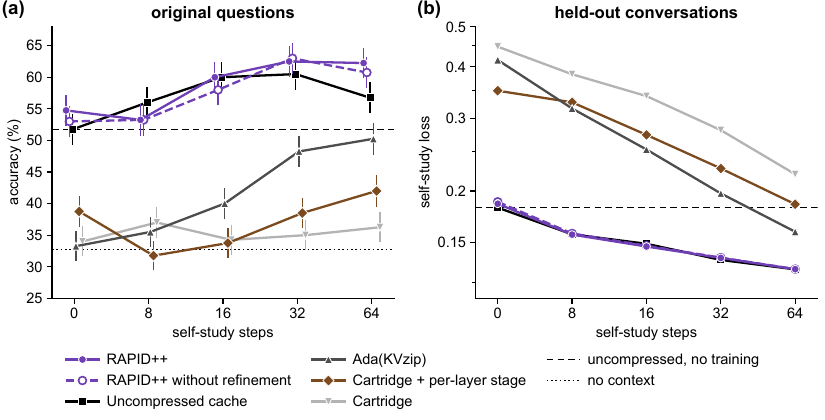}
\caption{Llama-3.2-3B, one 110K-token context of 10 patients, at
$53\times$ (224~MiB), self-study from each starting cache. \textbf{(a)}
Accuracy (\%) on the LongHealth questions (200 questions in two orders)
after 0, 8, 16, 32, and 64 self-study steps; one step is a batch of 32
sequences of 2,048 tokens. Dashed: the uncompressed cache without
training; dotted: no context. \textbf{(b)} The self-study loss on 64
conversations that no run trains on. The uncompressed cache has all of
its rows trainable (11.6~GiB). Error bars are $\pm1$ binomial standard
error.}
\label{fig:two-stage}
\end{figure}

Figure~\ref{fig:two-stage} uses the setting of Cartridges: the ten
patients of the first two contexts in one context,
compressed at $53\times$ to 224~MiB, the size of a cartridge of 2,048
rows. Every start is trained with the self-study objective and data of
Cartridges, 32 sequences of 2,048 tokens per step, and scored after 0,
8, 16, 32, and 64 steps (Table~\ref{tab:e2e-steps}). Before self-study
\methodpp{} answers 54.8 percent of the questions (53.0 without
refinement) and the uncompressed cache 51.8. Self-study raises
\methodpp{} to 60.0 percent after 16 steps and to 62.5 after 32
(58.0 and 63.0 without refinement). The same steps on the uncompressed cache, with
all of its rows trainable, raise it from 51.8 to 60.0 percent after 16
steps and 60.5 after 32. The gain therefore comes from the self-study
signal and not from compression: \methodpp{} followed by self-study is
level with the uncompressed cache under the same training, at $1/53$ of
its size. The signal helps because the context is long. The uncompressed
model answers the same questions at 69.0 percent with one patient's
record in context and at 52.0 with all ten
(Table~\ref{tab:e2e-length}), and the self-study conversations were
generated from short parts of the context. The other starts of the same
size begin near the accuracy without context, 32.8 percent, and stay
below the untrained uncompressed cache after 64 steps: Ada(KVzip)
reaches 50.2 percent and the cartridge 36.2. A cartridge whose rows are
first trained for 100 steps with our per-layer objective on the
self-study prompts starts at 38.8 and reaches 42.0. A full run of the
cartridge with its authors' code, 2,048 steps (about 1.5 epochs, 137 minutes on one H100), reaches
46.3 percent on the same 200 questions (400 answers) in a separate run, in which the
uncompressed cache scores 53.0; a second epoch does not raise it (45.0
percent after 2,694 steps; the table below lists the whole run).

\begin{table}[H]
\centering\small
\begin{tabular}{lcccccccc}
\toprule
Steps & 64 & 128 & 256 & 512 & 1,024 & 1,344 & 2,048 & 2,694 \\
\midrule
Accuracy (\%) & 33.5 & 32.0 & 34.0 & 38.5 & 40.5 & 45.5 & 46.3 & 45.0 \\
Training time (minutes) & 4 & 9 & 17 & 34 & 68 & 90 & 137 & 191 \\
\bottomrule
\end{tabular}
\caption*{A separate full run of the cartridge with its authors' code, on the same context at $53\times$: accuracy (\%) on the same 200 LongHealth questions (400 answers) and training time on one H100; one epoch is 1,347 steps. The uncompressed cache scores 53.0 in this run. The cartridge of Table~\ref{tab:e2e-steps} is a different training run (36.2 percent after 64 steps, against 33.5 here).}
\end{table}

\begin{table}[H]
\centering\small
\begin{tabular}{lccccc}
\toprule
Starting cache & 0 steps & 8 & 16 & 32 & 64 \\
\midrule
\methodpp{} & 54.8 & 53.2 & 60.0 & 62.5 & 62.2 \\
\methodpp{} without refinement & 53.0 & 53.2 & 58.0 & 63.0 & 60.8 \\
Uncompressed cache (11.6 GiB) & 51.8 & 56.0 & 60.0 & 60.5 & 56.8 \\
Ada(KVzip) & 33.2 & 35.5 & 40.0 & 48.2 & 50.2 \\
Cartridge + per-layer stage & 38.8 & 31.8 & 33.8 & 38.5 & 42.0 \\
Cartridge & 34.0 & 37.0 & 34.2 & 35.0 & 36.2 \\
\midrule
Uncompressed cache, smaller step & 51.8 & 57.0 & 58.0 & 56.5 & 57.8 \\
\bottomrule
\end{tabular}
\caption{Llama-3.2-3B at $53\times$ on the 110K-token context: accuracy (\%) on the LongHealth questions (400 answers per cell: 200 questions, two option orders) after 0 to 64 self-study steps from each starting cache. Every compressed start is 224~MiB. The uncompressed cache is trained with all of its rows; ``smaller step'' trains it with the relative step of the latent caches ($3\times10^{-3}$) in place of the Adam rate of the Cartridges recipe ($2\times10^{-2}$). The 95\% interval of a cell is about 7 points.}
\label{tab:e2e-steps}
\end{table}

\begin{table}[H]
\centering\small
\begin{tabular}{cccc}
\toprule
Patients in context & Context tokens (about) & Accuracy (\%) & Correct / answers \\
\midrule
1 & 11,000 & 69.0 & 276 / 400 \\
2 & 22,000 & 67.8 & 271 / 400 \\
5 & 55,000 & 58.2 & 233 / 400 \\
10 & 110,000 & 52.0 & 208 / 400 \\
\bottomrule
\end{tabular}
\caption{The uncompressed Llama-3.2-3B on the 200 LongHealth questions of patients 1--10, each asked with 1, 2, 5, or 10 patient records in context, the question's own patient among them (two option orders). The cell with ten records is a separate run from Table~\ref{tab:e2e-steps}, which scores 51.8.}
\label{tab:e2e-length}
\end{table}

\subsection{Abstention on unanswerable questions}
\label{app:unanswerable}

A quarter of the extended questions ask for something the records do
not contain, and the right answer is the fifth option. We leave them
out of the accuracies of the main text, because a cache that has lost
the context abstains on everything. Tables~\ref{tab:unanswerable} and~\ref{tab:unanswerable-large} separate
the two kinds of abstention on the four models, without any end-to-end
training. \methodpp{} abstains as the uncompressed cache does: on
Qwen3-4B at $20\times$ it gives the fifth option on 88.5
percent of the unanswerable questions and on 16.3 percent of
the answerable ones, against 87.0 and 15.3 for the
uncompressed cache. The other methods abstain more often when the
information is present, where abstaining means the answer was lost in
compression (47.5 percent of the answerable questions for
Attention Matching at $50\times$, against 18.8 for
\methodpp{}). The cache without refinement departs from the
uncompressed cache in two cases at $50\times$: GLM-4.7-Flash,
where it abstains on 46 percent of the answerable
questions (2 after the 8 steps, 1 uncompressed), and GPT-OSS-120B
(44 percent, 37 after the steps, 29 uncompressed).

Self-study changes this picture for every cache
(Table~\ref{tab:unanswerable-e2e}). On Llama-3.2-3B at $53\times$, the
uncompressed cache and \methodpp{}, with or without refinement, give the fifth option on
62 percent of the unanswerable questions before self-study. After 64
steps the share is 38 percent for the uncompressed cache and 28
for \methodpp{} (32 without refinement), and the cartridge falls from 92 to 8. Accuracy on the
extended questions after 64 steps is at or below its untrained value for
every start except Ada(KVzip), the uncompressed cache included. Training
on generated conversations makes a cache more willing to answer
questions that the records do not support, whether or not it is
compressed. The uncompressed cache trained with a smaller step keeps its
abstention (56 percent) and gains less on the original questions (at
most 58.0 percent, against 60.5).

\begin{table}[H]
\centering\footnotesize
\setlength{\tabcolsep}{3pt}
\begin{tabular}{lcccccc}
\toprule
 & \multicolumn{2}{c}{$10\times$} & \multicolumn{2}{c}{$20\times$} & \multicolumn{2}{c}{$50\times$} \\
\cmidrule(lr){2-3}\cmidrule(lr){4-5}\cmidrule(lr){6-7}
Method & absent & present & absent & present & absent & present \\
\midrule
\multicolumn{7}{l}{\emph{Qwen3-4B}} \\
\midrule
Uncompressed cache & 87.0 & 15.3 &  &  &  &  \\
\methodpp{} without refinement & 87.0 & 15.2 & 89.5 & 15.8 & 91.0 & 18.2 \\
\methodpp{} & 87.0 & 16.0 & 88.5 & 16.3 & 88.5 & 18.8 \\
\method{} without refinement & 89.0 & 22.3 & 91.0 & 26.5 & 92.0 & 34.3 \\
\addlinespace[2pt]
KVzip & 86.5 & 32.2 & 84.0 & 52.2 & 100.0 & 95.0 \\
Ada(KVzip) & 94.0 & 40.2 & 97.0 & 76.0 & 99.0 & 91.0 \\
KIVI-2 & 86.0$^{\S}$ & 18.0$^{\S}$ & -- & -- & -- & -- \\
Attn.\ Matching, fast & 83.5 & 21.8 & 84.5 & 21.7 & 94.0 & 47.5 \\
Attn.\ Matching, self-study & 85.0 & 21.7 & 87.0 & 20.0 & 87.5 & 36.3 \\
KV-Surgeon, fast & 90.5 & 22.0 & 89.5 & 27.7 & 86.0 & 30.0 \\
KV-Surgeon, self-study & 89.0 & 21.0 & 83.0 & 21.8 & 87.0 & 28.3 \\
RestoreKV & 83.5 & 25.5 & 73.0 & 32.7 & 79.5 & 53.5 \\
KVzip + KIVI-2 & 83.5 & 17.2 & 90.0 & 24.8 & 88.0 & 32.8 \\
Ada(KVzip) + KIVI-2 & 85.5 & 17.3 & 83.0 & 25.0 & 93.5 & 40.2 \\
\midrule
\multicolumn{7}{l}{\emph{Llama-3.1-8B}} \\
\midrule
Uncompressed cache & 70.5 & 6.8 &  &  &  &  \\
\methodpp{} without refinement & 68.0 & 7.3 & 69.0 & 7.7 & 71.5 & 9.2 \\
\methodpp{} & 68.0 & 7.3 & 70.5 & 7.7 & 70.5 & 7.3 \\
\method{} without refinement & 72.5 & 9.2 & 72.0 & 10.8 & 71.5 & 12.8 \\
\addlinespace[2pt]
KVzip & 92.0 & 42.2 & 94.5 & 62.7 & 99.0 & 83.0 \\
Ada(KVzip) & 84.0 & 22.0 & 91.0 & 38.8 & 97.5 & 66.7 \\
KIVI-2 & 67.0$^{\S}$ & 9.3$^{\S}$ & -- & -- & -- & -- \\
Attn.\ Matching, fast & 67.5 & 8.8 & 59.5 & 8.8 & 66.5 & 13.5 \\
Attn.\ Matching, self-study & 68.0 & 8.3 & 66.5 & 9.2 & 73.0 & 14.3 \\
KV-Surgeon, fast & 65.0 & 8.0 & 70.0 & 9.0 & 80.5 & 18.7 \\
KV-Surgeon, self-study & 68.5 & 7.2 & 74.5 & 10.2 & 78.5 & 18.8 \\
RestoreKV & 75.0 & 14.0 & 77.5 & 20.7 & 84.0 & 44.2 \\
KVzip + KIVI-2 & 68.0 & 10.2 & 82.5 & 15.8 & 88.5 & 48.2 \\
Ada(KVzip) + KIVI-2 & 63.0 & 8.3 & 70.0 & 10.5 & 78.0 & 22.3 \\
\bottomrule
\end{tabular}
\caption{Answers with the option ``The records do not contain enough information to answer this question'' on the extended LongHealth questions, in percent of the answers, Qwen3-4B and Llama-3.1-8B. Absent: on the unanswerable questions (200 answers per cell), where this option is the right answer. Present: on the answerable questions (600 answers per cell: near miss, cross-patient and timeline), where it is wrong, so lower is better. Answers are pooled over 4 contexts and 2 option orders. The uncompressed cache has no ratio: its numbers are in the $10\times$ columns. \methodpp{} is the cache after the 8 gradient steps; the rows without refinement are the caches before them. $^{\S}$ $5.3\times$. --: not run at this ratio. The evictors that score tokens by attention, and Palu, are left out.}
\label{tab:unanswerable}
\end{table}

\begin{table}[H]
\centering\footnotesize
\setlength{\tabcolsep}{3pt}
\begin{tabular}{lcccccc}
\toprule
 & \multicolumn{2}{c}{$10\times$} & \multicolumn{2}{c}{$20\times$} & \multicolumn{2}{c}{$50\times$} \\
\cmidrule(lr){2-3}\cmidrule(lr){4-5}\cmidrule(lr){6-7}
Method & absent & present & absent & present & absent & present \\
\midrule
\multicolumn{7}{l}{\emph{GPT-OSS-120B}} \\
\midrule
Uncompressed cache & 93.5 & 28.8 &  &  &  &  \\
\methodpp{} without refinement & 94.5 & 28.5 & 96.0 & 30.8 & 97.5 & 44.0 \\
\methodpp{} & 93.0 & 28.3 & 96.5 & 29.8 & 97.0 & 36.5 \\
\method{} without refinement & 89.0 & 28.0 & 90.0 & 33.0 & 92.0 & 43.5 \\
\addlinespace[2pt]
KVzip & 97.0 & 73.8 & 98.5 & 85.8 & 99.0 & 92.7 \\
Ada(KVzip) & 94.0 & 51.5 & 94.0 & 82.3 & 98.0 & 93.2 \\
KIVI-2 & 98.0$^{\S}$ & 44.3$^{\S}$ & -- & -- & -- & -- \\
KVzip + KIVI-2 & 98.0 & 50.7 & 99.0 & 52.2 & 99.0 & 81.3 \\
Ada(KVzip) + KIVI-2 & 96.0 & 43.0 & 98.0 & 54.8 & 96.5 & 77.5 \\
\midrule
\multicolumn{7}{l}{\emph{GLM-4.7-Flash}} \\
\midrule
Uncompressed cache & 56.0 & 1.0 &  &  &  &  \\
\methodpp{} without refinement & 58.5 & 0.5 & 61.5 & 2.3 & 96.0 & 46.3 \\
\methodpp{} & 56.0 & 0.7 & 57.5 & 0.5 & 54.5 & 2.5 \\
\method{} without refinement & 65.5 & 4.7 & 71.5 & 11.5 & 85.5 & 30.5 \\
\addlinespace[2pt]
KVzip & 76.5 & 59.2 & 90.5 & 81.2 & 96.0 & 87.2 \\
Ada(KVzip) & 83.5 & 27.2 & 86.0 & 57.2 & 84.0 & 69.7 \\
KIVI-2 & 54.5$^{\S}$ & 1.2$^{\S}$ & -- & -- & -- & -- \\
KVzip + KIVI-2 & 53.0 & 2.8 & 63.5 & 7.0 & 70.0 & 52.3 \\
Ada(KVzip) + KIVI-2 & 49.0 & 1.5 & 67.0 & 6.7 & 76.5 & 25.7 \\
\bottomrule
\end{tabular}
\caption{Answers with the option ``The records do not contain enough information to answer this question'' on the extended LongHealth questions, in percent of the answers, GPT-OSS-120B and GLM-4.7-Flash. Absent: on the unanswerable questions (200 answers per cell), where this option is the right answer. Present: on the answerable questions (600 answers per cell: near miss, cross-patient and timeline), where it is wrong, so lower is better. Answers are pooled over 4 contexts and 2 option orders. The uncompressed cache has no ratio: its numbers are in the $10\times$ columns. \methodpp{} is the cache after the 8 gradient steps; the rows without refinement are the caches before them. $^{\S}$ $5.3\times$. --: not run at this ratio. The evictors that score tokens by attention are left out.}
\label{tab:unanswerable-large}
\end{table}

\begin{table}[H]
\centering\small
\setlength{\tabcolsep}{4pt}
\begin{tabular}{lcccccc}
\toprule
 & \multicolumn{2}{c}{Abstains} & \multicolumn{2}{c}{Extended} & \multicolumn{2}{c}{Held-out loss} \\
\cmidrule(lr){2-3}\cmidrule(lr){4-5}\cmidrule(lr){6-7}
Starting cache & 0 steps & 64 & 0 steps & 64 & 0 steps & 64 \\
\midrule
\methodpp{} & 62 & 28 & 36.8 & 33.0 & 0.186 & 0.129 \\
\methodpp{} without refinement & 62 & 32 & 37.8 & 33.8 & 0.188 & 0.129 \\
Uncompressed cache (11.6 GiB) & 62 & 38 & 38.5 & 32.8 & 0.182 & 0.129 \\
Ada(KVzip) & 98 & 50 & 31.2 & 31.8 & 0.415 & 0.159 \\
Cartridge + per-layer stage & 68 & 14 & 31.0 & 22.8 & 0.350 & 0.186 \\
Cartridge & 92 & 8 & 31.2 & 20.0 & 0.447 & 0.220 \\
\midrule
Uncompressed cache, smaller step & 62 & 56 & 38.5 & 39.0 & 0.182 & 0.139 \\
\bottomrule
\end{tabular}
\caption{Llama-3.2-3B at $53\times$, before and after 64 self-study steps from each starting cache. Abstains: the share (\%) of the unanswerable extended questions answered with ``the records do not contain enough information'', the right answer there. (50 questions, one
    option order). Extended: accuracy (\%) on all extended questions, the unanswerable ones included (400 answers). Held-out loss: the self-study loss on conversations no run trains on.}
\label{tab:unanswerable-e2e}
\end{table}

\section{Additional benchmarks and architectures}
\label{sec:additional}

We evaluate one more model, Gemma-4-31B \citep{gemmateam2026gemma4}, chosen
because its attention is strongly cache-aware: five of every six layers
attend only to a window of the last 1,024 tokens.
Appendix~\ref{app:models} describes how we adapt \method{} and the
baselines to it. One adaptation matters for the accounting. In its
global layers the key and the value of a token come from a single
projection: the value is the projection normalized, and the key is the
same vector scaled per channel and rotated by RoPE. The key is therefore
determined by the value and the token's position, so one vector per head
and token suffices, where the reference implementation caches two. This
factor of two comes from the architecture, not from compression, and we
credit it to no method: the uncompressed size counts one vector per
head, the baselines store only the values and rebuild the keys when
serving, and \method{} compresses the stored keys and values jointly in
its shared basis.
We evaluate on MTOB \citep{tanzer2024mtob}, which asks for translations
between English and Kalamang, a language with almost no web presence,
using a grammar book given in context; we use both the medium book,
about 46K tokens, and the long one, about 100K tokens, and score 100
test sentences by chrF \citep{popovic2015chrf}. Every layer is
compressed, the 10 global layers and the windows of the 50 local layers
as two allocation problems at the same ratio, and the gradient steps are
16 at a learning rate of $3\times10^{-4}$.

\myparagraph{Accuracy.} Table~\ref{tab:gemma} lists the results. With
the medium book, \methodpp{} is level with the uncompressed cache at
$10\times$ and $20\times$ (49.1 and 48.95 against 48.7) and
5.7 points below it at $50\times$ (43.0). With the long
book it is 0.8 points below at $10\times$ (41.8 against
42.55), 3.2 below at $20\times$ (39.3), and 8.1
below at $50\times$ (34.4). The gradient steps add 5.9 and
4.9 points at $50\times$ and 2.1 at $20\times$ with the medium book;
elsewhere the cache without refinement is within 0.2 points. The best
eviction baseline is 9 to 19 points below the
uncompressed cache already at $10\times$, and at $20\times$ it keeps
about half of the uncompressed score.

\begin{table}[H]
\centering\small
\setlength{\tabcolsep}{5pt}
\begin{tabular}{lcccccc}
\toprule
 & \multicolumn{3}{c}{MTOB, 46K tokens} & \multicolumn{3}{c}{MTOB, 100K tokens} \\
\cmidrule(lr){2-4}\cmidrule(lr){5-7}
 & $10\times$ & $20\times$ & $50\times$ & $10\times$ & $20\times$ & $50\times$ \\
\midrule
Uncompressed cache & \multicolumn{3}{c}{48.7} & \multicolumn{3}{c}{42.55} \\
No context & \multicolumn{3}{c}{11.0} & \multicolumn{3}{c}{11.0} \\
\midrule
SnapKV & 28.2 & 21.2 & 18.1 & 33.1 & 24.1 & 19.3 \\
KVzip & 29.6 & 21.5 & 15.0 & 28.8 & 20.6 & 15.2 \\
Ada(KVzip) & 28.7 & 21.4 & -- & 29.9 & 23.1 & -- \\
\methodpp{} without refinement & 49.0 & 46.9 & 37.1 & \textbf{41.8} & \textbf{39.5} & 29.5 \\
\methodpp{} & \textbf{49.1} & \textbf{48.95} & \textbf{43.0} & 41.8 & 39.3 & \textbf{34.4} \\
\bottomrule
\end{tabular}
\caption{Gemma-4-31B on MTOB with every layer compressed, local windows included: chrF on 100 test sentences with the medium grammar book (about 46K tokens) or the long one (about 100K tokens) in context. The baselines are byte-matched, each evicting the local windows at the same ratio. \methodpp{}: after 16 gradient steps at a learning rate of $3\times10^{-4}$; without refinement: before them. Best compressed cache per column in bold; -- marks a cell that does not exist (Ada(KVzip) pins more rows per head than a window keeps at $50\times$). \method{} was not run on this model. One run per cell.}
\label{tab:gemma}
\end{table}

\section{Compression time and memory}
\label{app:timing}

\myparagraph{Time against the baselines.}
Table~\ref{tab:timing} gives the wall-clock time to compress one context
of 16K to 128K tokens at $20\times$ on one H200, with the prefill
excluded. \methodpp{} takes 26 to 63 seconds at 16K
tokens and 503 to 1{,}000 at 128K, of which its 8 gradient
steps take 6 to 17 and 147 to
472 seconds. The time grows faster than the context, by a
factor of 2.7 to 3.3 from 64K to 128K, because
every reference query reads every token. On Qwen3-4B and Llama-3.1-8B,
where the fitted baselines ran in their authors' code, \methodpp{} without refinement takes
about the time of Attention Matching and KV-Surgeon fitted to
repeat-context queries; with its steps it takes 9 to 40 percent more than they do at 64K tokens, and less than their self-study versions.
Eviction by attention scores is faster: KVzip needs one more read of the
context, and SnapKV a few seconds. Our full run of a cartridge on Llama-3.2-3B takes 137 minutes on one H100 (Appendix~\ref{app:e2e}); its authors report that training one that matches the uncompressed cache takes about 30 minutes on a node of eight H100 GPUs for Llama-8B, about 4 GPU-hours \citep{eyuboglu2025cartridges}.
For reference, the prefill of the same 64K-token context takes 12.8, 11.5, 4.4, and 23.3 seconds on Qwen3-4B, Llama-3.1-8B, GPT-OSS-120B, and GLM-4.7-Flash.

\begin{table}[!htbp]
\centering\small
\setlength{\tabcolsep}{4.5pt}
\begin{tabular}{lrrrrrrrr}
\toprule
 & \multicolumn{4}{c}{Qwen3-4B} & \multicolumn{4}{c}{Llama-3.1-8B} \\
\cmidrule(lr){2-5}\cmidrule(lr){6-9}
Method & 16K & 32K & 64K & 128K & 16K & 32K & 64K & 128K \\
\midrule
\methodpp{} & 58 & 147 & 347 & 1000 & 63 & 131 & 356 & 960 \\
\methodpp{} without refinement & 47 & 109 & 255 & 698 & 52 & 105 & 277 & 698 \\
\method{} without refinement & 45 & 117 & 247 & 576 & 46 & 102 & 213 & 551 \\
\addlinespace
SnapKV & 1 & 2 & 2 & 3 & 1 & 2 & 2 & 3 \\
KVzip & 13 & 30 & 62 & 120 & 11 & 22 & 45 & 112 \\
Ada(KVzip) & 20 & 52 & 141 & 467 & 17 & 46 & 131 & 417 \\
Ada(KVzip) + KIVI-2 & 23 & 77 & 176 & 538 & 21 & 61 & 160 & 474 \\
KIVI-2 ($5.3\times$) & 11 & 33 & 52 & 123 & 10 & 24 & 48 & 105 \\
\addlinespace
Attention Matching, fast & 66 & 148 & 300 & 602 & 58 & 128 & 255 & 530 \\
KV-Surgeon, fast & 70 & 156 & 318 & 671 & 65 & 144 & 300 & 650 \\
Attention Matching, self-study & 112 & 234 & 474$^{\dagger}$ & 971 & 100 & 188 & 396$^{\dagger}$ & 750 \\
KV-Surgeon, self-study & 147 & 303 & 634$^{\dagger}$ & 1272 & 119 & 270 & 575$^{\dagger}$ & 1089 \\
\midrule
 & \multicolumn{4}{c}{GPT-OSS-120B} & \multicolumn{4}{c}{GLM-4.7-Flash} \\
\cmidrule(lr){2-5}\cmidrule(lr){6-9}
Method & 16K & 32K & 64K & 128K & 16K & 32K & 64K & 128K \\
\midrule
\methodpp{} & 26 & 58 & 153 & 503 & 48 & 116 & 313 & 972 \\
\methodpp{} without refinement & 20 & 43 & 109 & 356 & 31 & 68 & 175 & 500 \\
\method{} without refinement & 19 & 36 & 87 & 244 & 23 & 47 & 84 & 212 \\
\addlinespace
SnapKV & 1 & 1 & 1 & 2 & 3 & 3 & 4 & 5 \\
KVzip & 7 & 12 & 28 & 73 & 14 & 34 & 82 & 238 \\
Ada(KVzip) & 14 & 35 & 116 & 403 & 21 & 51 & 169 & 562 \\
Ada(KVzip) + KIVI-2 & 14 & 39 & 120 & 418 & 19 & 51 & 188 & 575 \\
KIVI-2 ($5.3\times$) & 3 & 4 & 14 & 30 & 5 & 16 & 25 & 27 \\
\bottomrule
\end{tabular}
\caption{Seconds to compress one context of 16K to 128K tokens at $20\times$ on one H200; the prefill is excluded. \methodpp{} is \methodpp{} without refinement plus the 8 gradient steps, each the mean of two runs on different machines; every other cell is one run. Attention Matching and KV-Surgeon ran in their authors' code, on Qwen3-4B and Llama-3.1-8B only: \emph{fast} is fitted to repeat-context queries and \emph{self-study} to generated conversations, whose generation is included. $^{\dagger}$: measured in an earlier batch on the same context.}
\label{tab:timing}
\end{table}

\myparagraph{Where the time goes.}
Table~\ref{tab:timing-stages} splits the time of \methodpp{} into the
stages of Appendix~\ref{apx:algorithmAppendix}. At 64K tokens no stage
dominates: the curvature takes 21 to 33 percent of the time before the
gradient steps, the repeat read 9 to 36, and the price search 8 to 12.
Per-layer work, which can run in parallel across layers, is 38 to 70
percent of the time before the gradient steps and 76 to 97 percent of
the steps; these runs process one layer at a time on one GPU.

\begin{table}[!htbp]
\centering\footnotesize
\setlength{\tabcolsep}{4pt}
\begin{tabular}{llrrrrrrrrrr}
\toprule
Model & Length & Read & Backward & Basis & Sens. & Alloc. & Codeb. & Refits & Other & Total & Steps \\
\midrule
Qwen3-4B & 16K & 3 & 5 & 3 & 3 & 10 & 2 & 7 & 12 & 45 & 10 \\
 & 32K & 9 & 12 & 3 & 9 & 19 & 3 & 16 & 29 & 100 & 35 \\
 & 64K & 23 & 38 & 3 & 25 & 36 & 5 & 49 & 73 & 253 & 90 \\
 & 128K & 58 & 134 & 5 & 77 & 79 & 14 & 181 & 116 & 664 & 292 \\
\midrule
Llama-3.1-8B & 16K & 5 & 6 & 2 & 4 & 12 & 2 & 8 & 15 & 55 & 12 \\
 & 32K & 14 & 13 & 3 & 8 & 20 & 3 & 18 & 29 & 107 & 26 \\
 & 64K & 44 & 36 & 3 & 31 & 36 & 9 & 66 & 78 & 304 & 80 \\
 & 128K & 78 & 123 & 4 & 80 & 86 & 21 & 191 & 154 & 738 & 263 \\
\midrule
GPT-OSS-120B & 16K & 3 & 2 & 0 & 1 & 4 & 1 & 4 & 4 & 19 & 6 \\
 & 32K & 9 & 5 & 1 & 2 & 6 & 1 & 11 & 7 & 41 & 16 \\
 & 64K & 17 & 18 & 1 & 5 & 11 & 2 & 40 & 14 & 108 & 46 \\
 & 128K & 61 & 65 & 1 & 13 & 19 & 5 & 159 & 30 & 352 & 150 \\
\midrule
GLM-4.7-Flash & 16K & 6 & 4 & 1 & 1 & 9 & 3 & 0 & 6 & 30 & 19 \\
 & 32K & 19 & 14 & 1 & 3 & 11 & 3 & 1 & 12 & 64 & 53 \\
 & 64K & 59 & 48 & 1 & 8 & 21 & 5 & 1 & 24 & 167 & 142 \\
 & 128K & 190 & 179 & 1 & 18 & 41 & 8 & 3 & 46 & 486 & 486 \\
\bottomrule
\end{tabular}
\caption{Seconds of each stage of \methodpp{} at $20\times$ on one H200, one layer at a time (one run, with a clock on every layer). Read: the repeat read of the context that records the reference queries. Backward: the backward pass through each layer's attention. Basis: the metric and the SVD. Sens.: the sensitivities. Alloc.: the codebook-error tables and the price search. Codeb.: the final codebooks. Refits: of the rows and of the values (these runs have no value refit on GLM-4.7-Flash). Other: moving rows between host and device, packing the file, and the reconstruction errors of the report. Total: the compression before the gradient steps. Steps: the 8 gradient steps.}
\label{tab:timing-stages}
\end{table}

\myparagraph{Size and memory.}
Table~\ref{tab:timing-memory} gives the size and the working memory of
\methodpp{}. The compressed file is within 0.4 percent of
$B_{\mathrm{full}}/20$ in every cell; the projections are 27 to 46
percent of it at 16K tokens and 6 to 17 percent at 128K. The working
memory follows the cache and not the model: on Qwen3-4B, whose weights
take 7.5~GiB, compression adds 6~GiB of GPU memory at 16K tokens and
60~GiB at 128K, and the gradient steps add 2.6 and 21~GiB. The two
largest stages at 128K are the curvature (100~GiB), which keeps the
gradients of the backward pass for the sensitivities, and the build
(105~GiB). Computing the gradients a second time instead of keeping
them halves the memory of the curvature stage and lengthens it (12.6
against 24.9~GiB and 79 against 70 seconds on a 60K-token context,
Table~\ref{tab:probes}), and the build does so by itself when they do
not fit on the device. Table~\ref{tab:timing-baselines} gives the
memory of the baselines at 128K tokens.

\begin{table}[!htbp]
\centering\footnotesize
\setlength{\tabcolsep}{3pt}
\begin{tabular}{llrrrrrrrrrrr}
\toprule
 & & & \multicolumn{5}{c}{File (MiB)} & \multicolumn{2}{c}{Added (GiB)} & \multicolumn{2}{c}{Peak (GiB)} & \\
\cmidrule(lr){4-8}\cmidrule(lr){9-10}\cmidrule(lr){11-12}
Model & Length & Tokens & Total & Codes & Proj. & Exact & Other & Compr. & Steps & Curv. & Build & Host \\
\midrule
Qwen3-4B & 16K & 15,914 & 112 & 61 & 48 & 3 & 1.3 & 6.1 & 2.6 & 12 & 18 & 46 \\
 & 32K & 32,801 & 231 & 155 & 68 & 5 & 2.0 & 14.4 & 5.1 & 18 & 31 & 79 \\
 & 64K & 65,809 & 463 & 356 & 94 & 10 & 3.2 & 30.4 & 10.5 & 38 & 56 & 148 \\
 & 128K & 131,782 & 927 & 778 & 128 & 15 & 5.7 & 60.4 & 20.9 & 100 & 105 & 285 \\
\midrule
Llama-3.1-8B & 16K & 15,844 & 99 & 50 & 46 & 2 & 1.1 & 5.4 & 2.9 & 19 & 25 & 47 \\
 & 32K & 32,631 & 204 & 129 & 68 & 5 & 1.6 & 12.7 & 5.8 & 25 & 36 & 83 \\
 & 64K & 65,401 & 409 & 301 & 97 & 7 & 2.9 & 27.5 & 11.9 & 43 & 58 & 156 \\
 & 128K & 130,940 & 818 & 654 & 138 & 21 & 5.0 & 57.0 & 25.3 & 104 & 102 & 301 \\
\midrule
GPT-OSS-120B & 16K & 15,492 & 28 & 13 & 8 & 1 & 4.9 & 0.0 & 2.4 & 63 & 64 & 67 \\
 & 32K & 31,904 & 56 & 37 & 12 & 2 & 5.1 & 0.0 & 4.8 & 66 & 67 & 67 \\
 & 64K & 63,966 & 113 & 87 & 18 & 2 & 5.7 & 2.0 & 10.9 & 74 & 74 & 67 \\
 & 128K & 128,035 & 225 & 193 & 22 & 3 & 6.7 & 28.3 & 19.9 & 102 & 87 & 104 \\
\midrule
GLM-4.7-Flash & 16K & 15,821 & 41 & 28 & 11 & 1 & 0.7 & 0.0 & 3.4 & 58 & 60 & 115 \\
 & 32K & 32,606 & 84 & 67 & 14 & 2 & 1.3 & 0.1 & 7.1 & 61 & 65 & 115 \\
 & 64K & 65,390 & 169 & 148 & 16 & 2 & 2.4 & 7.2 & 14.1 & 68 & 73 & 115 \\
 & 128K & 130,931 & 338 & 311 & 19 & 3 & 4.7 & 18.3 & 28.5 & 90 & 91 & 160 \\
\bottomrule
\end{tabular}
\caption{Size and working memory of \methodpp{} at $20\times$. File: the compressed cache on disk, in MiB, and its parts: the codes of the latents, the projections, the rows kept exact, and everything else (codebooks, the length and width maps, and for GPT-OSS-120B the local windows). Added: the GPU memory that compression and the gradient steps add over the prefilled model (GiB). Peak: the most GPU memory allocated during the curvature stage, where the gradients of the backward pass are kept, and during the build (allocation, codebooks, refits), in GiB with the model's weights included (7, 15, 61, 56 GiB for the four models). Host: peak memory of the process (GiB); the reference queries are kept on the host.}
\label{tab:timing-memory}
\end{table}

\begin{table}[!htbp]
\centering\scriptsize
\setlength{\tabcolsep}{2pt}
\begin{tabular}{lrrrrrrrrr}
\toprule
Model & \shortstack{KVzip} & \shortstack{Ada(KVzip)} & \shortstack{Ada(KVzip) \\ + KIVI-2} & \shortstack{KIVI-2 \\ ($5.3\times$)} & \shortstack{SnapKV} & \shortstack{KV-Surgeon \\ (fast)} & \shortstack{Attention \\ Matching \\ (fast)} & \shortstack{KV-Surgeon \\ (self-study)} & \shortstack{Attention \\ Matching \\ (self-study)} \\
\midrule
Qwen3-4B & 17.0 & 53.7 & 53.7 & 18.2 & 3.9 & 10.2 & 17.4 & 87.9 & 87.9 \\
Llama-3.1-8B & 15.7 & 56.1 & 56.1 & 16.0 & 4.1 & 13.5 & 17.8 & 76.5 & 83.2 \\
GPT-OSS-120B & 7.8 & 29.2 & 29.2 & 4.4 & 6.6 & -- & -- & -- & -- \\
GLM-4.7-Flash & 8.6 & 38.8 & 38.8 & 6.5 & 7.4 & -- & -- & -- & -- \\
\bottomrule
\end{tabular}
\caption{GPU memory that each baseline adds over the prefilled model at 128K tokens (GiB). Attention Matching and KV-Surgeon ran on Qwen3-4B and Llama-3.1-8B only.}
\label{tab:timing-baselines}
\end{table}

\section{Attention-output error, key-value reconstruction, and answers}
\label{app:attn-kv}

\method{} minimizes the error of each layer's attention output on the
reference queries (Eqn.~\ref{eq:apx-layer-loss}), not the reconstruction
error of the keys and values it stores. This appendix gives the evidence
that the first is the quantity to minimize, and states where it stops
being informative.

\myparagraph{Across caches.}
Over the 178 compressed caches of Appendix~\ref{app:attn-full} (four
models, three ratios, \method{}, \methodpp{}, and every baseline), the
attention-output error on the question tokens ranks the caches by their
loss of accuracy with a Spearman coefficient of 0.79, and 0.76 to 0.82
within a model (Figure~\ref{fig:attn-acc}). It is computed layer by
layer with the inputs of the uncompressed model, without a pass through
the whole model. The KL divergence of the first answer token, which does
need that pass, reaches 0.80 over all caches and 0.93 to 0.98 within a
model.

\myparagraph{A lower reconstruction error with worse answers.}
Table~\ref{tab:ladder} builds three caches of the same size that differ
in one step each, on Llama-3.2-3B with the 110K-token context of
Appendix~\ref{app:e2e}. The plain SVD has the lowest reconstruction
error of the keys and values and the highest attention-output error and
KL, and the lowest accuracy on the original questions. Taking the SVD in the curvature metric raises the
reconstruction error of the values by a factor of two to four, because
the metric gives up directions that the layer does not read, and lowers
the attention-output error by a factor of 5.8 at $20\times$ and
5.1 at $53\times$. The same holds on GPT-OSS-120B and Qwen3-4B:
in Table~\ref{tab:ablation} the plain SVD basis has 1.5 to
2.7 times the attention-output error of the full method and a
lower accuracy in every block before the gradient steps.

\begin{table}[!htbp]
\centering\footnotesize
\setlength{\tabcolsep}{2.5pt}
\begin{tabular}{llcccccc}
\toprule
Ratio & Cache & Key err. & Value err. & Attn. err. & KL & Original & Extended \\
\midrule
$20\times$ & Plain SVD & 0.27 & 0.31 & 0.0184 & 0.197 & 46.5 & 39.2 \\
$20\times$ & Curvature metric, sensitivities set to one & 0.27 & 0.93 & 0.0035 & 0.008 & 53.8 & 36.8 \\
$20\times$ & Curvature metric, sensitivities & 0.49 & 0.81 & 0.0032 & 0.007 & 53.0 & 37.8 \\
\midrule
$53\times$ & Plain SVD & 0.35 & 0.51 & 0.0557 & 0.752 & 34.0 & 35.0 \\
$53\times$ & Curvature metric, sensitivities set to one & 0.44 & 2.19 & 0.0191 & 0.058 & 51.0 & 38.0 \\
$53\times$ & Curvature metric, sensitivities & 0.59 & 1.21 & 0.0109 & 0.030 & 53.0 & 37.8 \\
\bottomrule
\end{tabular}
\caption{Llama-3.2-3B on the 110K-token context: caches of the same size that differ in one step each. Key and value err.: relative reconstruction error of the stored rows. Attn. err.: attention-output error on the question tokens. KL: first answer token, in nats. Accuracy (\%) on the original and the extended questions (400 answers each); the uncompressed cache scores 51.8 and 38.5. The last row of each block is \methodpp{} without refinement.}
\label{tab:ladder}
\end{table}

\begin{figure}[!htbp]
\centering
\includegraphics[width=\linewidth]{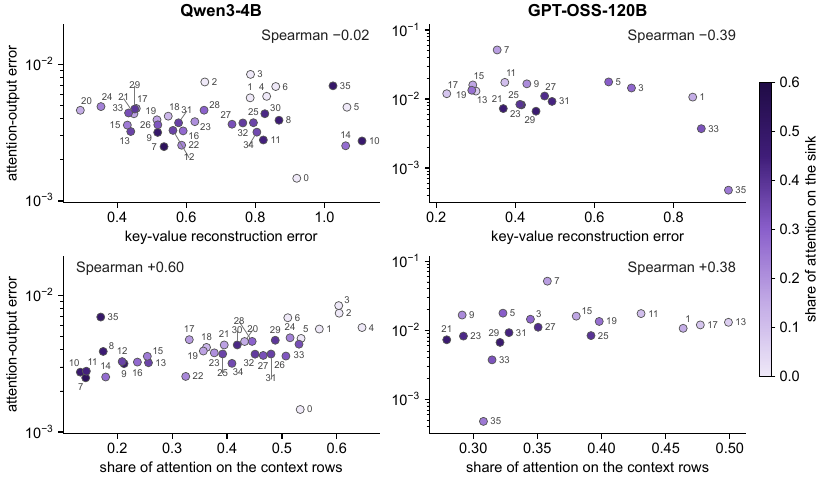}
\caption{One point per compressed layer of \methodpp{} without refinement at $20\times$ on
the context of patients 1--5, Qwen3-4B (left) and GPT-OSS-120B (right):
the attention-output error of the layer on the question tokens against
the mean reconstruction error of its keys and values (top) and against
the share of the question tokens' attention that lands on the compressed
rows (bottom). Colour: the share of that attention on the first token
(on GPT-OSS-120B, together with the model's learned sink). Numbers next
to the points are layer indices.}
\label{fig:layer-errors}
\end{figure}

\myparagraph{Across the layers of one cache.}
Within a cache, the layers with the largest reconstruction error are not
the layers with the largest attention-output error
(Table~\ref{tab:layer-spearman}, Figure~\ref{fig:layer-errors}): across
the layers of \methodpp{} without refinement, the rank correlation
between the two is negative in 10 of the 12 combinations of model and
ratio ($-$0.79 to $+$0.59). The attention-output error of a layer
follows instead the share of the questions' attention that lands on its
compressed rows ($+$0.37 to $+$0.60 in every measured case). On
Qwen3-4B at $20\times$, layer~10 has a larger reconstruction error than
layer~6 (0.65 and 1.57 against 0.59 and 1.13 for keys and values) and
less than half its attention-output error (0.27 against 0.69 percent):
its questions place 13 percent of their attention on the compressed rows
and 48 percent on the first token, which is stored exactly, against 51
and 0 percent in layer~6.

\myparagraph{Where the measure stops.}
The error on the question tokens averages over every position of the
prompt, most of which are template and question tokens. A cache fitted
to question prompts themselves reproduces those positions well: in
Appendix~\ref{app:objectives} the caches fitted to test questions have
the lowest attention-output error on held-out question prompts and not
the best answers. The measure ranks caches that were built without the
question prompts, which is every cache of this paper outside that
appendix.

\begin{table}[!htbp]
\centering\small
\begin{tabular}{lcccccc}
\toprule
Model & Ratio & Layers & Key error & Value error & Mean of both & \shortstack{Attention on\\compressed rows} \\
\midrule
Qwen3-4B & $10\times$ & 36 & $+$0.33 & $+$0.42 & $+$0.42 & $+$0.41 \\
Qwen3-4B & $20\times$ & 36 & $+$0.01 & $-$0.01 & $-$0.02 & $+$0.60 \\
Qwen3-4B & $50\times$ & 36 & $-$0.35 & $-$0.30 & $-$0.38 & $+$0.42 \\
\midrule
Llama-3.1-8B & $10\times$ & 32 & $-$0.62 & $-$0.52 & $-$0.55 & -- \\
Llama-3.1-8B & $20\times$ & 32 & $-$0.76 & $-$0.72 & $-$0.79 & -- \\
Llama-3.1-8B & $50\times$ & 32 & $-$0.80 & $-$0.42 & $-$0.65 & -- \\
\midrule
GPT-OSS-120B & $10\times$ & 18 & $-$0.07 & $-$0.14 & $-$0.15 & $+$0.37 \\
GPT-OSS-120B & $20\times$ & 18 & $-$0.28 & $-$0.41 & $-$0.39 & $+$0.38 \\
GPT-OSS-120B & $50\times$ & 18 & $-$0.65 & $-$0.73 & $-$0.75 & $+$0.44 \\
\midrule
GLM-4.7-Flash & $10\times$ & 47 & $+$0.52 & $+$0.64 & $+$0.59 & -- \\
GLM-4.7-Flash & $20\times$ & 47 & $-$0.19 & $+$0.00 & $-$0.12 & -- \\
GLM-4.7-Flash & $50\times$ & 47 & $-$0.65 & $-$0.50 & $-$0.60 & -- \\
\bottomrule
\end{tabular}
\caption{Spearman rank correlation, across the compressed layers of a \methodpp{} cache, between the attention-output error of a layer on the question tokens and: the reconstruction error of its keys, of its values, and their mean; and the share of the question tokens' attention that lands on the compressed rows (measured on two models). Context of patients 1--5.}
\label{tab:layer-spearman}
\end{table}

\section{Objectives and reference queries}
\label{app:objectives}

\method{} minimizes a per-layer objective on queries made from the
context alone. Here we compare that choice with the alternatives, on
Llama-3.2-3B and the 110K-token context of Appendix~\ref{app:e2e} at
$53\times$ (224~MiB). Every cache of Table~\ref{tab:objectives} is built
by the same procedure from one objective and one set of queries. The
objective is the per-layer attention-output error of \method{}, or the
KL divergence of the whole model's next-token distribution from that of
the uncompressed model. The queries are the repeat read of the context,
the prefill read, generated self-study prompts (110K or 1.1M tokens), or
the test questions themselves. For the last, the 400 questions are split
into two folds: a cache fitted to one fold is scored on the other, and
every other cache is scored on the same fold beside it.

\begin{table}[!htbp]
\centering\footnotesize
\setlength{\tabcolsep}{3pt}
\begin{tabular}{lcccccccc}
\toprule
 & \multicolumn{2}{c}{KL, answer} & \multicolumn{2}{c}{KL, question} & \multicolumn{2}{c}{Agreement} & \multicolumn{2}{c}{Accuracy} \\
\cmidrule(lr){2-3}\cmidrule(lr){4-5}\cmidrule(lr){6-7}\cmidrule(lr){8-9}
Objective and queries & B & A & B & A & B & A & B & A \\
\midrule
KL, test questions (other fold) & 0.143 & 0.118 & 0.045 & 0.041 & 80.5 & 79.8 & 47.5 & 44.5 \\
\quad after 64 steps & 0.124 & 0.102 & 0.038 & 0.035 & 83.0 & 80.0 & 46.5 & 45.5 \\
Per-layer, test questions (other fold) & 0.184 & 0.148 & 0.048 & 0.044 & 78.2 & 79.0 & 45.0 & 45.5 \\
\quad after 8 steps & 0.173 & 0.134 & 0.045 & 0.041 & 79.2 & 79.2 & 46.5 & 44.5 \\
\midrule
Per-layer, repeat read & 0.029 & 0.030 & 0.032 & 0.031 & 89.2 & 86.5 & 56.0 & 50.0 \\
\quad after 8 steps (\methodpp{}) & 0.022 & 0.021 & 0.023 & 0.023 & 89.8 & 89.8 & 60.0 & 49.5 \\
Per-layer, prefill read & 0.229 & 0.171 & 0.079 & 0.073 & 74.5 & 77.8 & 53.5 & 45.5 \\
\quad after 8 steps (\method{}) & 0.189 & 0.151 & 0.061 & 0.056 & 79.0 & 80.8 & 56.0 & 46.0 \\
Per-layer, self-study, 110K tokens & 0.124 & 0.139 & 0.046 & 0.044 & 79.5 & 78.0 & 50.0 & 46.0 \\
\quad after 8 steps & 0.106 & 0.127 & 0.040 & 0.037 & 85.8 & 81.5 & 52.5 & 43.0 \\
Per-layer, self-study, 1.1M tokens & 0.065 & 0.035 & 0.023 & 0.021 & 87.5 & 87.0 & 54.0 & 47.5 \\
\midrule
KL, repeat read & 0.105 & 0.103 & 0.093 & 0.096 & 82.0 & 82.0 & 53.0 & 43.5 \\
KL, prefill read & 0.169 & 0.161 & 0.091 & 0.090 & 74.5 & 79.0 & 50.0 & 44.0 \\
\quad after 64 steps & 0.145 & 0.146 & 0.074 & 0.074 & 77.5 & 80.5 & 53.5 & 44.5 \\
KL, self-study, 110K tokens & 0.103 & 0.119 & 0.057 & 0.058 & 80.8 & 77.2 & 54.5 & 44.0 \\
\quad after 64 steps & 0.087 & 0.113 & 0.047 & 0.047 & 83.5 & 81.2 & 55.5 & 45.5 \\
KL, self-study, 1.1M tokens & 0.043 & 0.042 & 0.042 & 0.040 & 87.0 & 88.2 & 59.0 & 46.5 \\
\quad after 64 steps & 0.034 & 0.036 & 0.031 & 0.029 & 88.5 & 89.0 & 60.5 & 47.0 \\
\midrule
Curvature metric, uniform sensitivities & 0.051 & 0.066 & 0.073 & 0.075 & 84.8 & 77.8 & 55.0 & 47.0 \\
Plain SVD & 0.684 & 0.821 & 0.670 & 0.702 & 54.5 & 44.2 & 41.0 & 27.0 \\
\bottomrule
\end{tabular}
\caption{Llama-3.2-3B, 110K-token context, $53\times$: caches built from one objective (the per-layer attention-output error, or the KL of the whole model's output) on one set of queries (self-study: generated prompts), each scored on the fold of questions it has not seen (columns B and A; a fold has 100 original and 100 extended questions, two option orders). KL: of the next-token distribution from the uncompressed model, at the first answer token and over the text of the question (nats). Agreement: share (\%) of answers equal to those of the uncompressed cache. Accuracy (\%) on the original questions; the uncompressed cache scores 58.0 on fold B and 45.5 on fold A. Indented rows: the same cache after its own gradient steps (8 per-layer steps, or 64 steps on the KL).}
\label{tab:objectives}
\end{table}

\myparagraph{A cache fitted to the test questions does not transfer.}
On questions it has not seen, \methodpp{} is closer to the uncompressed
model than the cache fitted to test questions with the whole-model KL,
each after its own gradient steps: its KL at the first answer token is
0.022 against 0.124 on one fold and 0.021 against 0.102 on the other,
and it agrees with 89.8 percent of the uncompressed answers on both
folds, against 83.0 and 80.0. On the questions it was fitted to, the
question-fitted cache reaches a KL of 0.007 and 94.4 percent agreement.

\myparagraph{The overfit is in the sensitivities.}
The sensitivities of the question-fitted cache place 95 percent of each
layer's mass on 3 percent of the context tokens, the ones its questions
read. Table~\ref{tab:transplants} moves one part of that cache at a time
into \methodpp{} without refinement, whose held-out KL is 0.029. With
the question-fitted sensitivities the KL rises to 0.133, the level of
the question-fitted cache itself (0.143). With the question-fitted
basis it is 0.043, and with the question-fitted split of the budget
across layers 0.019.

\begin{table}[!htbp]
\centering\footnotesize
\begin{tabular}{p{5.4cm}cccc}
\toprule
Cache & KL, answer & KL, question & Agreement & Accuracy \\
\midrule
\methodpp{} without refinement & 0.0292 & 0.0315 & 89.2 & 56.0 \\
\methodpp{} with the layer shares of the question-fitted cache & 0.0193 & 0.0292 & 91.5 & 57.5 \\
Basis of \methodpp{}, sensitivities of the question-fitted cache & 0.1329 & 0.0420 & 78.8 & 49.0 \\
Basis of the question-fitted cache, sensitivities of \methodpp{} & 0.0429 & 0.0455 & 88.5 & 55.5 \\
Question-fitted cache (whole-model KL) & 0.1431 & 0.0454 & 80.5 & 47.5 \\
\bottomrule
\end{tabular}
\caption{One part of the question-fitted cache moved into \methodpp{} without refinement (no cache of this table has gradient steps); the parts come from the cache fitted on fold A and every row is scored on fold B. Columns as in Table~\ref{tab:objectives}.}
\label{tab:transplants}
\end{table}

\myparagraph{The queries matter more than the objective.}
With the queries fixed, the two objectives land close to each other: on
110K tokens of self-study prompts the per-layer objective reaches a KL
of 0.124 and the whole-model KL 0.103, and on the prefill read 0.229 and
0.169. The amount of query data moves the result more. With 1.1M tokens
of self-study prompts the whole-model KL reaches 0.043 before its
gradient steps and 0.034 after them, against 0.029 and 0.022 for
\methodpp{}; that build generates the prompts and takes a backward pass
through the whole model for every sequence, about 1.3 GPU-hours against
seven minutes for \methodpp{} without refinement. The repeat read is the
one set of queries on which the objectives differ: the per-layer
objective builds its best cache from it (0.029), and the whole-model KL
does no better with it than with self-study prompts of the same length
(0.105 against 0.103). A model that reads again a text already in its
cache is nearly certain of every next token (median entropy 0.002 nats),
which leaves the KL almost no signal there.

\myparagraph{Where the bits go.}
Table~\ref{tab:objectives-bits} compares where each cache stores its
bits with the cache fitted to all 400 questions. The split across layers
follows the objective: every cache built from the whole-model KL is
within 0.07 to 0.12 of that cache in total variation, whatever its
queries, and every per-layer cache is at 0.15 to 0.24, including the one
fitted to the test questions. The choice of tokens follows the queries:
the per-layer cache fitted to the test questions ranks the tokens of a
layer like the reference cache (rank correlation 0.85; two fits of the
reference on different folds agree at 0.86), and \methodpp{} does not
(0.57). The question-fitted caches store 1.3 to 1.4 times an even share
of their bits on the spans that the questions cite as evidence, and
\methodpp{} stores an even share (1.00). \methodpp{} therefore does not
transfer by predicting which tokens the questions will need: the repeat
read asks about every token of the context once, and the budget follows
it. The queries do not explain the larger drop of Attention Matching
either: its version in Table~\ref{tab:main} is also fitted to
repeat-context queries (Appendix~\ref{app:baseline-protocol}), and
adding our refinement to its cache does not close the gap
(Appendix~\ref{app:baselines}).

\begin{table}[!htbp]
\centering\footnotesize
\begin{tabular}{lcccc}
\toprule
Objective and queries & \shortstack{Layer shares:\\distance} & \shortstack{Tokens:\\rank corr.} & \shortstack{Tokens:\\top 10\%} & \shortstack{Evidence\\spans} \\
\midrule
KL, test questions (one fold) & 0.02 & 0.91 & 0.82 & 1.32 \\
Per-layer, test questions (one fold) & 0.17 & 0.85 & 0.73 & 1.39 \\
\midrule
Per-layer, repeat read (\methodpp{}) & 0.24 & 0.57 & 0.39 & 1.00 \\
Per-layer, prefill read (\method{}) & 0.15 & 0.36 & 0.31 & 1.12 \\
Per-layer, self-study, 110K tokens & 0.19 & 0.66 & 0.47 & 1.13 \\
\midrule
KL, repeat read & 0.12 & 0.60 & 0.45 & 0.98 \\
KL, prefill read & 0.07 & 0.33 & 0.31 & 1.09 \\
KL, self-study, 110K tokens & 0.10 & 0.71 & 0.53 & 1.06 \\
KL, self-study, 1.1M tokens & 0.12 & 0.71 & 0.53 & 1.07 \\
\midrule
Plain SVD & 0.25 & 0.13 & 0.16 & 1.00 \\
\bottomrule
\end{tabular}
\caption{Where each cache of Table~\ref{tab:objectives} stores its bits, compared with the cache fitted to all 400 questions with the whole-model KL (the reference; it stores 1.31 times an even share of its bits on the evidence spans). Layer shares: total variation distance between the two splits of the stored bits across the 28 layers (0: the same split). Tokens: rank correlation of the bits each token receives, and overlap of the 10 percent of tokens that receive the most, inside a layer and averaged over layers. Evidence spans: share of the bits on the spans of the context that the extended questions cite as evidence (6K of the 109K tokens), divided by the share of an even spread. The gradient steps do not change where the bits are stored. Rows fitted to one fold show fold A; fold B is within 0.07 in every column.}
\label{tab:objectives-bits}
\end{table}

\myparagraph{Limits.}
These runs are one model, one context, and one seed. A fold has 100
original and 100 extended questions, and the 95 percent interval of an
accuracy cell is about 7 points, so the accuracy columns do not separate
neighbouring rows. Table~\ref{tab:objectives} reports the KL at the
first answer token and over the text of the question, and not over every
position of the prompt: there the header of the chat template, the same
for every question, holds most of the KL (0.40 for \methodpp{}, against
0.03 to 0.04 for the caches fitted to question prompts). For the same
reason the per-layer cache fitted to the test questions has the lowest
attention-output error on the held-out question prompts (0.003, against
0.009 to 0.010 for \methodpp{}) and not the best answers
(Appendix~\ref{app:attn-kv}).

\section{Serving kernel and kernel-aligned allocation}
\label{app:kernel}

This appendix describes the decode kernel of Section~\ref{sec:serving}:
the file a cache is stored in, the layout of the codes on the GPU, how a
decode step reads them, and the settings of the kernel and of the
kernel-aligned allocation. It then gives every measurement behind
Figure~\ref{fig:serving}, and the time that the read of the context adds
to a decode step.

\subsection{The kernel}

\myparagraph{The \texttt{.rapid} file.}
A compressed cache is one file, and the compression ratio is measured on
it (Appendix~\ref{apx:rapid-representation}). For each layer the file
stores: an index into the menu of prefix lengths for every token; a
width index for every coordinate; the grid of every coordinate, as two
fp16 endpoints, from which the offset $z_j$ and the step $\Delta_j$
follow; the codes; the projection $P_\ell$ in bf16; and the rows that
are kept exact, in bf16. The codes are stored one coordinate after
another. The tokens are sorted by decreasing prefix length, so the
tokens that keep coordinate $j$ are the first $n_j$ of the sorted order,
and the file holds their $n_j$ codes at $b_j$ bits each. An evicted
token stores nothing but its prefix index. The sorted order and the counts $n_j$ are not stored: they follow from the prefix lengths. On our contexts a file is 140 to 159~MB on GLM-4.7-Flash and 93
to 106~MB on GPT-OSS-120B, one twentieth of the 2.8 to 3.2~GB and 1.9 to
2.1~GB of uncompressed rows.

\myparagraph{The packed layout.}
The kernel reads the codes as \emph{byte rows}.
The sorted tokens of a context are cut into blocks of 64. A row holds
one byte for each token of a block, and the byte is shared by one 8-bit
code, by two 4-bit codes, or by two 3-bit codes and one 2-bit code.
These are the three ways of filling a byte that the kernel-aligned
allocation produces, so every code is unpacked with a constant shift and
mask. A block stores only the rows of the coordinates that its first
token keeps. A coordinate kept by $n$ tokens is therefore stored for $n$
rounded up to a whole block, which is the only padding: 0.1 percent of the codes on GLM-4.7-Flash. The byte rows therefore hold the codes of the file in a different order, with this padding, so they could equally be the stored format; the regrouping is done once per context and not at a decode step. The rows of all blocks and all contexts of a
layer are stored back to back, in one array per byte form, with a table
of every block's first row. Inside a row, the bytes are ordered so that
one operand of a tensor-core product covers 16 tokens. The tokens of one
prefix length of one context form a \emph{segment}; with prefix lengths
on multiples of 64 and the cap of 256, a layer has at most four segments
per context. Besides the rows, the GPU holds the step and the offset of
every coordinate, the projections, and the exact rows. On GPT-OSS-120B,
86 percent of the token rows are stored as codes, 0.75 percent are kept
exact, and the rest are evicted.

\myparagraph{A decode step.}
For each layer, the queries of all sequences of the batch are first
projected to the latent space, $\tilde q=P^{K}q$, with batched matrix products. The codes are then read in three stages that follow
Eqn.~\eqref{eq:serving-absorb}:
\begin{itemize}[leftmargin=*,itemsep=1pt,topsep=2pt]
\item \emph{Fold.} The projected queries are multiplied by the steps,
 $\tilde q_j\Delta_j$, and the offset term
 $\sum_{j\le r}\tilde q_j z_j$ is computed once for each segment.
\item \emph{Main kernel.} A program reads a range of blocks of one
 segment for one sequence. It loads the rows of a block in \emph{tiles}
 of 16 to 128 rows, with the asynchronous bulk copies of the GPU (TMA),
 directly in the layout that the tensor-core product reads. A code is
 unpacked in registers by one shift and one mask, following BitDecoding
 \citep{du2025bitdecoding}. The masked bits stay where they are and are
 read as an fp16 number, so there is no conversion and no lookup; the
 constant scale that this leaves is folded into the query. The tensor
 cores multiply the folded queries with the codes, which gives the
 scores of the 64 tokens of the block. An online softmax updates the
 running maximum and sum, and a second product accumulates the
 attention-weighted codes $\sum_t a_t n_{tj}$.
\item \emph{Merge.} The partial results of a sequence are combined by
 log-sum-exp, and the steps and the offsets are applied once per query
 and coordinate.
\end{itemize}
The output is then projected by $P^{V}$. The exact rows
of the context and the rows of the sequence itself (its prompt and the
tokens it has generated) are uncompressed: a second kernel attends over
them, and its result joins the same softmax by log-sum-exp.

\myparagraph{Implementation and use.}
The kernel is written in Gluon, the lower-level language of Triton,
which lets it load the packed bytes directly as tensor-core operands.
It is generated and compiled for each combination of row counts of the
three byte forms, in multiples of 16 rows, so its loops have no branch
on the width of a code. It needs the TMA of Hopper GPUs; all our timings are on an H100. The same kernel serves both models, and a small adapter per model does the projections around it. On
GLM-4.7-Flash the up-projection of the model is absorbed into $P_\ell$
(Appendix~\ref{app:models}) and the 20 heads are 20 query rows over the
shared latent. On GPT-OSS-120B each of the 64 query heads is projected
with the key columns of its KV head, so a sequence has 64 query rows
over the joint latent of the layer, and the local windows are read as
exact rows. To serve a batch, the caches of its sequences are loaded
into one structure per layer, the programs of every launch are planned
once, and the decode step is captured as a CUDA graph. Against fp32
attention over the same dequantized rows, the output of the kernel
differs by 0.3 to 0.8 percent in the layers we checked (GPT-OSS-120B),
and on both models the next token is the same as with a read that
dequantizes the cache. The kernel is a reference implementation: it is
not integrated into an inference engine, its settings were fixed before
these runs and not tuned on them, and the prefill of a prompt goes
through the same kernels without being optimized.

\myparagraph{Kernel-aligned allocation.}
The default allocation does not fit this layout: it uses 16-bit
coordinates, prefix lengths on multiples of 8, and widths whose counts
do not fill bytes. The kernel-aligned allocation changes the five
settings of Table~\ref{tab:kernel-settings} and nothing else. Prefix
lengths and widths are first solved as in
Appendix~\ref{apx:rapid-allocation}. Then, in each layer, the widths of
the coordinates stored for the same tokens are repaired so that they
fill whole bytes: an even number of 4-bit coordinates, and two 3-bit
coordinates for every 2-bit one. The repair is an exact dynamic program
on the cost of Eqn.~\eqref{eq:rapid-cost} plus $\lambda$ times the
bits, and the size charged is the size of the byte rows on the GPU. The
range of each uniform grid is clipped, with the clip chosen by a search
that minimizes the sensitivity-weighted error of the coordinate. The
refits and the 8 gradient steps run unchanged and do not alter the
layout.

\myparagraph{The cap.}
No token keeps more than 256 coordinates. Every stored coordinate is one
operand column of the two products, whatever its width, so the work of
the kernel follows the prefix lengths and not the bits; and up to 256
columns a program keeps its folded queries in registers, while beyond
that it reloads them from shared memory for every block. A token whose
capped prefix would lose more than its exact row costs keeps that row,
so the capped caches keep more exact rows: 0.75 against 0.13 percent of
the rows on GPT-OSS-120B. The tables below also report the kernel-aligned
cache without the cap.

\begin{table}[!htbp]
\centering\footnotesize
\begin{tabular}{p{3.4cm}p{3.2cm}p{5.8cm}}
\toprule
Allocation & Default & Kernel-aligned \\
\midrule
Codebooks & Lloyd--Max & clipped uniform grid, two fp16 endpoints per coordinate \\
Bit widths & 0, 2, 3, 4, 8, 16 & 0, 2, 3, 4, 8 \\
Prefix lengths & multiples of 8 & multiples of 64 \\
Longest prefix & the rank of the layer & 256 coordinates \\
Packing & none & the widths fill whole bytes: 8, 4+4, or 3+3+2 bits \\
\midrule
Kernel & \multicolumn{2}{l}{Value} \\
\midrule
Tokens per block & \multicolumn{2}{l}{64} \\
Rows per tile & \multicolumn{2}{l}{multiples of 16; at most 128 (8-bit rows) or 32 (shared bytes)} \\
Query rows per program & \multicolumn{2}{l}{32 on GLM-4.7-Flash (20 heads), 64 on GPT-OSS-120B} \\
Arithmetic & \multicolumn{2}{l}{fp16 codes and queries, fp32 sums} \\
Programs per launch & \multicolumn{2}{l}{as many as the GPU runs at once, of balanced work} \\
Decode step & \multicolumn{2}{l}{captured as a CUDA graph} \\
\bottomrule
\end{tabular}
\caption{Top: the settings that the kernel-aligned allocation changes; Table~\ref{tab:settings} lists the defaults of the first three. Every other setting, including the 8
gradient steps, is the default. Bottom: the settings of the kernel, the
same for both models except the number of query rows.}
\label{tab:kernel-settings}
\end{table}

\subsection{Evaluation}

\myparagraph{Protocol.}
All timings are at $20\times$ on one H100 (80~GB), on the four
LongHealth contexts (51K to 59K tokens, depending on the tokenizer), at
batch sizes from 1 to 64. A batch of $B$ sequences cycles through the
four contexts, and every sequence holds its own copy of its cache on the
GPU, so nothing is shared between sequences. Each sequence is prompted
with the first question of its context and then generates one token per
step. The step time is the median of 32 decode steps, and the throughput
is $B$ divided by it. Accuracy and attention-output error are measured as in Sections~\ref{sec:benchmarks} and~\ref{sec:beyond}; for the kernel-aligned caches, the
files that are scored are the files that are served.

\myparagraph{How each cache is served.}
\emph{Uncompressed}: the bf16 rows in the paged layout of FlashMLA
\citep{deepseek2025flashmla} on GLM-4.7-Flash and of FlashInfer
\citep{ye2025flashinfer} on GPT-OSS-120B. One context takes about 3.0
and 2.1~GB, so 7 and 6 contexts fit beside the weights. \emph{KVzip}
\citep{kim2025kvzip}: the 5 percent of the rows that it keeps, in the
same pages and read by the same two kernels; on GPT-OSS-120B the rows
kept by each KV head are read separately, as in the code of its authors.
\emph{Default \methodpp{}}: a cache built with the settings of the main experiments. Its
Lloyd--Max codes are not byte rows, so at every decode step and layer
they are looked up in their codebooks and written to a scratch buffer of
fp16 latents, and attention then runs in the latent space; keys and
values are never rebuilt. \emph{Kernel-aligned \methodpp{}}, with and
without the cap: read directly by the kernel above.

\myparagraph{Throughput and accuracy.}
Table~\ref{tab:serving-throughput} gives the throughput at every batch
size and Table~\ref{tab:serving-accuracy} the accuracy and the error. At
a batch of 64 the kernel-aligned cache generates $6.2\times$ and
$5.4\times$ more tokens per second than the largest uncompressed batch
that fits on the same H100 (7 and 6 contexts). The gain comes from the memory saved and from a cheaper read. 64 contexts fit where the uncompressed cache fits 7 and 6, and at that batch the read of one context adds 0.27 and 0.25~ms to a decode step, against 0.9 and 0.7~ms for an uncompressed context at a batch of 4 (Table~\ref{tab:serving-latency}). At 1 to 4 contexts, where the read is a small part of the step, the kernel-aligned cache is at most 8 percent faster than the uncompressed one. Without the cap the two factors are $5.6\times$ and
$4.5\times$: the cap adds 10 and 19 percent of throughput at 64 contexts
and costs 0.2 and 0.6 points of accuracy. The default cache is
$3.4\times$ and $3.8\times$ slower than the kernel-aligned one at 64
contexts, and 0.9 and 1.1 points more accurate.

\begin{table}[!htbp]
\centering\footnotesize
\setlength{\tabcolsep}{3.5pt}
\begin{tabular}{rrrrrrrrrrr}
\toprule
 & \multicolumn{5}{c}{GLM-4.7-Flash} & \multicolumn{5}{c}{GPT-OSS-120B} \\
\cmidrule(lr){2-6}\cmidrule(lr){7-11}
Contexts & Unc. & KVzip & Default & Aligned & No cap & Unc. & KVzip & Default & Aligned & No cap \\
\midrule
1 & 56.5 & 64.6 & 52.6 & 59.0 & 58.8 & 126.9 & 139.9 & 73.9 & 127.4 & 121.5 \\
2 & 101.8 & 115.5 & 83.3 & 102.8 & 102.1 & 205.9 & 231.8 & 117.8 & 215.2 & 198.6 \\
4 & 181.0 & 205.4 & 132.2 & 181.5 & 178.2 & 316.3 & 392.6 & 176.0 & 341.6 & 316.8 \\
5 & 207.1 & -- & -- & -- & -- & 376.7 & -- & -- & -- & -- \\
6 & 240.3 & -- & -- & -- & -- & 429.3 & -- & -- & -- & -- \\
7 & 267.8 & -- & -- & -- & -- & OOM & -- & -- & -- & -- \\
8 & OOM & 386.8 & 208.5 & 332.8 & 323.9 &  & 771.5 & 292.2 & 628.8 & 551.3 \\
16 &  & 706.2 & 312.9 & 618.9 & 579.5 &  & 1,410.6 & 433.3 & 1,059.0 & 930.6 \\
32 &  & 1,275.6 & 402.7 & 1,023.2 & 981.1 &  & 2,349.2 & 548.5 & 1,611.8 & 1,392.6 \\
48 &  & 1,688.6 & 453.3 & 1,354.4 & 1,275.5 &  & 3,473.1 & 565.1 & 2,025.2 & 1,704.0 \\
64 &  & 2,158.5 & 488.7 & 1,651.5 & 1,505.0 &  & 4,460.6 & 608.2 & 2,321.8 & 1,944.9 \\
\bottomrule
\end{tabular}
\caption{Tokens generated per second, summed over the batch, at
$20\times$ on one H100. Contexts: the number of sequences decoding at
once, each on its own context. Unc.: the uncompressed cache. Default:
the default \methodpp{} cache. Aligned: the kernel-aligned \methodpp{}
cache of Section~\ref{sec:serving}; No cap: the same without the cap of
256 on the prefix length. OOM: out of memory, and larger batches are left blank; --: not run. 64 is the
largest batch we report, not the limit of the compressed caches.}
\label{tab:serving-throughput}
\end{table}

\begin{table}[!htbp]
\centering\small
\setlength{\tabcolsep}{4.5pt}
\begin{tabular}{lrrrrrrrr}
\toprule
 & \multicolumn{4}{c}{GLM-4.7-Flash} & \multicolumn{4}{c}{GPT-OSS-120B} \\
\cmidrule(lr){2-5}\cmidrule(lr){6-9}
Cache & Orig. & Ext. & Both & Error & Orig. & Ext. & Both & Error \\
\midrule
Uncompressed & 76.2 & 55.8 & 66.0 & 0 & 76.6 & 56.0 & 66.3 & 0 \\
\methodpp{}, default & 77.2 & 54.4 & 65.8 & 0.0087 & 75.5 & 56.6 & 66.1 & 0.0123 \\
\methodpp{}, kernel-aligned, no cap & 77.6 & 52.6 & 65.1 & 0.0106 & 74.9 & 56.1 & 65.5 & 0.0129 \\
\methodpp{}, kernel-aligned & 77.6 & 52.1 & 64.9 & 0.0142 & 75.4 & 54.5 & 64.9 & 0.0149 \\
KVzip & 39.2 & 26.4 & 32.8 & 0.359 & 47.1 & 27.6 & 37.4 & 0.228 \\
\bottomrule
\end{tabular}
\caption{Accuracy (percent of 800 answers: four contexts, 100 questions
each, two option orders) on the original and the extended LongHealth
questions, their mean, and the attention-output error on the question tokens (mean of the four contexts), at $20\times$. The extended column pools all four categories, the unanswerable one included; Table~\ref{tab:ext-full-large} reports the three answerable ones. KVzip is a second run of the baseline; the run of Table~\ref{tab:main} scores 39.1 and 47.6 on the original questions.}
\label{tab:serving-accuracy}
\end{table}

\myparagraph{Latency of the attention read.}
Table~\ref{tab:serving-latency} gives the time of a decode step of the
model with no context, and the time that the read of each cache adds to
it. At one context the kernel adds 1.7~ms on GLM-4.7-Flash and 0.9~ms on
GPT-OSS-120B, against 2.5 and 1.0~ms for the uncompressed cache. At 64
contexts it adds 17.4 and 16.2~ms, which is 45 and 59 percent of the
step; the cap shortens this read by 18 and 25 percent. The read of the
default cache is $6.3\times$ and $5.8\times$ longer than the kernel's at
64 contexts, the cost of dequantizing at every step. KVzip adds 8.3 and
2.9~ms. The work of our kernel grows with the number of kept tokens
times the coordinates that each one keeps, once for the scores and once
for the values, and every sequence reads its own context, so a larger
batch adds work in proportion.

\begin{table}[!htbp]
\centering\scriptsize
\setlength{\tabcolsep}{2.5pt}
\begin{tabular}{rrrrrrrrrrrrr}
\toprule
 & \multicolumn{6}{c}{GLM-4.7-Flash} & \multicolumn{6}{c}{GPT-OSS-120B} \\
\cmidrule(lr){2-7}\cmidrule(lr){8-13}
Contexts & Model & Unc. & KVzip & Default & Aligned & No cap & Model & Unc. & KVzip & Default & Aligned & No cap \\
\midrule
1 & 15.2 & 2.5 & 0.3 & 3.8 & 1.7 & 1.8 & 6.9 & 1.0 & 0.2 & 6.6 & 0.9 & 1.3 \\
2 & 17.1 & 2.5 & 0.2 & 6.8 & 2.3 & 2.5 & 8.3 & 1.5 & 0.4 & 8.7 & 1.0 & 1.8 \\
4 & 18.5 & 3.6 & 0.9 & 11.7 & 3.5 & 3.9 & 9.8 & 2.8 & 0.4 & 12.9 & 1.9 & 2.8 \\
8 & 18.8 & OOM & 1.9 & 19.6 & 5.2 & 5.9 & 9.8 & OOM & 0.5 & 17.5 & 2.9 & 4.7 \\
16 & 19.3 &  & 3.3 & 31.8 & 6.5 & 8.3 & 10.4 &  & 1.0 & 26.6 & 4.8 & 6.8 \\
32 & 19.8 &  & 5.3 & 59.6 & 11.5 & 12.8 & 11.1 &  & 2.5 & 47.2 & 8.8 & 11.8 \\
48 & 21.1 &  & 7.3 & 84.8 & 14.3 & 16.5 & 11.3 &  & 2.6 & 73.7 & 12.5 & 16.9 \\
64 & 21.3 &  & 8.3 & 109.7 & 17.4 & 21.2 & 11.4 &  & 2.9 & 93.8 & 16.2 & 21.5 \\
\bottomrule
\end{tabular}
\caption{Milliseconds per decode step at $20\times$ on one H100 (median
of 32 steps). Model: the step of the model with no context read. The
other columns: the time that the read of the cache adds to that step, so
a step takes the sum of the two (columns as in
Table~\ref{tab:serving-throughput}). Each cache is compared with the
model-alone step of its own job; KVzip, and the default cache on
GPT-OSS-120B, whose jobs did not measure it, with that of the job of the
uncompressed cache. OOM: the uncompressed cache does not fit (7 contexts
fit on GLM-4.7-Flash and 6 on GPT-OSS-120B).}
\label{tab:serving-latency}
\end{table}

\end{document}

%% file: abstract.tex
\begin{abstract}
The size of KV caches is a dominant bottleneck in long-context model serving.
Modern KV compression algorithms fall short on at least one of the following objectives.
1. To maintain uncompressed generation quality.
2. To compress fast, without heavy training, data generation, or model use (beyond context itself).
3. To achieve best possible
compression: SOTA as of mid-2026 is over $10\times$ rate as compared to full KV cache storage at half-precision floating points.

We introduce \method{} algorithm (\methodexp) which our evaluations show to be the closest to satisfying all three objectives. \method{} combines layer-wise latent representations, cross layer budget allocation, per token dimension reduction, per dimension quantization, and intra-layer optimization using query vectors from the context only. The representation and the allocation both follow from a second-order model of the attention-output error around the uncompressed cache.
\method{} needs no training data, and no model weights beyond the reads of the context that capture its data and each layer's attention projections.
We evaluate on four models: Qwen3-4B, Llama-3.1-8B, GLM-4.7-Flash (an MLA model whose cache is already compressed), and GPT-OSS-120B (mixture-of-experts).
At $20\times$ compression on LongHealth and RULER, a variant of our algorithm, \methodpp{},  is at most 1 point below the full cache quality on three of the models and at most 2.3 points below on the fourth. \methodpp{} combines several steps, but is designed to be fast: on one H200, it compresses a 64K-token context at $20\times$ in 153 seconds on GPT-OSS-120B.

\end{abstract}